\documentclass[11pt,reqno]{amsart}
\usepackage[T1]{fontenc}
\IfFileExists{lmodern.sty}{\usepackage{lmodern}}{}
\IfFileExists{microtype.sty}{\usepackage{microtype}}{}
\usepackage[a4paper,hmargin=30mm,v margin=28mm]{geometry}
\usepackage{amsmath,amssymb}
\IfFileExists{enumitem.sty}{\usepackage{enumitem}}{}
\usepackage{xcolor}
\usepackage{tikz}
\definecolor{sea}{RGB}{0,108,102}
\definecolor{ink}{RGB}{29,65,123}
\definecolor{rust}{RGB}{166,64,16}
\newcommand{\sph}{\mathbb S_p^{d-1}}
\newcommand{\bp}{\mathbb B_p^d}
\newcommand{\rr}{r_{p,d}}
\newcommand{\RR}{R_{p,d}}
\newcommand{\cD}{\mathcal D}
\newcommand{\cM}{\mathcal M}
\usepackage[unicode,colorlinks=true,linkcolor=blue!50!black,citecolor=blue!50!black,urlcolor=blue!50!black]{hyperref}
\hypersetup{bookmarksdepth=3,pdftitle={The information cost of depth in random ReLU networks},pdfauthor={Simon Matzberger and Joscha Prochno}}
\numberwithin{equation}{section}
\newtheoremstyle{mainresult}{8pt plus 2pt minus 1pt}{7pt plus 2pt minus 1pt}
  {\itshape}{}{\bfseries}{.}{.45em}
  {\thmname{#1}\thmnumber{ #2}\thmnote{\normalfont\enspace(\textbf{#3})}}
\theoremstyle{mainresult}
\newtheorem{theorem}{Theorem}
\theoremstyle{plain}

\newtheorem{proposition}{Proposition}[section]
\newtheorem{numberedtheorem}[proposition]{Theorem}
\newtheorem{lemma}[proposition]{Lemma}
\newtheorem{corollary}[proposition]{Corollary}
\theoremstyle{definition}

\newtheorem{problem}[proposition]{Problem}
\theoremstyle{remark}
\newtheorem{remark}[proposition]{Remark}
\newtheorem{example}[proposition]{Example}
\newcommand{\R}{\mathbb R}
\newcommand{\N}{\mathbb N}
\newcommand{\E}{\mathbb E}
\newcommand{\Prob}{\mathbb P}
\newcommand{\cH}{\mathcal H}
\newcommand{\cS}{\mathcal S}
\newcommand{\Id}{\operatorname{id}}

\newcommand{\rad}{\operatorname{rad}}

\newcommand{\norm}[1]{\left\lVert #1\right\rVert}
\newcommand{\ip}[2]{\left\langle #1,#2\right\rangle}
\newcommand{\eps}{\varepsilon}
\newcommand{\ph}{\Phi_L^{\infty}}
\newcommand{\risk}[3]{e(#1,#2;#3)}

\ifdefined\setlist
  \setlist[enumerate]{label=\textup{(\roman*)},leftmargin=*,itemsep=3pt}
\else
  
\fi

\title[The information cost of depth in random ReLU networks]{The information cost of depth\\ in random ReLU networks}
\author{Simon Matzberger}
\author{Joscha Prochno}

\begin{document}
\begingroup\setbox0=\hbox{$\displaystyle\sum$}\endgroup
\raggedbottom
\begin{abstract}
We study random ReLU networks and investigate how their depth affects
the accuracy with which one can recover an input from a noisy observation 
of the final activation vector. We assume that the biases vanish and that
the Gaussian weights are known. In the infinite-width model the optimal 
worst-case error on a bounded symmetric star-shaped set of Euclidean
radius $R$ is $\min\{R,\eta/a_L\}$, where $\eta$ is the noise level and
$a_L\sim3\pi/(2L)$ as the depth $L$ tends to infinity. In particular,
at noise level $a_L/2$ the error on the Euclidean unit ball in $\R^d$,
$d\ge2$, and on any one of its diameters is $1/2$, whereas on the unit
sphere it is asymptotic to $3\pi/(2L)$. On a fixed diameter the formula
$\min\{1,\eta/a_L\}$ is asymptotically exact in probability, uniformly
in $\eta>0$, for networks of common width $m$ with $L=o(m)$. The situation on the boundary of the
unit ball of $\ell_p^d$ depends on the angles between its points of
smallest Euclidean norm. For $p\ne2$ the optimal error in the kernel
model has a jump at every positive depth. We determine how the
geometry of these points governs the locations and sizes of the jumps
as the depth increases and show that the jumps persist with high
probability in sufficiently wide finite networks. For inputs in the nuclear-norm unit ball we show that
the same linear amplification of noise by depth occurs even when the
first layer compresses the input, and determine the optimal order of
the resulting error.
\end{abstract}
\maketitle
\setcounter{tocdepth}{1}
\setcounter{secnumdepth}{3}
\tableofcontents

\section{Introduction}

The study of sections of convex bodies is closely related to a classical
problem of approximation theory, namely that of recovering a vector
from the values of finitely many linear functionals. Indeed, let $K$
be an origin-symmetric convex body in $\R^d$, let $A:\R^d\to\R^m$ be
a linear operator, and let $x\in K$ be the point we wish to recover.
Given the measurement vector $y=Ax$, the set of all points in $K$
consistent with this information is precisely the affine section
\[
  \{u\in K:Au=y\}=K\cap(x+\ker A).
\]
If $u$ and $v$ belong to this section, then $Au=Av$ and, by the
symmetry and convexity of $K$, we have $(u-v)/2\in K\cap\ker A$.
Choosing any point $\widetilde{x}\in K\cap(x+\ker A)$ as an
approximation to $x$ therefore gives
\[
  \norm{x-\widetilde{x}}_2
  \leq 2\rad_2(K\cap\ker A)
  =2\sup_{z\in K\cap\ker A}\norm{z}_2.
\]
On the other hand, for any $z\in K\cap\ker A$, the points $z$
and $-z$ yield the same measurement vector, namely zero.
Consequently, any recovery procedure incurs an error of at least
$\norm{z}_2$ at one of these two points. It follows that the
Euclidean radius of the central section $K\cap\ker A$ is also
a lower bound for the optimal worst-case error of recovery.
For independent Gaussian measurements, we are thus led to ask
how large the Euclidean radius of a random section of $K$
typically is (see, for instance,
\cite{GuedonLitvakTatarkoVritsiou2026,
HinrichsKriegNovakProchnoUllrich2021,
HinrichsProchnoSonnleitner2023}).

In the present paper we are interested in what happens if, after
taking the Gaussian measurements, we replace each negative value
by zero, leaving the positive ones unchanged. In other words, we
apply the so-called rectified linear unit (ReLU) function
$\sigma(t)=\max\{t,0\}$ to each coordinate of the measurement vector.

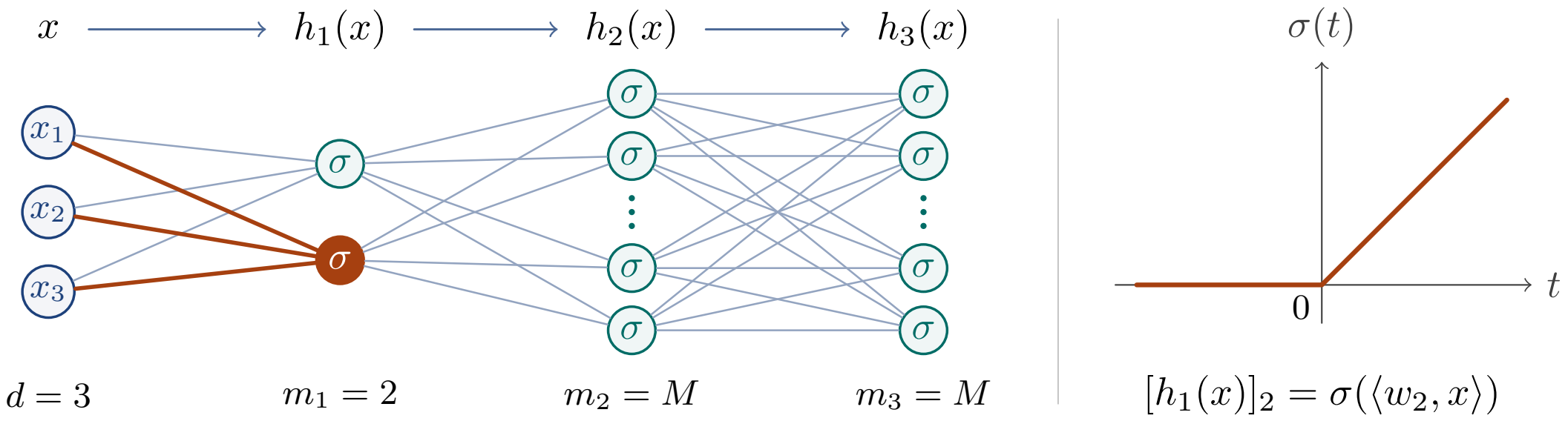
\begin{figure}[!htb]
\centering
\begin{tikzpicture}[x=1cm,y=1cm,font=\small,line cap=round,line join=round,
  inputcoord/.style={circle,draw=ink,text=ink,fill=ink!5,
       line width=.65pt,inner sep=0pt,minimum size=13.2pt},
  relunode/.style={circle,draw=sea,text=sea,fill=sea!6,
       line width=.65pt,inner sep=0pt,minimum size=12pt},
  weight/.style={draw=ink!48,line width=.48pt}]
\foreach \i in {1,2,3}
   \node[inputcoord,font=\footnotesize] (X\i) at (0,{.71*(2-\i)}) {$x_{\i}$};
\node[relunode] (A1) at (2.60,.43) {$\sigma$};
\node[relunode,fill=rust,draw=rust,text=white] (A2) at (2.60,-.43) {$\sigma$};
\foreach \i/\yy in {1/1.055,2/.50,3/-.50,4/-1.055}{
  \node[relunode] (B\i) at (5.20,\yy) {$\sigma$};
  \node[relunode] (C\i) at (7.80,\yy) {$\sigma$};}
\foreach \i in {1,2,3} \draw[weight] (X\i)--(A1);
\foreach \i in {1,2,3} \draw[rust,line width=1.05pt] (X\i)--(A2);
\foreach \i in {1,2,3,4}{
  \foreach \j in {1,2} \draw[weight] (A\j)--(B\i);
  \foreach \j in {1,2,3,4} \draw[weight] (B\i)--(C\j);}
\foreach \xx in {5.20,7.80}
  \foreach \yy in {-.124,0,.124} \fill[sea] (\xx,\yy) circle[radius=.78pt];
\foreach \a/\val/\dimlab in {0/{x}/{d=3},2.60/{h_1(x)}/{m_1=2},
     5.20/{h_2(x)}/{m_2=M},7.80/{h_3(x)}/{m_3=M}}{
  \node at (\a,1.63) {$\val$};
  \node[font=\footnotesize] at (\a,-1.63) {$\dimlab$};}
\foreach \start/\stop in {.36/1.94,3.26/4.54,5.86/7.14}
  \draw[->,ink!80,line width=.55pt] (\start,1.63)--(\stop,1.63);
\draw[black!22,line width=.4pt] (9,-1.71)--(9,1.72);
\begin{scope}[shift={(11.35,-.65)}]
  \draw[->,black!75] (-1.84,0)--(1.87,0) node[right] {$t$};
  \draw[->,black!75] (0,-.34)--(0,1.99) node[above] {$\sigma(t)$};
  \node[below left,font=\footnotesize,inner sep=2.7pt] at (0,0) {$0$};
  \draw[rust,line width=1.2pt] (-1.65,0)--(0,0)--(1.65,1.65);
  \node at (0,-.98) {$[h_1(x)]_2=\sigma(\ip{w_2}{x})$};
\end{scope}
\end{tikzpicture}
\caption{A fully connected ReLU network of depth $L=3$. The first
layer retains the positive parts of two Gaussian measurements of $x$.
The highlighted edges correspond to the second row $w_2^\top$ of
$W_1$, and the highlighted neuron computes the second coordinate of
$h_1(x)$, given by $[h_1(x)]_2=\sigma(\ip{w_2}{x})$.
For sufficiently large $M$, with high probability the exact output
$h_3(x)$ determines $h_1(x)$ for every $x\in\R^3$
(see Section~\ref{sec:expanded}).}
\label{fig:network}
\end{figure}

In the language of neural networks, we have just described a single
layer, the width of which is given by the number of Gaussian
measurements. By composing $L$ such layers, each time using an
independent Gaussian matrix, we obtain a fully connected random
ReLU network of depth $L$ with zero biases (see
Figure~\ref{fig:network} and Section~\ref{subsec:background}).

More precisely, let $m_0=d$ and denote by $m_\ell\in\N$ the width
of the $\ell$th layer, $1\le\ell\le L$. We consider Gaussian matrices
$W_\ell\in\R^{m_\ell\times m_{\ell-1}}$, all of whose entries are
independent and~satisfy
\[
   (W_\ell)_{ij}\sim N\left(0,\frac{2}{m_\ell}\right).
\]
Starting with $h_0=\Id_{\R^d}$, we recursively define the mappings
\[
   h_\ell\colon\R^d\to\R^{m_\ell},\qquad
   h_\ell(x)=\sigma(W_\ell h_{\ell-1}(x)),\qquad 1\le\ell\le L,
\]
where $\sigma$ acts coordinatewise. Thus, $v\mapsto\sigma(W_\ell v)$
is the $\ell$th layer of the network, while $h_\ell$ is the
representation map at depth $\ell$. The normalization of the
Gaussian matrices is chosen in such a way that
\[
   \E\norm{h_\ell(x)}_2^2=\norm{x}_2^2
   \qquad\text{for all } x\in\R^d \text{ and } 1\le\ell\le L
\]
(see Section~\ref{subsec:normalization}).

\begingroup\samepage
The vector $h_L(x)\in\R^{m_L}$ is the output of the last layer and
hence of the network. We shall assume throughout that the realization
of the weight matrices $W_1,\ldots,W_L$ is known and that we have
access to a possibly noisy observation
\[
   y=h_L(x)+\xi,\qquad \norm{\xi}_2\leq\eta,
\]
where $\eta\geq0$ is a prescribed noise level and $\xi\in\R^{m_L}$
is an unknown perturbation. We are interested in how accurately we
can recover the original input $x\in K$ from $y$ and, in particular,
how the optimal error of recovery depends on the depth $L$ of the
network and the geometry of $K$.
\par\endgroup

As we shall see, even though the expected squared Euclidean norm
of the input is preserved throughout the network, the accuracy
with which we can recover it may deteriorate considerably with
increasing depth. To understand why this is the case, suppose that,
for each $\ell=2,\ldots,L$, the map $v\mapsto\sigma(W_\ell v)$ is
injective on the set $h_{\ell-1}(K)$ of all possible outputs of the
preceding layer as the input ranges over $K$. In other words, any
two inputs which can be distinguished after the first $\ell-1$
layers can still be distinguished after the $\ell$th layer. For
the Gaussian networks considered in Section~\ref{sec:expanded},
this property holds with high probability provided that the layers
following the first one are sufficiently wide
(see~\eqref{eq:explicit-suffix-width} and also
\cite[Theorem~5.1]{Paleka2021}).

We can then recover $h_1(x)$ from $h_L(x)$ by successively
inverting these layers. Thus, in the absence of noise, no further
information about $x$ is lost after the first layer. In the
presence of noise, however, it matters how far apart the outputs
are. Indeed, if $\norm{h_L(x)-h_L(x')}_2\le 2\eta$, the
midpoint of $h_L(x)$ and $h_L(x')$ is a possible observation for
both $x$ and $x'$. The effect of depth can already be seen on a
line segment.

Fix a Euclidean unit vector $u$ and suppose that $x=tu$ with
$0\le t\le1$. Since the ReLU function is positively homogeneous
and all biases are zero, we have $h_L(tu)=t h_L(u)$. We can therefore
read off $t$ from the length of the output vector whenever $h_L(u)\ne0$.
Indeed, for $y=h_L(tu)+\xi$ with $\norm{\xi}_2\le\eta$, the reverse
triangle inequality yields
\[
  \left|\frac{\norm{y}_2}{\norm{h_L(u)}_2}-t\right|
  \le \frac{\eta}{\norm{h_L(u)}_2}.
\]
Thus, as long as $\norm{h_L(u)}_2$ is bounded away from zero uniformly
in $L$, we can recover $t$ with an error of order at most $\eta$,
independently of the depth.

The situation changes considerably if we allow $-1\le t\le1$.
We now have to distinguish between the two segments $[0,1]u$ and
$[-1,0]u$. Their images under the first layer are orthogonal,
since a linear functional cannot be positive at both $u$ and $-u$.
In subsequent layers, however, the angle between their images can
become arbitrarily small. Suppose, for instance, that all layers
have the same width $m$ and that $L=o(m)$ as $m\to\infty$.
We shall see that, with probability tending to one, the optimal
error on $[-1,1]u$ is of order $\min\{1,\eta\}$ after the first layer
and of order $\min\{1,L\eta\}$ after the last. The factor $L$ in this example is entirely due to our lack
of knowledge of the sign of a single real number.

It is natural to ask how much more difficult the problem becomes if
the line itself is unknown, that is, if $x$ is allowed to vary in
the entire Euclidean unit ball. Somewhat surprisingly, in the limiting
model obtained by letting the widths of all layers tend to infinity,
the optimal error of recovery is exactly the same on the Euclidean
unit ball as on any one of its diameters, for every depth and every
noise level. Knowing that $x$ lies on the boundary of the ball, on the
other hand, can substantially reduce the error. We shall see that for
$d\ge2$ and $0<p\le\infty$ with $p\ne2$, passing from the unit ball
of $\ell_p^d$ to its boundary can even give rise to discontinuities
of the optimal error of recovery as a function of the noise level.

\begingroup\interlinepenalty=10000\relax
\subsection{Main results}
Suppose that we are given $\Phi(x)+\xi$, where $x$ belongs to a nonempty
bounded set $K\subset\R^d$, $\Phi$ maps $K$ into a real Hilbert space
$Y$ and $\norm{\xi}_Y\le\eta$ for some $\eta\ge0$. How accurately can we recover $x$?
We measure the error by
\begin{equation}\label{eq:risk-intro}
 \risk{\Phi}{K}{\eta}
 =\inf_{\Delta:Y\to\R^d}
   \sup_{\substack{x\in K\\ \norm{\xi}_Y\le\eta}}
   \norm{x-\Delta(\Phi(x)+\xi)}_2.
\end{equation}
The infimum is taken over all mappings $\Delta$, which may depend on
$\Phi$, $K$ and $\eta$. For a random network we fix the weights at
initialization before taking the infimum in \eqref{eq:risk-intro}. We thus
ask how much information about $x$ the last layer retains, irrespective
of the computational effort required to recover it. We make no
distributional assumptions on the input or on the perturbation.
\par\endgroup

\subsubsection{Exact information costs of depth}\label{intro:cost}
Let us return to the question of how much we gain by knowing a line
through the origin on which the unknown point lies. We first keep the
depth $L$ fixed and let the widths of all layers tend to infinity.
For any two fixed inputs $x,y\in\R^d$, the inner product
$\ip{h_L(x)}{h_L(y)}$ then converges in probability to the value
$k_L(x,y)$ of the iterated arc-cosine kernel of Cho and
Saul~\cite{ChoSaul2009}. As we shall see in
Section~\ref{subsec:normalization}, the kernel $k_L$ is positive
semidefinite. Hence, there exist a real Hilbert
space $\cH_L$ and a mapping $\ph\colon\R^d\to\cH_L$ such that
\[
   \ip{\ph(x)}{\ph(y)}_{\cH_L}=k_L(x,y)
   \qquad\text{for all } x,y\in\R^d.
\]
We take $\cH_L$ to be the closed linear span of $\ph(\R^d)$
and refer to $\ph$ as the canonical feature map associated with
$k_L$. In the infinite-width model, $\ph(x)$ plays the role of
the output vector $h_L(x)$ of the finite network. At a discontinuity
of the error function, convergence of the inner products need not
imply convergence of the errors at the prescribed noise level
(see Section~\ref{subsec:normalization}).

For $L=0$ we take $\Phi_0^\infty$ to be the identity on $\R^d$.
For a Euclidean unit vector $u$ put
\begin{equation}\label{eq:a-intro}
 a_L=\tfrac12\norm{\ph(u)-\ph(-u)}_{\cH_L}.
\end{equation}
By rotation invariance, $a_L$ is independent of $u$. Our first result
shows how the distance between the images of two antipodal points
determines the optimal error on the entire input set.

\begin{theorem}[The exact cost of depth]\label{main:cost}
Let $K\subset\R^d$ be nonempty, bounded, symmetric and star-shaped
with respect to the origin, and let $R=\sup_{x\in K}\norm{x}_2$.
For every $L\ge0$ and every $\eta\ge0$,
\begin{equation}\label{eq:star-intro}
  \risk{\ph}{K}{\eta}=\min\{R,\eta/a_L\}.
\end{equation}
The optimal lower and upper Lipschitz constants of $\ph$ on $\R^d$
are $a_L$ and $1$, respectively, and $a_L\sim 3\pi/(2L)$ as $L\to\infty$.

For a fixed unit vector $u$ and $R>0$, suppose that all layers of the
Gaussian network have width $m$ and that $1\le L=o(m)$. Then, as
$m\to\infty$,
\begin{equation}\label{eq:finite-line-intro}
 \sup_{\eta>0}\left|
 \frac{\risk{h_L}{[-R,R]u}{\eta}}{\min\{R,\eta/a_L\}}-1
 \right|\longrightarrow0\qquad\text{in probability}.
\end{equation}
\end{theorem}

In the kernel model, knowing in advance on which diameter of the
Euclidean unit ball $x$ lies does not improve the worst-case error.
Indeed, for $0\le s\le1$ the midpoint of the images of $su$ and $-su$
is at distance $s a_L$ from either image. The error forced by these
two points alone, with $s=\min\{1,\eta/a_L\}$, is already the optimal
error on the entire ball.

Exact observations thus allow exact recovery at every depth.
For a prescribed accuracy $0<s<R$, however, the largest admissible
noise level is $s a_L$ and decreases like $1/L$.

Knowing the length of $x$ can make a considerable difference.
For $d\ge2$, Theorem~\ref{main:cost} and Proposition~\ref{prop:scaling}
give, by monotonicity in $\eta$ and since $La_L/2\to3\pi/4$,
\[
 \risk{\ph}{\mathbb B_2^d}{a_L/2}=\frac12,\qquad
 \risk{\ph}{\mathbb S_2^{d-1}}{a_L/2}\sim\frac{3\pi}{2L}
 \quad\text{as }L\to\infty.
\]
At this noise level the error on the sphere tends to zero, while on
every diameter of the ball it remains equal to one half.

\subsubsection{Geometry-induced discontinuities in optimal recovery}\label{intro:jumps}
What happens if we know that $\norm{x}_p=1$ for some prescribed $p$?
Let $d\ge2$, $0<p\le\infty$ and write
\[
 \bp=\{x\in\R^d:\norm{x}_p\le1\},\qquad
 \sph=\{x\in\R^d:\norm{x}_p=1\}.
\]
We continue to measure the error in the Euclidean norm. The smallest
and largest Euclidean lengths of points on $\sph$ are
\begin{equation}\label{eq:radii}
 r=\rr=\min\{1,d^{1/2-1/p}\},\qquad R=\RR=\max\{1,d^{1/2-1/p}\}.
\end{equation}
For $\eta\ge r a_L$ the optimal error on the sphere is the same as
on the ball. Indeed, every length between $r$ and $R$ occurs on the
sphere, so that we may still choose the antipodal pair used above.
Below $r a_L$ no two antipodal points on the sphere can give rise to
the same observation. Which pairs take their place?

It is useful to ask this question for a general nonempty compact
set $K\subset\R^d$ at distance $r>0$ from the origin. Consider all
chords joining two of its shortest vectors and divide their lengths
by $2r$. In this way we obtain the set
\[
  \cD_K=\left\{\frac{\norm{x-y}_2}{2r}:x,y\in K,\quad
                        \norm{x}_2=\norm{y}_2=r\right\}.
\]
For Euclidean unit vectors $u,v$ with $\norm{u-v}_2=2t$ put
\begin{equation}\label{eq:half-feature}
 b_L(t)=\tfrac12\norm{\ph(u)-\ph(v)}_{\cH_L},\qquad 0\le t\le1.
\end{equation}
This quantity depends only on $t$ and $L$ (we may take $u,v\in\R^2$),
and $b_L(1)=a_L$. At noise level $r b_L(t)$ the inputs $ru$ and $rv$
admit a common observation. In the limit it suffices to consider the
shortest inputs.

\begin{theorem}[The geometry of the shortest inputs]\label{main:profile}
Let $K\subset\R^d$ be nonempty and compact, and suppose that
$r=\min_{x\in K}\norm{x}_2>0$. For every $t\in[0,1]$,
\[
  \frac{\risk{\ph}{K}{r b_L(t)}}{r}
       \ \downarrow\ \max\bigl(\cD_K\cap[0,t]\bigr)
       \qquad\text{as }L\to\infty.
\]
For every $L\ge1$ the quotient on the left is at most $t$,
with equality if and only if $t\in\cD_K$.
\end{theorem}

To read off the limiting error, intersect $K$ with the Euclidean
sphere of radius $r$ centred at the origin. Among all chords joining
two points of this intersection, choose a longest one of length at most
$2rt$. Half its length is the limiting error of recovery.

\begingroup
\setlength{\intextsep}{10pt plus 1pt minus 1pt}
\begin{figure}[!htb]
\centering
\begin{tikzpicture}[x=3.55cm,y=2.7cm,font=\small]
\foreach \i/\desc in {0/{0<p<2},1/{p=2},2/{2<p\le\infty}}{
\begin{scope}[xshift=\i*4.85cm]
\draw[black!14] (0,1)--(1,1)--(1,0);
\draw[black!65,thin] (0,1.055)--(0,0)--(1.055,0);
\node[left] at (0,1) {\scriptsize $1$};
\node[below left] at (0,0) {\scriptsize $0$};
\node[below] at (1,0) {\scriptsize $1$};
\node[above] at (.5,1.03) {$\desc$};
\node[right] at (1.045,0) {$t$};
\end{scope}}
\foreach \k in {0,...,4}{
\pgfmathsetmacro{\xa}{sqrt(\k/5)}
\pgfmathsetmacro{\xb}{sqrt((\k+1)/5)}
\draw[sea,thick] (\xa,\xa)--(\xb,\xa);
\fill[sea] (\xa,\xa) circle (1.55pt);
\draw[sea,fill=white] (\xb,\xa) circle (1.55pt);}
\fill[sea] (1,1) circle (1.55pt);
\begin{scope}[xshift=4.85cm]
\draw[ink,thick] (0,0)--(1,1);
\fill[ink] (0,0) circle (1.55pt) (1,1) circle (1.55pt);
\end{scope}
\begin{scope}[xshift=9.7cm]
\draw[rust,thick] (0,0)--(.707107,0) (.707107,.707107)--(1,.707107);
\fill[rust] (0,0) circle (1.55pt) (.707107,.707107) circle (1.55pt) (1,1) circle (1.55pt);
\draw[rust,fill=white] (.707107,0) circle (1.55pt) (1,.707107) circle (1.55pt);
\node[below] at (.707107,0) {\scriptsize $1/\sqrt2$};
\end{scope}
\end{tikzpicture}
\caption{The normalized limiting error in Theorem~\ref{main:profile} as a function of $t$ for $K=\sph$ and $d=5$. Filled points give the values at the jumps.}
\label{fig:profiles}
\end{figure}
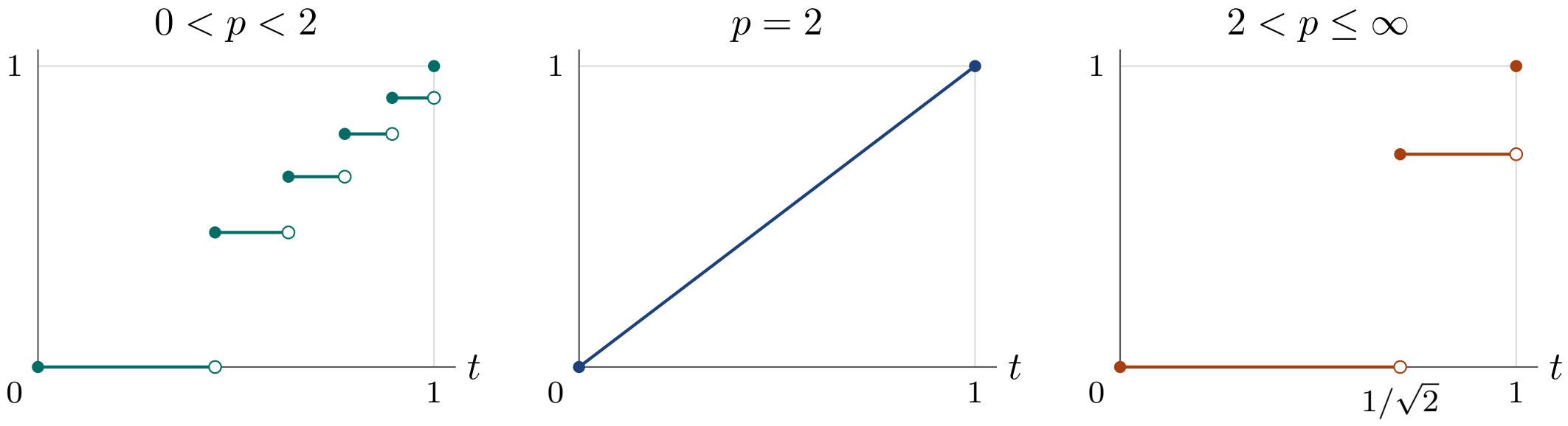
\endgroup

On the Euclidean unit sphere every chord length between zero and two
occurs. On the boundary of the cube $[-1,1]^d$, however, the shortest
inputs are the centres of its facets. Two such centres either coincide,
lie on adjacent facets or are opposite. Thus the limiting error takes
only the three values $0$, $1/\sqrt2$ and $1$.

The same three values occur after normalization for all $2<p\le\infty$.
For $0<p<2$ the shortest inputs, divided by $r$, are the vertices of
$d^{-1/2}[-1,1]^d$. Two vertices differing in precisely $k$ coordinates
give the value $\sqrt{k/d}$. This accounts for all the steps in the
left-hand graph of Figure~\ref{fig:profiles}.

How far apart are the noise levels at which these changes occur?
For every fixed $t>0$ we have $b_L(t)\sim 3\pi/(2L)$ as $L\to\infty$
(see~\cite[Proposition~1]{HayouDoucetRousseau2019}). All the jumps depicted
in Figure~\ref{fig:profiles} therefore correspond to asymptotically
equivalent noise levels. It is only on the scale $L^{-2}$ that one can distinguish
the noise levels corresponding to two different fixed positive values
of $t$.

There are two questions which Theorem~\ref{main:profile} leaves open.
A sequence of continuous functions may well converge pointwise to a
discontinuous function. Does the error already jump at finite depth?
And if it does, can we still observe such a jump when we replace the
kernel map by a single realization of a network of finite width?

We call an interval $(a,b)$ a gap of $\cD_K$ if $a,b\in\cD_K$,
$a<b$ and $(a,b)\cap\cD_K=\varnothing$. Since the optimal error of
recovery is nondecreasing in the noise level, its left limit
\[
 \risk{\Phi}{K}{\eta-}:=\lim_{\delta\uparrow\eta}\risk{\Phi}{K}{\delta}
\]
exists for every $\eta>0$. We put $\risk{\Phi}{K}{0-}=0$.

\begin{theorem}[Jumps at finite depth and width]\label{main:jumps}
Let $K\subset\R^d$ and $r>0$ be as in Theorem~\ref{main:profile}.
For each gap $(a,b)$ of $\cD_K$ and all sufficiently large $L$,
the function
\[
 \eta\longmapsto\risk{\ph}{K}{\eta}
\]
has a jump at a noise level $\zeta_L$ satisfying, as $L\to\infty$,
\begin{equation}\label{eq:mr-jump}
 \begin{gathered}
  L^2\bigl(\zeta_L-r b_L(b)\bigr)\longrightarrow0,\\[4pt]
  \frac{\risk{\ph}{K}{\zeta_L-}}{r}\longrightarrow a,\qquad
  \frac{\risk{\ph}{K}{\zeta_L}}{r}\longrightarrow b.
 \end{gathered}
\end{equation}

For a Gaussian network with common width $m$ satisfying
\[
 \frac{m}{L^3\log L}\longrightarrow\infty,
\]
the limits in \eqref{eq:mr-jump} hold in probability with $\ph$
replaced by $h_L$ and with suitable random thresholds $\zeta_L$,
simultaneously for any fixed finite collection of gaps.

Now take $K=\sph$ with $d\ge2$ and $0<p\le\infty$, $p\ne2$, fixed.
In the kernel model there is a jump at $r a_L$ for every $L\ge1$,
and its size is nondecreasing in $L$. Under the above width assumption
the random network has, with probability tending to one, at least
$d$ jumps for $0<p<2$ and at least two for $2<p\le\infty$.
If only $m/(L\log L)\to\infty$, there is still, with probability
tending to one, a jump of size at least $c_{p,d}>0$.
\end{theorem}

The noise levels in \eqref{eq:mr-jump} tend to zero, whereas the
corresponding jump sizes tend to the positive numbers $r(b-a)$.
The weaker width assumption allows us to detect a jump without
having to distinguish thresholds separated by order $L^{-2}$.
We give a quantitative statement in Section~\ref{subsec:wide-jumps}.

Consider again the boundary of the cube and the gap $(0,1/\sqrt2)$. Just below the corresponding
threshold one can recover every input with an error tending to zero.
At the threshold itself, even the best recovery procedure has a
worst-case error tending to $1/\sqrt2$. For the random network these
limits hold in probability if $m/(L^3\log L)\to\infty$.
We draw the weights once and keep them fixed as we increase
the noise level. An arbitrarily small
increase in the permitted observation error can then force a change
of order one in the accuracy with which we can recover the input.

It is instructive to compare the vector problem with its analogue
for matrices. On the Schatten $p$ unit sphere of $N\times N$ matrices,
$N\ge2$, the extreme Frobenius norms are precisely the extreme
Euclidean norms on $\mathbb S_p^{N-1}$. By varying the singular
vectors, however, one can realize every angle between two matrices
of smallest Frobenius norm. As a consequence, the optimal error in the
infinite-width model is continuous at every depth for every
$0<p\le\infty$ (see Section~\ref{sec:exact}).

\subsubsection{Sharp recovery bounds under compression and noise}\label{intro:compression}
Let us now return to the linear measurements with which we started.
If the first layer has fewer neurons than the dimension of the input
space, it maps a whole section of the input ball to the origin.
No subsequent layer can distinguish any two points in this section.
For the Euclidean unit ball the section contains a diameter and the
optimal error is one even in the absence of noise. The problem becomes
considerably more interesting for bodies which admit sections of
small Euclidean radius.

\begingroup\interlinepenalty=10000\relax
Consider, for instance, the unit ball $B_{\cS_1^N}$ of the space of
real $N\times N$ matrices endowed with the nuclear norm, that is, the
sum of the singular values. We identify this space with $\R^{N^2}$
and measure the error in the Frobenius norm. Suppose that the first
layer retains the positive parts of $m<N^2$ Gaussian measurements and
that all subsequent layers have a common width $M$. How accurately
can we recover the matrix from a noisy observation of the last layer?
\par\endgroup

\begin{theorem}[Recovery after a compressive first layer]\label{main:compression}
There are absolute constants $c,C>0$ with the following property.
Let $N\ge2$, $1\le m<N^2$, $L\ge2$ and $0<\delta<1$. Consider the
Gaussian ReLU network described above and suppose that
\[
 M\ge C\bigl(mL^3\log(eL)+L^2\log(2/\delta)\bigr).
\]
Then, with probability at least $1-Ce^{-cm}-\delta$, simultaneously
for every $\eta\ge0$,
\begin{equation}\label{eq:finite-intro}
 \risk{h_L}{B_{\cS_1^N}}{\eta}
 \asymp\min\left\{1,\sqrt{\frac Nm}+L\eta\right\}.
\end{equation}
The constants implicit in $\asymp$ are absolute. On the same event,
the noiseless errors after the first and the last layer coincide.
\end{theorem}

The two terms in \eqref{eq:finite-intro} have quite different origins.
For $N\ll m<N^2$, the first is the order of the smallest Frobenius
radius of a section of $B_{\cS_1^N}$ by a subspace of codimension $m$.
Thus, even though we discard the negative parts of the measurements,
we attain, up to absolute constants, the accuracy of the best choice
of $m$ linear measurements in the absence of noise.

The second term is already forced by the uncertainty about the sign
of a single real number. Indeed, fix a rank-one matrix $A$ of Frobenius
norm one. The entire segment $[-1,1]A$ belongs to $B_{\cS_1^N}$, and
even if we are told that the unknown matrix is a multiple of $A$,
the optimal error is of order $\min\{1,L\eta\}$ with probability at
least $1-Ce^{-cm}-\delta$ (see Section~\ref{subsec:scalar}).

For example, let $m=\lfloor N^{3/2}\rfloor$ and $\delta=N^{-2}$.
With probability tending to one as $N\to\infty$, the optimal error
for exact observations is of order $N^{-1/4}$. To retain this accuracy
at depth $L$ we can tolerate noise of order $N^{-1/4}/L$. Once
$L\eta$ exceeds $N^{-1/4}$, increasing the number of measurements in
the first layer alone can no longer improve the order of the error.
Here we assume throughout that $M$ satisfies the sufficient bound
in Theorem~\ref{main:compression} for the chosen value of $m$.
The optimal order of the required width remains open.

The equality of the noiseless errors holds much more generally.
In Section~\ref{sec:expanded} we prove it for any nonempty compact input set
and give an upper bound in terms of its Gaussian width. For the
nuclear-norm ball this bound matches the lower bounds coming from
the sections and from the segment considered above.

\subsection{Related work and scope}\label{subsec:related}

The example of the segment $[-1,1]u$ illustrates the close connection
of our problem with the study of lengths and angles in random neural
networks. On each of the two rays it suffices to control the length
of the image of a single unit vector. The normalization we use goes
back to He, Zhang, Ren and Sun \cite{HeZhangRenSun2015}. For precisely
this choice of Gaussian weights and vanishing biases, Arpit and
Bengio \cite{ArpitBengio2019} studied the simultaneous preservation
of lengths on a finite data set. The same initialization for hidden
layers of equal width occurs in the work of Allen-Zhu, Li and Song
\cite[Definition~2.3]{AllenZhuLiSong2019} on the training of deep
networks.

As soon as both rays are admitted, one also has to understand how the
angle between their images evolves from one layer to the next. This
question has been studied in detail by Jakub and Nica
\cite{JakubNica2024}. In fact, if one uses the same standard Gaussian
matrices, multiplying their post-activation vector in layer $\ell$ by
$\sqrt{2/m_\ell}$ gives our vector $h_\ell$ (see
\cite[Table~2]{JakubNica2024}). The two processes of angles therefore
agree whenever the vectors are nonzero. While in the infinite-width
limit the next angle is determined by the present one via
\eqref{eq:psi-intro}, at finite width this transition is random.
Jakub and Nica \cite[Theorem~1 and Corollary~2]{JakubNica2024}
study the large-width behaviour of $\log\sin^2\theta_{\ell+1}$
given the incoming angle $\theta_\ell$. At finite width a little
care is needed with this logarithm. If $0<\theta_\ell<\pi$, the
probability that a prescribed neuron is active on both inputs and
all other neurons are inactive on both is
$((\pi-\theta_\ell)/(2\pi))^{m_{\ell+1}}$. On this event the two
outputs are nonzero and collinear, so the logarithm is $-\infty$.
In our proofs we take logarithms only on events on which the relevant
angles are positive.

For the same ReLU activation, Li and Nica
\cite[Theorem~4.1]{LiNica2024} obtain a diffusion limit for the
rescaled correlation deficit $\ell^2(1-\cos\theta_\ell)$ of a pair
of inputs when $\ell=\lfloor tm\rfloor$ and $t$ stays away from zero.
Here we are interested in depths $L=o(m)$. To locate the jumps we
need to distinguish the images of different initial angles on the
scale $L^{-2}$, uniformly over all input pairs for the same realization
of the network. The lengths of their images also enter the problem.

In passing from angles to recovery one has to be somewhat careful.
For instance, we prove in Theorem~\ref{thm:radial} that for a fixed
unit vector $u$ and a common width $m$ satisfying $\sqrt m\ll L\ll m$,
\begin{equation}\label{eq:radial-intro}
 \frac{\norm{h_L(u)-h_L(-u)}_2}
      {\norm{\ph(u)-\ph(-u)}_{\cH_L}}
 \longrightarrow\infty\qquad\text{in probability}.
\end{equation}
The difference of the lengths of the two random vectors alone suffices
to explain this discrepancy. One might therefore expect that the two
signs are easier to distinguish than the kernel calculation suggests.
If the length of the input is unknown, however, we may shorten the
longer image vector by shortening the corresponding input, leaving the
angle unchanged. Indeed, \eqref{eq:finite-line-intro} shows that
the kernel predicts the optimal error on the whole segment to within
a factor tending to one, even in the regime of \eqref{eq:radial-intro}.
We shall use the same freedom to vary the two lengths in proving the
lower bound in \eqref{eq:finite-intro}. For related results on the
dependence of fluctuations on depth and width we refer to Hanin and
Nica \cite{HaninNica2020} for products of random matrices and to Li,
Nica and Roy \cite{LiNicaRoy2022} for covariance processes with
depth-dependent activation functions.

If the only possible inputs are $u$ and $-u$, the recovery error
is one precisely when the noise level is at least half the distance
between their images. Below this threshold it is zero. Theorem~\ref{thm:two-point} gives the exact width
needed to locate this threshold on the scale of \eqref{eq:mr-jump}.
As $L\to\infty$, the difference between the threshold and $a_L$,
multiplied by $L^2$, tends to zero in probability if and only if
$m/L^3\to\infty$.

If we wish to distinguish the two signs using only the directions
of the activation vectors, the optimal separation margin is half
the distance between these directions. It is $1/\sqrt2$ after the
first layer whenever both images are nonzero. After $L$ layers of
common width $m$ it is asymptotic in probability to $3\pi/(2L)$
as $L\to\infty$ with $L=o(m)$ (see Remark~\ref{rem:margin}).
The assumption on
the biases is relevant here. For instance, Dirksen, Genzel, Jacques
and Stollenwerk \cite{DirksenGenzelJacquesStollenwerk2022} showed
how two random ReLU layers with random biases can make two classes
linearly separable.

Even for the limiting kernel the first-order asymptotics of the angle
leave open the question of how to distinguish the various transitions
in Figure~\ref{fig:profiles}. The logarithmic term in the expansion of
the correlation obtained by Hayou, Doucet and Rousseau
\cite[Supplement, Appendix Lemma~1]{HayouDoucetRousseau2022} gives
a correction of order $(\log L)/L^2$ to the distance. For our purposes
it is important to go one step further. In Section~\ref{sec:asymptotic}
we show that, locally uniformly in $0<t\le1$,
\[
 \frac{3\pi}{2b_L(t)}
  = L+\frac32\log L+C(2\arcsin t)+O\!\left(\frac{\log L}{L}\right),
\]
where $C$ is continuous and strictly decreasing. Thus it is only on
the finer scale $L^{-2}$ that two different fixed initial angles can
be distinguished. The sign of the next term even enters the determination
of the value of the limiting error at a discontinuity.

The recovery of the input of a known network has also been studied
in connection with generative models. We refer to Hand and Voroninski
\cite{HandVoroninski2018} for recovery from linear measurements of
the output, to Lei, Jalal, Dhillon and Dimakis
\cite{LeiJalalDhillonDimakis2019} for layerwise inversion, and to
Joshi, Li, Plan and Y{\i}lmaz \cite{JoshiLiPlanYilmaz2021} for
guarantees for the PLUGIn iteration under noise independent of the
weights. In the language of information-based complexity our problem
concerns noisy nonlinear information (see \cite{KriegUllrich2026}).
In the recent work of Krieg, Novak, Plaskota and Ullrich
\cite[Theorems~2--3]{KriegNovakPlaskotaUllrich2026} the measurements
may be chosen adaptively, take values in $[-1,1]$ and are subject to
coordinatewise errors. In \eqref{eq:risk-intro} the information mapping
is prescribed by the network, the noise is bounded in Euclidean norm
and only the recovery mapping is at our disposal.

For exact observations the question of invertibility leads naturally
to the study of injectivity (see \cite{PuthawalaEtAl2022} and,
for the Gaussian threshold, \cite{MaillardEtAl2025,Xie2026}). Of
particular relevance here is a result of Paleka
\cite[Theorem~5.1]{Paleka2021} on networks which first increase the
dimension and subsequently keep the width constant. This is precisely
the architecture in Theorem~\ref{main:compression} if we regard the output of
the first layer as the input of the remaining network. In the presence
of noise we need a quantitative estimate of how much this network can
contract distances. The complementary question of how much distances
can increase is treated in \cite[Corollary~E.5]{DirksenEtAl2026}.

For a single layer, lower Lipschitz estimates have been obtained by
Puthawala et al.\ \cite{PuthawalaEtAl2022} and, by means of frame
theory, by Freeman and Haider \cite{FreemanHaider2026}. Xia and Zhou
\cite[Theorem~3.1]{XiaZhou2026} control relative distances on cones
in terms of the Gaussian width of their normalized differences. The
cone generated by the nuclear-norm ball is the whole matrix space,
on which a compressive layer necessarily identifies distinct points.
On the ball itself we can ask instead how far apart two such points
can be. For subsets of the Euclidean unit sphere, Giryes, Sapiro and
Bronstein \cite[Theorems~1 and~2]{GiryesSapiroBronstein2016} gave a
reconstruction bound in terms of Gaussian mean width for one noiseless
layer. On subsets of the Euclidean unit ball the estimates of
G\"ulc\"u and G\"ung\"or \cite[Corollary~2]{GulcuGungor2019} give,
after rescaling, the factors $1/2$ and $1$ for squared distances up
to an additive error. These are precisely $a_1^2$ and $1$ in
Theorem~\ref{thm:bilip}.

\subsection{Geometric viewpoint and proof strategy}\label{subsec:geometric-viewpoint}

For a nonlinear information mapping $\Phi$ and an observation $z\in Y$
the role of the affine section appearing at the beginning of the paper
is taken over by the set
\[
 K_z=\{x\in K:\norm{\Phi(x)-z}_Y\le\eta\}.
\]
The best possible error for this particular observation is the radius
of a smallest Euclidean ball containing $K_z$, provided $K_z$ is
nonempty. By considering pairs of points we obtain only half its
diameter as a lower bound. Already the three vertices of an equilateral
triangle show that the two quantities can differ.

For the kernel map we use the extension theorem of Kirszbraun and
Valentine \cite{Kirszbraun1934,Valentine1945}. On the ball it suffices
to extend the inverse of $\ph$ to the ambient Hilbert space, preserving
its Lipschitz constant $1/a_L$. On the sphere this argument would
give us exactly the estimate we wish to improve. The point is that we
may extend the inverse separately on each of the sets $\ph(K_z)$. On
such a set, a restriction on the angles between feasible inputs yields
a better Lipschitz constant. The geometry of the points of contact enters
when we determine for which angles this bound is attained.

For the passage to finite widths we use a variational description of
the enclosing radius in terms of pairwise distances. To locate the
jumps we have to distinguish noise levels separated by order $L^{-2}$.
Here we use the fact that, once two directions are close, the relative
changes in the lengths of their images under the next random layer
are strongly correlated. We can therefore estimate the difference of
the two lengths more accurately than either length separately.

In the compressive setting the radius of the central section leads
to a lower bound in terms of Gelfand numbers. For Schatten classes
we use \cite{CarlDefant1997,ChavezDominguezKutzarova2015,HinrichsProchnoVybiral2021,ProchnoStrzelecki2022}.
Conversely, we show by a small-ball argument that a Gaussian ReLU
layer separates, with high probability, all pairs in $K$ whose
distance exceeds a constant multiple of $w(K)/\sqrt m$, where $w(K)$
denotes the Gaussian width of $K$. On the nuclear-norm ball the two
bounds match in the nontrivial range. Gelfand numbers and Lipschitz
extension have also been used in approximation by neural networks
(see \cite[Section~3.5]{SiegelXu2024},
\cite[Section~5]{SchneiderUllrichVybiral2026} and
\cite{MurariFuruyaSchonlieb2026}). Here both tools are applied to
the recovery of the input of a fixed network.

To control how much of this separation is preserved by the subsequent
layers we use the range-restricted weight distribution condition of
Cocola \cite[Definition~4.3]{Cocola2022}. A local inverse estimate
follows from \cite[Propositions~C.2 and~C.4]{Cocola2022}. The idea of
our global estimate is to consider the last layer at which the angle
between the two representations exceeds a suitably chosen multiple
of $1/L$. At that layer the angle itself gives the required lower
bound on the distance. For the remaining layers it suffices to retain
the neurons which are active for both inputs.

\subsection{Organization}

After the preliminaries in Section~\ref{sec:preliminaries}, we introduce
the recovery model and derive the limiting kernel in Section~\ref{sec:recovery}.
In Sections~\ref{sec:kernel} and~\ref{sec:exact} we prove the kernel
part of Theorem~\ref{main:cost} and locate the first antipodal jump.
Section~\ref{sec:asymptotic} contains the proof of Theorem~\ref{main:profile}.
We complete the proof of Theorem~\ref{main:jumps} in Section~\ref{sec:dimension}.
Section~\ref{sec:finite} compares distances and recovery on a line
and proves \eqref{eq:finite-line-intro}. In Section~\ref{sec:compression}
we turn to compression and in Section~\ref{sec:expanded} we prove
Theorem~\ref{main:compression}.
We conclude in Section~\ref{sec:further} with open questions.

\section{Preliminaries}\label{sec:preliminaries}

We fix our notation and recall why a ReLU network with vanishing
biases acts linearly on each ray through the origin.

\subsection{Notation}\label{subsec:notation}
All Hilbert spaces are real and $1/\infty=0$. We write
\[
 \norm{x}_p=\Big(\sum_i|x_i|^p\Big)^{1/p}\quad(0<p<\infty),
 \qquad \norm{x}_\infty=\max_i|x_i|.
\]
We use $\bp$ and $\sph$ also in the quasi-normed range $0<p<1$. We reserve $S^{d-1}=\mathbb S_2^{d-1}$ for Euclidean unit directions. For $x\ne0$ write $\widehat x=x/\norm{x}_2$. The half-chord between two directions $u,v$ is $\norm{u-v}_2/2=\sin(\theta/2)$, where $\theta$ is their angle.

For real $N\times N$ matrices we use the Frobenius inner product. The Schatten space $\cS_p^N$ is equipped with $\norm{X}_{\cS_p}=\norm{(s_i(X))_{i=1}^N}_p$, where $s_1(X)\ge\cdots\ge s_N(X)\ge0$ are the singular values. We denote its unit ball by $B_{\cS_p^N}$ and its unit sphere by $\mathbb S_{\cS_p^N}$. The case $p=2$ gives the Frobenius norm $\norm{X}_F$.

Constants denoted by $c,C$ may change from line to line. A subscript indicates an allowed dependence. We write $u\lesssim v$ when $u\le Cv$ for an absolute constant, and $u\asymp v$ when both comparisons hold. We write $u_n\ll v_n$ or $v_n\gg u_n$ when $u_n/v_n\to0$. All logarithms are natural.

\subsection{Some Background on Deep Neural Networks}\label{subsec:background}
Let us return to the measurement procedure described in the
introduction. Each coordinate of the vector obtained after the first
step is the output of a single \emph{ReLU neuron}. In general, such
a neuron maps an input $v\in\R^k$ to the scalar
\[
  \sigma(\ip{w}{v}+b),\qquad \sigma(t)=t_+=\max\{t,0\}.
\]
The vector $w\in\R^k$ is called the \emph{weight vector} and the
additive constant $b\in\R$ the \emph{bias} of the neuron. The scalar
$\ip{w}{v}+b$ is its \emph{pre-activation}. The neuron is said to be
\emph{active} if this quantity is positive. For $w\ne0$, the hyperplane
$\ip{w}{v}+b=0$ separates the region where the neuron returns zero
from the region where it agrees with the affine functional
$v\mapsto\ip{w}{v}+b$.

A \emph{layer} consists of neurons acting in parallel on the same
input. Their number $n$ is the \emph{width} of the layer, and the
vector of their outputs is its \emph{activation vector}. The layer
is \emph{fully connected} if each neuron receives all $k$ coordinates
of $v$. Arranging the weight vectors as the rows of a matrix
$W\in\R^{n\times k}$ and collecting the biases in a vector
$\boldsymbol b\in\R^n$, we can write the layer as the map
\[
  v\longmapsto\sigma(Wv+\boldsymbol b)
       =P_{\R_+^n}(Wv+\boldsymbol b).
\]
Here $\sigma$ acts coordinatewise and $P_{\R_+^n}$ is the Euclidean
metric projection onto the nonnegative orthant. Thus a ReLU layer
is an affine map followed by projection onto a fixed closed convex
cone.

In a \emph{feedforward network} the activation vector of one layer
serves as the input to the next. We call the number $L$ of ReLU
layers the \emph{depth} of the network and denote their widths by
$m_1,\ldots,m_L$. Putting $m_0=d$, we write the $\ell$th layer as
\[
  T_\ell\colon\R^{m_{\ell-1}}\to\R^{m_\ell},\qquad
  T_\ell(v)=\sigma(W_\ell v+\boldsymbol b_\ell),
\]
where $W_\ell\in\R^{m_\ell\times m_{\ell-1}}$ and
$\boldsymbol b_\ell\in\R^{m_\ell}$. The first $\ell$ layers together
define the \emph{representation map at depth $\ell$},
\[
  h_\ell\colon\R^d\to\R^{m_\ell},\qquad
  h_\ell=T_\ell\circ h_{\ell-1}=T_\ell\circ\cdots\circ T_1,
  \qquad 1\le\ell\le L,
\]
with $h_0=\Id_{\R^d}$. Thus $h_\ell(x)$ is the activation vector
in layer $\ell$, also called the representation of $x$ at depth
$\ell$. Since $\sigma$ takes only nonnegative values, we have
$h_\ell(\R^d)\subseteq\R_+^{m_\ell}$ for every $\ell\ge1$.

In a binary classification
problem one might predict a label from the sign of
$\ip{w}{h_L(x)}+b$. This last affine functional is called a
\emph{readout}. Our observation for reconstruction is the full
vector $h_L(x)$, possibly perturbed by noise. No readout is
included in $L$.

In the \emph{random ReLU network} studied here, all entries of the
matrices $W_1,\ldots,W_L$ are independent, with distribution
$N(0,2/m_\ell)$ in layer $\ell$, and $\boldsymbol b_\ell=0$ for
every $\ell$. Thus each neuron simply returns the positive part of
a Gaussian linear measurement of its input. We draw the matrices
once and use the same matrices for all inputs. The decoder knows
this realization. The probability in our finite-network results
refers to this initial draw. Once the weights are fixed, the
reconstruction problem is deterministic.

The zero biases have a useful geometric consequence. In the first layer the hyperplanes through the origin with normals given by the rows of $W_1$ divide $\R^d$ into polyhedral cones. On each cone the layer acts linearly, retaining the active rows and replacing the others by zero. Every subsequent layer subdivides these cones according to the signs of its pre-activations. The resulting map is continuous, piecewise linear and positively homogeneous. In particular,
\[
 h_\ell(tu)=t h_\ell(u)\quad(t\ge0),\qquad
 \ip{h_1(u)}{h_1(-u)}=0 .
\]
Indeed, each first-layer neuron can be active on at most one of $u$ and $-u$. In later layers a neuron can be active on both representations. This explains why, in our example of the segment $[-1,1]u$, the sign of the unknown coefficient can be read off from the support of a nonzero first-layer vector.

For a simple deterministic example, take $d=1$ and the two weight matrices
\[
 W_1=\begin{pmatrix}1\\-1\end{pmatrix},\qquad W_2=\begin{pmatrix}1&1\end{pmatrix}.
\]
Then $h_1(t)=(t_+,(-t)_+)$ and $h_2(t)=|t|$. Subtracting the two coordinates of $h_1(t)$ recovers $t$ exactly. The second layer preserves its magnitude but loses the sign. In the random networks of Section~\ref{sec:expanded}, the first layer maps both rays of a fixed line to nonzero vectors with probability $1-2^{1-m}$, where $m$ is its width. On this event, sufficiently wide later layers retain the sign with high probability. The difficulty is to read it in the presence of noise.

\section{Optimal recovery and the network model}\label{sec:recovery}

Given a noisy observation, we would like to know how far apart two inputs
giving rise to this observation can be. We first recall the relation
between this quantity and the optimal error of recovery and then give a
formula for the latter involving at most $d+1$ inputs. Both descriptions
will be useful when comparing a random network with its limiting kernel.

\subsection{Recovery radii and indistinguishable pairs}

Let $K$ be a nonempty bounded subset of a finite-dimensional Hilbert space $H$, let $Y$ be a Hilbert space, and let $\Phi:K\to Y$. We use \eqref{eq:risk-intro}, with the norm of $H$ in place of $\norm{\cdot}_2$, as the definition of $\risk{\Phi}{K}{\eta}$. No regularity or computational restriction is imposed on the decoder. All lower bounds therefore apply to any more restricted class of decoding procedures.

For $t\ge0$, define the inverse modulus
\begin{equation}\label{eq:omega}
 \omega_{\Phi,K}(t)
 =\sup\bigl\{\norm{x-y}_H:x,y\in K,\ \norm{\Phi(x)-\Phi(y)}_Y\le t\bigr\}.
\end{equation}
At zero noise, $\tfrac12\omega_{\Phi,K}(0)$ is the supremum of the half-diameters of the fibres of $\Phi$. Minimizing this quantity over restrictions to $K$ of continuous maps $H\to\R^m$ gives the continuous co-width discussed by Krieg, Novak, and Ullrich \cite[Section~6.2.3]{KriegNovakUllrich2025}, together with its relation to Gelfand and manifold widths. We keep the representation fixed and study its reconstruction error as the noise level and network depth vary.

The following standard comparison will also fix the factor of two in the noise convention.

\begin{lemma}\label{lem:modulus}
For every $\eta\ge0$,
\[
 \tfrac12\omega_{\Phi,K}(2\eta)
 \le\risk{\Phi}{K}{\eta}
 \le\omega_{\Phi,K}(2\eta).
\]
If $K$ is contained in the ball of radius $R$ centred at the origin, then $\risk{\Phi}{K}{\eta}\le R$.
\end{lemma}
\begin{proof}
If $\norm{\Phi(x)-\Phi(y)}_Y\le2\eta$, the midpoint $z=(\Phi(x)+\Phi(y))/2$ is a permissible observation for both $x$ and $y$. For every decoder, one of the two errors at $z$ is at least $\norm{x-y}_H/2$. Taking the supremum gives the lower bound. For the upper bound, choose any point of the feasible set
\[
 K_z=\{x\in K:\norm{\Phi(x)-z}_Y\le\eta\}
\]
whenever it is nonempty. Every two points of $K_z$ have feature distance at most $2\eta$. The last assertion follows by taking the decoder identically zero.
\end{proof}

For noiseless information, an injective postprocessing does not change the feasible fibres.

\begin{proposition}\label{prop:postprocess}
Let $Z$ be a Hilbert space and let $\Psi:\Phi(K)\to Z$. Then
\[
 \risk{\Psi\circ\Phi}{K}{0}\ge\risk{\Phi}{K}{0}.
\]
Equality holds if $\Psi$ is injective on $\Phi(K)$. In particular, an injective representation has zero noiseless error.
\end{proposition}
\begin{proof}
Any decoder of $\Psi\circ\Phi$ induces a decoder of $\Phi$ by composition with $\Psi$. If $\Psi$ is injective, its inverse on $\Psi(\Phi(K))$ gives the converse construction. Values outside the set of possible noiseless observations are immaterial.
\end{proof}

By the Kirszbraun--Valentine theorem, every $b$-Lipschitz map from a subset of a real Hilbert space into another real Hilbert space extends to the whole domain with the same Lipschitz constant \cite{Kirszbraun1934,Valentine1945}. In particular, if
\begin{equation}\label{eq:inverse-lip}
 \norm{\Phi(x)-\Phi(y)}_Y\ge a\norm{x-y}_H
 \qquad(x,y\in K)
\end{equation}
for $a>0$, then the inverse on $\Phi(K)$ extends to a decoder satisfying
\begin{equation}\label{eq:kir-risk}
 \risk{\Phi}{K}{\eta}\le\eta/a.
\end{equation}
For spheres, applying the extension theorem separately on each feasible image will improve this bound.

\subsection{A finite-dimensional formula for recovery}\label{subsec:variance}

For a tuple $y=(y_0,\ldots,y_d)$ in a Hilbert space put
\[
 V(y)=\max_{\lambda_i\ge0,\ \sum_i\lambda_i=1}
       \frac12\sum_{i,j=0}^d\lambda_i\lambda_j\norm{y_i-y_j}^2 .
\]
This is the squared radius of its smallest enclosing ball (see also \cite[Theorem~1(b)]{LimMcCann2022}). Indeed, the expression is the variance about the weighted mean and can only increase if one computes the mean squared distance about any other point. Taking that point to be the centre of the ball gives the upper bound. Conversely, the centre belongs to the convex hull of the points on the boundary. Otherwise strict separation would allow a small shift decreasing the radius. Weights representing the centre by these points give equality.

The following proposition allows us to use this description twice,
once for the inputs and once for their images. In particular, the number
of points needed to determine the error depends only on the dimension
of the input space, even if the image lies in an infinite-dimensional
Hilbert space.

\begin{proposition}\label{prop:variance}
If $K\subset\R^d$ is nonempty and compact and $\Phi:K\to Y$ is continuous, then
\begin{equation}\label{eq:variance}
 \risk{\Phi}{K}{\eta}^2
  =\max\{V(x):x\in K^{d+1},\ V(\Phi(x_0),\ldots,\Phi(x_d))\le\eta^2\}.
\end{equation}
In particular the error is nondecreasing and right-continuous in $\eta$.
\end{proposition}
\begin{proof}
The optimal error is the supremum of the enclosing radii of the nonempty sets $K_z$ in Lemma~\ref{lem:modulus}, since one may return their respective centres. Each such set is compact. Its centre again lies in the convex hull of the contact points, by the same separation argument and compactness. By Carath\'eodory's theorem at most $d+1$ contact points suffice to represent it. Repeating entries if necessary gives a tuple with the same radius. Conversely, a tuple belongs to some $K_z$ precisely when its image fits in a ball of radius $\eta$. This proves \eqref{eq:variance}. Compactness and continuity give attainment and, by passing to a subsequence of maximizers along decreasing noise levels, right continuity.
\end{proof}

\subsection{Normalization and the representation kernel}\label{subsec:normalization}

Write the weight matrices of Section~\ref{subsec:background} as $W_\ell=\sqrt{2/m_\ell}\,G_\ell$, so the entries of all $G_\ell$ are independent standard Gaussian random variables. Positive homogeneity of $\sigma$ gives
\begin{equation}\label{eq:network}
 h_0(x)=x,
 \qquad h_\ell(x)=\sqrt{\frac2{m_\ell}}\,
       \sigma(G_\ell h_{\ell-1}(x)),
 \qquad 1\le\ell\le L.
\end{equation}
For a standard Gaussian row $g$ and a fixed vector $v$ we have $\E\sigma(\ip{g}{v})^2=\norm{v}_2^2/2$ by symmetry. Summing over the rows gives
\begin{equation}\label{eq:norm-mean}
 \E\bigl[\norm{h_\ell(x)}_2^2\mid h_{\ell-1}(x)\bigr]
 =\norm{h_{\ell-1}(x)}_2^2.
\end{equation}
Thus the expected squared norm is preserved at every layer. We call the network equal-width when $m_1=\cdots=m_L=m$.

The output normalization is part of the recovery model. For every $s>0$, rescaling observations and decoders gives
\begin{equation}\label{eq:output-scaling}
 \risk{s\Phi}{K}{\eta}=\risk{\Phi}{K}{\eta/s}.
\end{equation}
The two variance conventions of He et al.\ \cite[equations~(10) and~(14)]{HeZhangRenSun2015} can be compared exactly in our setting. In \eqref{eq:network} the denominator is the number $m_\ell$ of outputs of layer $\ell$ (the \emph{fan-out}). If we use the number $m_{\ell-1}$ of inputs (the \emph{fan-in}) and the same standard Gaussian matrices, then $\widetilde h_0(x)=x$ and
\[
 \widetilde h_\ell(x)
 =\sqrt{\frac{2}{m_{\ell-1}}}\,
   \sigma(G_\ell\widetilde h_{\ell-1}(x))
 =\sqrt{\frac{m_\ell}{d}}\,h_\ell(x).
\]
Indeed, by positive homogeneity the factors $\sqrt{m_j/m_{j-1}}$ multiply to $\sqrt{m_\ell/d}$. All angles between nonzero representations agree under the two conventions. For absolute output noise, \eqref{eq:output-scaling} gives
\[
 \risk{\widetilde h_L}{K}{\eta}
 =\risk{h_L}{K}{\sqrt{d/m_L}\,\eta}.
\]
In particular, at fixed input and final dimensions the conversion is independent of the intervening widths and of the depth. Both choices scale every output by a common deterministic factor relative to the unscaled network. Dividing each output by its own length would discard the input magnitude along each ray. We use this latter operation only when studying directions, as in Remark~\ref{rem:margin}.

We now derive the kernel introduced in Section~\ref{intro:cost}.
For $-1\le t\le1$ let
\begin{equation}\label{eq:psi-intro}
 \psi(t)=\frac{\sqrt{1-t^2}+(\pi-\arccos t)t}{\pi},
 \qquad F_0(t)=t,\qquad F_\ell=\psi\circ F_{\ell-1}\quad(\ell\ge1).
\end{equation}
One application of $\psi$ accounts for a single layer. Indeed, fix two
nonzero vectors $v,w$ entering the same layer. Each standard Gaussian row $g$ produces two centred Gaussian variables $\ip{g}{v}$ and $\ip{g}{w}$ with correlation $t=\ip{v}{w}/(\norm{v}_2\norm{w}_2)$. The Gaussian ReLU covariance identity \cite{ChoSaul2009} reads
\begin{equation}\label{eq:relu-covariance}
 2\E[\sigma(U)\sigma(V)]=\psi(t),
\end{equation}
where $U,V$ are the two variables divided by their respective standard deviations. The inner product of the output vectors in \eqref{eq:network} is an average over the rows. Its conditional mean is therefore $\norm{v}_2\norm{w}_2\psi(t)$. By Cauchy--Schwarz and the Gaussian fourth moment, its conditional variance is at most $12\norm{v}_2^2\norm{w}_2^2/m_\ell$. This also holds if either input is zero, in which case the mean is zero.

For fixed depth $L$ and a fixed finite set of inputs, the Gram matrix
of the final activation vectors therefore converges in probability,
as all widths tend to infinity, to the matrix with entries
\begin{equation}\label{eq:relu-kernel}
 k_L(x,y)=\norm{x}_2\norm{y}_2
 F_L\!\left(\frac{\ip{x}{y}}{\norm{x}_2\norm{y}_2}\right)
 \qquad(x,y\ne0),
\end{equation}
where $k_L(x,y)=0$ if $x=0$ or $y=0$. Indeed, the diagonal entries at each layer are bounded in probability by \eqref{eq:norm-mean}. On the event that both incoming lengths are at most $B$, the conditional variance is at most $12B^4/m_\ell$. Applying Chebyshev's inequality conditionally and then letting $B$ tend to infinity shows that each inner product differs from its conditional mean by a term tending to zero in probability. This mean is a continuous function of the two squared lengths and the inner product in the preceding layer, so induction gives the assertion.

The limiting Gram matrix is positive semidefinite for every finite
set of inputs. Thus we may take $\cH_L$ to be the completion of the
span of the functions $k_L(x,\cdot)$ with respect to the inner
product determined by $\ip{k_L(x,\cdot)}{k_L(y,\cdot)}=k_L(x,y)$.
With $\ph(x)=k_L(x,\cdot)$, \eqref{eq:relu-kernel} gives
\begin{equation}\label{eq:feature-norm}
 \norm{\ph(x)}_{\cH_L}=\norm{x}_2,
 \qquad \ph(tx)=t\ph(x)\quad(t\ge0).
\end{equation}
In particular, the quantities defined in \eqref{eq:a-intro} and
\eqref{eq:half-feature} satisfy
\[
 a_L=\sqrt{\frac{1-F_L(-1)}2},\qquad
 b_L(t)=\sqrt{\frac{1-F_L(1-2t^2)}2}\qquad(0\le t\le1).
\]
We can now make precise a distinction that will matter at the jumps
in Theorem~\ref{main:jumps}. For fixed $d,L$ and compact $K$, the
distances converge uniformly in probability on $K\times K$ as all
widths tend to infinity. Indeed, the conditional moment estimate
\eqref{eq:increment-moment} below gives
\[
 \E\norm{h_L(x)-h_L(y)}_2^{2q}
 \le \prod_{\ell=1}^L(1+C_q/m_\ell)\,\norm{x-y}_2^{2q}
 \qquad(q>2d,\ q\in\N).
\]
On a ball containing $K$ take $2^{-j}$-nets of size $O_K(2^{jd})$.
By Markov's inequality, the probability that a pair from consecutive
nets at distance at most $2^{1-j}$ has image distance greater than
$2^{-j/2}$ at any scale $j\ge J$ is at most
$C_{K,q,L}\sum_{j\ge J}2^{(2d-q)j}$. Telescoping along nearest
net points bounds the approximation error by $O(2^{-J/2})$ outside
this event. Apply the finite-set convergence at level $J$, use
continuity of the kernel distance, and then let $J\to\infty$.
By \eqref{eq:transfer-add} below the optimal errors therefore converge
in probability at every continuity point of the kernel error.

At a jump even two inputs suffice to see what may go wrong. Take
$d=L=1$, $K=\{-1,1\}$ and $\eta=a_1=1/\sqrt2$. Since
$\sigma(t)-\sigma(-t)=t$, we have, for independent standard Gaussians $Z_i$,
\[
 \norm{h_1(1)-h_1(-1)}_2^2=\frac2m\sum_{i=1}^m Z_i^2,\qquad
 \risk{h_1}{K}{a_1}=\mathbf1_{\{\sum_{i=1}^m Z_i^2\le m\}} .
\]
Indeed, the two closed observation balls intersect precisely on the
indicated event. The central limit theorem gives convergence in
distribution to a Bernoulli random variable of parameter $1/2$,
whereas the kernel error at $a_1$ is one. This is why we evaluate
the random error in \eqref{eq:mr-jump} at the threshold of the
realized network.

\section{The geometry of the iterated ReLU kernel}\label{sec:kernel}

For nonzero $x=ru$ and $y=sv$, with $r,s>0$ and $u,v\in S^{d-1}$, the feature distance is
\begin{equation}\label{eq:d-formula}
 d_L(x,y)^2
 :=\norm{\ph(x)-\ph(y)}_{\cH_L}^2
 =(r-s)^2+2rs\bigl(1-F_L(\ip{u}{v})\bigr).
\end{equation}
The formula extends in the natural way when one of the points is zero. It separates the contribution of the lengths from that of the directions. Along a ray the feature map preserves distances exactly. For inputs of equal length the entire distance comes from their angle, which decreases under each ReLU iteration whenever it is positive.

For two unit vectors with inner product $t$, the ratio of the squared
distances after and before applying $\ph$ is the slope of a chord of
the graph of $F_L$. We shall use the following simple consequence of
convexity.

\begin{lemma}\label{lem:quotient}
For every integer $L\ge0$, the function $F_L$ is increasing and convex on $[-1,1]$, satisfies $F_L(1)=1$, and has left derivative $F_L'(1)=1$. Moreover,
\[
 Q_L(t):=\frac{1-F_L(t)}{1-t},\qquad -1\le t<1,
\]
is nondecreasing, strictly so for $L\ge1$, and takes values in $[a_L^2,1]$, where $a_0=1$.
\end{lemma}
\begin{proof}
For $-1<t<1$,
\[
 \psi'(t)=1-\frac{\arccos t}{\pi},
 \qquad
 \psi''(t)=\frac1{\pi\sqrt{1-t^2}}.
\]
Thus $\psi$ is increasing and convex, fixes one, and has derivative one at that endpoint. These properties are preserved under composition. For a convex function, the slope of a chord ending at a fixed right endpoint is nondecreasing as the other endpoint moves to the right. For $L\ge1$, $F_L$ is strictly convex, giving strict monotonicity of $Q_L$. Its value at $-1$ is $a_L^2$, and its limit at one is $F_L'(1)=1$.
\end{proof}

It follows that, among pairs of unit vectors, the largest relative
contraction occurs for antipodal points. The decomposition
\eqref{eq:d-formula} extends the bounds for unit vectors to the
whole space.

\begin{numberedtheorem}\label{thm:bilip}
For all $x,y\in\R^d$,
\begin{equation}\label{eq:bilip}
 a_L\norm{x-y}_2\le d_L(x,y)\le\norm{x-y}_2.
\end{equation}
Both constants are optimal. If $u\in S^{d-1}$ and $r\ge0$, then
\begin{equation}\label{eq:antipodal}
 d_L(ru,-ru)=2r a_L.
\end{equation}
\end{numberedtheorem}
\begin{proof}
The Euclidean identity
\[
 \norm{ru-sv}_2^2=(r-s)^2+2rs(1-\ip{u}{v})
\]
and Lemma~\ref{lem:quotient} give \eqref{eq:bilip}, since $a_L\le1$. The upper constant is attained by points on the same ray, including zero and a nonzero point. The lower constant is attained by equal-radius antipodal points, as follows directly from \eqref{eq:d-formula}.
\end{proof}

For Euclidean unit directions, introduce the angle map
\begin{equation}\label{eq:g}
 g(\theta)=\arccos\bigl(\psi(\cos\theta)\bigr),\qquad0\le\theta\le\pi.
\end{equation}
It is continuous and strictly increasing, and $0<g(\theta)<\theta$ for $0<\theta\le\pi$. If the input angle is $\theta$, then the feature angle is $g^{\circ L}(\theta)$, so
\begin{equation}\label{eq:angular-distance}
 d_L(u,v)=2\sin\!\left(\frac{g^{\circ L}(\theta)}2\right),
 \qquad\theta=\arccos\ip{u}{v}.
\end{equation}

Equivalently, if $h=\norm{u-v}_2/2$ then $b_L(h)$ in \eqref{eq:half-feature} is the half-chord of the two output directions and $b_L=b_1^{\circ L}$. Put $q_L(0)=1$ and
\[
 q_L(h)=\frac{h}{b_L(h)}=Q_L(1-2h^2)^{-1/2}\qquad(0<h\le1).
\]
By Lemma~\ref{lem:quotient} this is continuous and nondecreasing, strictly increasing for $L\ge1$. For nonzero $x=\rho u$ and $y=\sigma v$ with $u,v$ unit vectors and
$\rho,\sigma>0$ put $h=h(x,y)=\norm{u-v}_2/2$. We shall use the identities
\begin{equation}\label{eq:chords}
 \begin{aligned}
 \norm{x-y}_2^2&=(\rho-\sigma)^2+4\rho\sigma h^2,\\
 d_L(x,y)^2&=(\rho-\sigma)^2+4\rho\sigma b_L(h)^2.
 \end{aligned}
\end{equation}
In particular $\norm{x-y}_2\le q_L(h)d_L(x,y)$. This refines the lower bound in Theorem~\ref{thm:bilip} when the input angle is restricted.

How does the error change when we add a layer? At fixed noise it
can only increase. If we decrease the noise at the same rate as the
distance between two prescribed directions, a different monotonicity
comes into play.

\begin{proposition}\label{prop:monotone}
Let $K\subset\R^d$ be nonempty and compact and write
$E_L(\eta)=\risk{\ph}{K}{\eta}$. For $L\ge0$ and $s\ge0$,
\begin{equation}\label{eq:monotone}
 E_L(s)\le E_{L+1}(s),\qquad
 E_{L+1}(s a_{L+1})\le E_L(s a_L).
\end{equation}
If $r=\min_{x\in K}\norm{x}_2>0$, then for every $t\in[0,1]$,
\[
 E_{L+1}(r b_{L+1}(t))\le E_L(r b_L(t)).
\]
\end{proposition}
\begin{proof}
Since $d_{L+1}\le d_L$, every tuple feasible in \eqref{eq:variance}
at depth $L$ remains feasible at depth $L+1$ for the same noise level.
For the other inequalities observe that, for $0\le h\le t\le1$ and
$t>0$, the monotonicity of $q_1$ gives
\[
 \frac{b_{L+1}(h)}{b_{L+1}(t)}
 =\frac{b_1(b_L(h))}{b_1(b_L(t))}
 \ge\frac{b_L(h)}{b_L(t)}.
\]
By \eqref{eq:chords}, $d_{L+1}(x,y)/b_{L+1}(t)\ge d_L(x,y)/b_L(t)$
whenever $h(x,y)\le t$, and also if one input is zero. For $t=1$
this holds for all pairs, proving the second inequality in
\eqref{eq:monotone} by \eqref{eq:variance}. For general $t>0$ each
pair in a tuple feasible at noise $r b_{L+1}(t)$ has
$d_{L+1}(x,y)\le 2r b_{L+1}(t)$, hence $h(x,y)\le t$ by
\eqref{eq:chords}. Thus the same tuple is feasible at noise
$r b_L(t)$ at depth $L$. At $t=0$ use injectivity.
\end{proof}

\section{Optimal recovery on balls and spheres}\label{sec:exact}

We first determine when the lower Lipschitz constant from
Theorem~\ref{thm:bilip} suffices to compute the optimal error. The
essential difference between a ball and its boundary is that in the
ball we may shorten two antipodal vectors by an arbitrary common factor.

\subsection{Symmetric star-shaped sets}

We call $K\subset\R^d$ star-shaped with respect to the origin if $tx\in K$ whenever $x\in K$ and $0\le t\le1$. Symmetry means $K=-K$.

We now use the sharp distance bounds of Section~\ref{sec:kernel} to
prove that the Euclidean radius alone determines the optimal error
on such a set.

\begin{proof}[Proof of Theorem~\ref{main:cost} for the kernel map]
The optimal Lipschitz constants are given by Theorem~\ref{thm:bilip}.
The asymptotic formula for $a_L$ follows from the more precise
expansion in Corollary~\ref{cor:a-expansion} below.

By \eqref{eq:bilip} the inverse of $\ph$ on $\ph(K)$ is
$1/a_L$-Lipschitz. Extending this inverse by the Kirszbraun--Valentine
theorem gives an error of at most $\eta/a_L$ by \eqref{eq:kir-risk}.
The zero decoder gives the upper bound $R$.

Conversely, let $ru\in K$ with $r>0$ and $\norm{u}_2=1$. Put
$t=\min\{r,\eta/a_L\}$. By symmetry and star-shapedness both $tu$
and $-tu$ belong to $K$. Since $d_L(tu,-tu)=2ta_L\le2\eta$, the
midpoint of their images is compatible with both inputs. The error
is therefore at least $t$. Taking the supremum over $r$ proves
\eqref{eq:star-intro}. If $R=0$, both sides are zero.
\end{proof}

We apply Theorem~\ref{main:cost} to the unit balls of $\ell_p^d$ and
of the Schatten classes, including the quasi-Banach range.

\begin{corollary}\label{cor:balls}
For $0<p\le\infty$, $L\ge0$ and $\eta\ge0$ we have
\begin{equation}\label{eq:ball-intro}
 \risk{\ph}{\bp}{\eta}=\min\{\RR,\eta/a_L\},\qquad
 \risk{\ph}{B_{\cS_p^N}}{\eta}=\min\{R_{p,N},\eta/a_L\}.
\end{equation}
\end{corollary}
\begin{proof}
Both balls are symmetric and star-shaped, including when $p<1$. The extremal Euclidean lengths in \eqref{eq:radii} follow from the power mean inequalities. Applying the same inequalities to the singular values gives the Frobenius radii with $d$ replaced by $N$.
\end{proof}
In particular the error on both balls is $\min\{1,\eta/a_L\}$ for $p\le2$. The same identity holds for the set of matrices of rank at most $k$ and Frobenius norm at most one, $1\le k\le N$. Section~\ref{sec:compression} explains why the geometry of the set matters again if the first layer compresses the input.

\subsection{How the shortest inputs determine the error}

Let $K\subset\R^d$ be nonempty and compact with $r=\min_{x\in K}\norm{x}_2>0$. Consider the directions of its shortest inputs and the half-chords between these directions,
\begin{equation}\label{eq:contacts}
 \cM_K=\{u\in S^{d-1}:ru\in K\},\quad
 \cD_K=\{\tfrac12\norm{u-v}_2:u,v\in\cM_K\}.
\end{equation}
For $0\le t\le1$, let
\[
 D_K(t)=\max(\cD_K\cap[0,t]).
\]
Let $T_L(t)$ be the largest $h(x,y)$ over $x,y\in K$ with $d_L(x,y)\le 2r b_L(t)$. These maxima exist by compactness.

Restricting ourselves to the shortest inputs gives an immediate
lower bound in terms of $D_K(t)$. For the upper bound we have to allow
all feasible pairs. The next lemma relates the two bounds and identifies
the values of $t$ for which they coincide.

\begin{lemma}\label{lem:sandwich}
For every $t\in[0,1]$ one has $D_K(t)\le T_L(t)\le t$ and
\begin{equation}\label{eq:sandwich}
 D_K(t)\ \le\ \frac{\risk{\ph}{K}{r b_L(t)}}{r}
 \ \le\ b_L(t)\,q_L(T_L(t))\ \le\ t.
\end{equation}
For $L\ge1$ the normalized error equals $t$ if and only if $t\in\cD_K$.
\end{lemma}

\begin{proof}
Put $\eta=r b_L(t)$. By \eqref{eq:chords} any admissible pair has
$2r b_L(h(x,y))\le d_L(x,y)\le2\eta$, so $h(x,y)\le t$.
Two shortest inputs realizing $D_K(t)$ are admissible. Their feature midpoint proves the lower bound by Lemma~\ref{lem:modulus}.

Fix an observation $z$ with nonempty feasible set $K_z$. By \eqref{eq:chords},
\[
 \norm{x-y}_2\le q_L(T_L(t))d_L(x,y)\qquad(x,y\in K_z).
\]
Extend the inverse on $\ph(K_z)$ to $z$ with the same Lipschitz constant by the Kirszbraun--Valentine theorem. Its value at $z$ is within $\eta q_L(T_L(t))$ of every feasible input. This proves \eqref{eq:sandwich}. For $L\ge1$ and $t>0$, equality with $t$ requires $T_L(t)=t$. Formula~\eqref{eq:chords} then forces both radii of a maximizing pair to be $r$. The reverse implication follows from the lower bound. At $t=0$ the feature map is injective.
\end{proof}

We apply the preceding lemma to the boundary of $\bp$. In this case
the set $\cD_K$ can be computed explicitly. Once the noise level
reaches $\rr a_L$, antipodal pairs alone suffice to determine the
error, just as on the ball.

\begin{numberedtheorem}\label{thm:sphere}
Let $K=\sph$, $d\ge2$, $0<p\le\infty$, $r=\rr$ and $R=\RR$. For every integer $L\ge0$,
\begin{align}
 \risk{\ph}{K}{\eta}&=\min\{R,\eta/a_L\} &&(\eta\ge r a_L),\label{eq:outer}\\
 r D_K(t)\ \le\ \risk{\ph}{K}{\eta}&\le r t,\quad t=b_L^{-1}(\eta/r)
 &&(0\le\eta\le r a_L).\label{eq:inner}
\end{align}
For $L\ge1$ equality in the upper bound in \eqref{eq:inner} holds precisely when $t\in\cD_K$, where
\begin{equation}\label{eq:contacts-lp}
 \cD_K=
 \begin{cases}
  \{\sqrt{k/d}:k=0,\ldots,d\},&0<p<2,\\
  [0,1],&p=2,\\
  \{0,1/\sqrt2,1\},&2<p\le\infty .
 \end{cases}
\end{equation}
\end{numberedtheorem}
\begin{proof}
The continuous map $u\mapsto u/\norm{u}_p$ takes the connected sphere $S^{d-1}$ onto $K$. Its Euclidean lengths thus fill $[r,R]$. If $\eta\ge r a_L$, opposite inputs of length $\min\{R,\eta/a_L\}$ exist on $K$. Their midpoint bound matches the error on the ball by \eqref{eq:antipodal}. Lemma~\ref{lem:sandwich} gives the second assertion.

For $p<2$, equality in the power mean comparison at the minimum requires all coordinates to have equal absolute value. Thus $\cM_K$ consists of the sign vectors divided by $\sqrt d$. Two such vectors differing in $k$ coordinates have half-chord $\sqrt{k/d}$. For $p>2$ the minimizers are the signed coordinate vectors. For $p=2$ every angle occurs on $S^{d-1}$.
\end{proof}

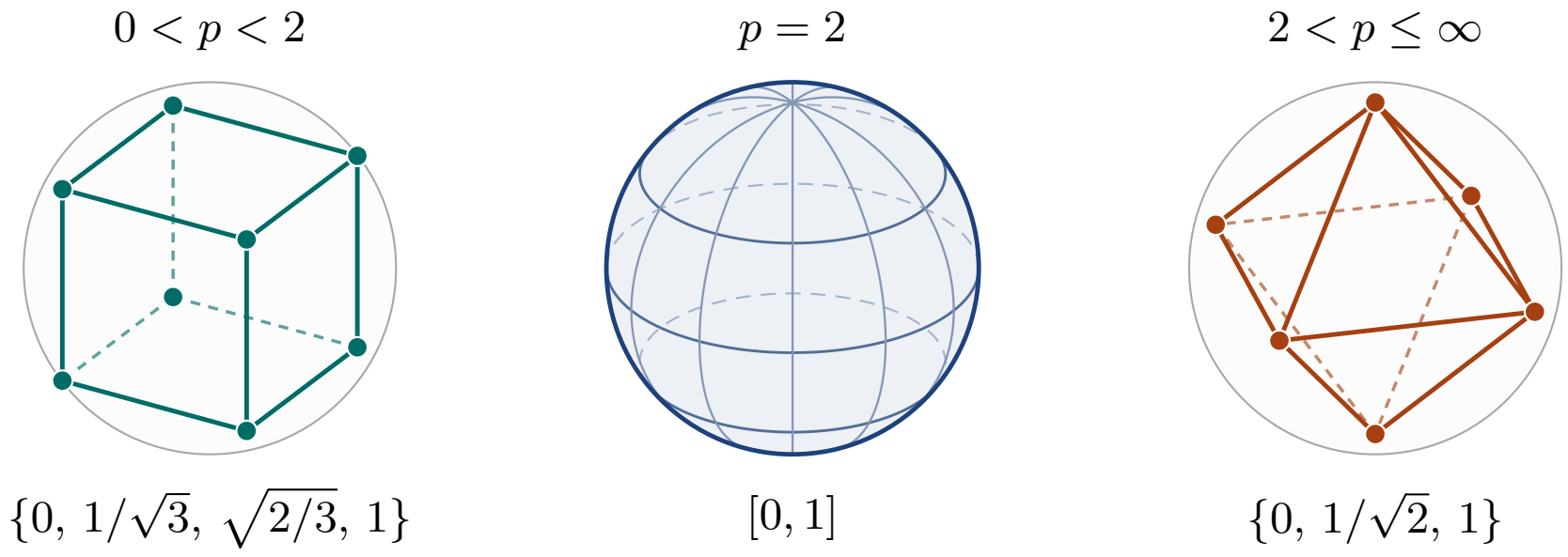
\begin{figure}[!htbp]
\centering
\begin{tikzpicture}[x=1.31cm,y=1.31cm,font=\footnotesize,
front/.style={draw=figcol,line width=.92pt,line join=round},
back/.style={draw=figcol!63,line width=.65pt,dash pattern=on 2pt off 1.65pt}]
\begin{scope}
\colorlet{figcol}{sea}
\node at (0,1.275) {$0<p<2$};
\draw[black!34,fill=black!1.2] (0,0) circle[radius=1];
\draw[back] (-0.19753,-0.15475)--(-0.19753,0.87409);
\draw[back] (-0.19753,-0.15475)--(0.79224,-0.42475);
\draw[back] (-0.19753,-0.15475)--(-0.79224,-0.60410);
\draw[front] (-0.19753,0.87409)--(0.79224,0.60410);
\draw[front] (-0.19753,0.87409)--(-0.79224,0.42475);
\draw[front] (0.79224,-0.42475)--(0.79224,0.60410);
\draw[front] (0.79224,-0.42475)--(0.19753,-0.87409);
\draw[front] (0.79224,0.60410)--(0.19753,0.15475);
\draw[front] (-0.79224,-0.60410)--(-0.79224,0.42475);
\draw[front] (-0.79224,-0.60410)--(0.19753,-0.87409);
\draw[front] (-0.79224,0.42475)--(0.19753,0.15475);
\draw[front] (0.19753,-0.87409)--(0.19753,0.15475);
\filldraw[fill=figcol,draw=white,line width=.42pt] (-0.19753,-0.15475) circle[radius=2.05pt];
\filldraw[fill=figcol,draw=white,line width=.42pt] (-0.19753,0.87409) circle[radius=2.05pt];
\filldraw[fill=figcol,draw=white,line width=.42pt] (0.79224,-0.42475) circle[radius=2.05pt];
\filldraw[fill=figcol,draw=white,line width=.42pt] (-0.79224,-0.60410) circle[radius=2.05pt];
\filldraw[fill=figcol,draw=white,line width=.42pt] (0.79224,0.60410) circle[radius=2.05pt];
\filldraw[fill=figcol,draw=white,line width=.42pt] (-0.79224,0.42475) circle[radius=2.05pt];
\filldraw[fill=figcol,draw=white,line width=.42pt] (0.19753,-0.87409) circle[radius=2.05pt];
\filldraw[fill=figcol,draw=white,line width=.42pt] (0.19753,0.15475) circle[radius=2.05pt];
\node at (0,-1.34) {$\{0,\,1/\sqrt3,\,\sqrt{2/3},\,1\}$};
\end{scope}
\begin{scope}[xshift=4.10cm]
\node at (0,1.275) {$p=2$};
\fill[ink!8] (0,0) circle[radius=1];
\begin{scope}
\clip (0,0) circle[radius=1];
\foreach \z in {-.57,0,.57}{
  \pgfmathsetmacro{\radx}{sqrt(1-\z*\z)}
  \pgfmathsetmacro{\rady}{sin(27)*\radx}
  \pgfmathsetmacro{\level}{cos(27)*\z}
  \pgfmathsetmacro{\anglelim}{acos(-tan(27)*\z/\radx)}
  \pgfmathsetmacro{\secondlim}{360-\anglelim}
  \draw[ink!40,densely dashed,thin] plot[domain=\anglelim:\secondlim,samples=60] ({\radx*sin(\x)},{\level-\rady*cos(\x)});
  \draw[ink!77,line width=.54pt] plot[domain=-\anglelim:\anglelim,samples=60] ({\radx*sin(\x)},{\level-\rady*cos(\x)});
}
\foreach \ang in {-60,-30,0,30,60}{
 \pgfmathsetmacro{\startlim}{-atan(cos(\ang)/tan(27))}
 \pgfmathsetmacro{\endlim}{\startlim+180}
 \draw[ink!55,line width=.43pt] plot[domain=\startlim:\endlim,samples=60]
 ({sin(\ang)*cos(\x)},{cos(27)*sin(\x)-sin(27)*cos(\ang)*cos(\x)});
}
\end{scope}
\draw[ink,line width=.9pt] (0,0) circle[radius=1];
\node at (0,-1.34) {$[0,1]$};
\end{scope}
\begin{scope}[xshift=8.20cm]
\colorlet{figcol}{rust}
\node at (0,1.275) {$2<p\le\infty$};
\draw[black!34,fill=black!1.2] (0,0) circle[radius=1];
\draw[back] (0.51504,0.38915)--(-0.85717,0.23382);
\draw[back] (0.51504,0.38915)--(0.00000,-0.89101);
\draw[back] (-0.85717,0.23382)--(0.00000,-0.89101);
\draw[front] (-0.51504,-0.38915)--(0.85717,-0.23382);
\draw[front] (-0.51504,-0.38915)--(0.00000,0.89101);
\draw[front] (-0.51504,-0.38915)--(-0.85717,0.23382);
\draw[front] (-0.51504,-0.38915)--(0.00000,-0.89101);
\draw[front] (0.85717,-0.23382)--(0.00000,0.89101);
\draw[front] (0.85717,-0.23382)--(0.51504,0.38915);
\draw[front] (0.85717,-0.23382)--(0.00000,-0.89101);
\draw[front] (0.00000,0.89101)--(0.51504,0.38915);
\draw[front] (0.00000,0.89101)--(-0.85717,0.23382);
\filldraw[fill=figcol,draw=white,line width=.42pt] (0.51504,0.38915) circle[radius=2.05pt];
\filldraw[fill=figcol,draw=white,line width=.42pt] (-0.85717,0.23382) circle[radius=2.05pt];
\filldraw[fill=figcol,draw=white,line width=.42pt] (0.00000,-0.89101) circle[radius=2.05pt];
\filldraw[fill=figcol,draw=white,line width=.42pt] (0.00000,0.89101) circle[radius=2.05pt];
\filldraw[fill=figcol,draw=white,line width=.42pt] (0.85717,-0.23382) circle[radius=2.05pt];
\filldraw[fill=figcol,draw=white,line width=.42pt] (-0.51504,-0.38915) circle[radius=2.05pt];
\node at (0,-1.34) {$\{0,\,1/\sqrt2,\,1\}$};
\end{scope}
\end{tikzpicture}
\caption{Euclidean unit directions $\cM_K$ of the shortest inputs on $K=\mathbb S_p^2$. The labels give the sets of possible half-chords $\cD_K$. Only the marked vertices belong to $\cM_K$ in the two outer panels.}\label{fig:shortest}
\end{figure}

Figure~\ref{fig:shortest} illustrates \eqref{eq:contacts-lp} in dimension three. For $p=\infty$, the six face centres of the cube form the vertices of an inscribed octahedron.

Several consequences clarify the role of the two radii. For $p=2$ we recover the exact Euclidean formula
\begin{equation}\label{eq:euclid}
 \risk{\ph}{\mathbb S_2^{d-1}}{\eta}
 =\begin{cases}
 \displaystyle\sqrt{\frac{1-F_L^{-1}(1-2\eta^2)}2},&0\le\eta\le a_L,\\[4pt]
 1,&\eta\ge a_L.
 \end{cases}
\end{equation}
Here $F_L^{-1}$ is taken on $[F_L(-1),1]$. Two unit vectors with the corresponding angle show that the error is half the inverse modulus in \eqref{eq:omega} at $2\eta$.

For $p<2$ and $\eta=r b_L(t)$, the bound in \eqref{eq:inner} yields
\begin{equation}\label{eq:dimension-profile}
 0\le t^2-\left(\frac{\risk{\ph}{\sph}{r b_L(t)}}{r}\right)^2<\frac1d .
\end{equation}
Thus the normalized error differs from $t$ by at most $1/\sqrt d$, uniformly in the depth. For $p>2$ one has $r=1$ and $b_L(1/\sqrt2)=a_{L+1}$ since $\psi(-1)=0$. Hence
\[
 \risk{\ph}{\sph}{a_{L+1}}=1/\sqrt2,\qquad
 \risk{\ph}{\sph}{a_L}=1.
\]
At the first level $e_1$ and $e_2$ can give the same observation, and at the second this holds for $e_1$ and $-e_1$.

\begin{remark}[Dimension one and the choice of loss]\label{rem:s0}
For $d=1$ all the spheres equal $\{-1,1\}$. Their error is zero below $a_L$ and one at and above $a_L$.

If the reconstruction error is measured in $\ell_p$, write $e_{L,p}$ for the
corresponding risk. For $1\le p\le\infty$, one still has the exact identity
\[
 e_{L,p}(\bp,\eta)=\min\{1,\eta/(\rr a_L)\}.
\]
Indeed $\norm{z}_p\le\norm{z}_2/\rr$ gives the upper bound together with the zero
decoder. Scale a pair of opposite points of smallest Euclidean radius by the
right-hand side. Their feature midpoint gives the lower bound by the triangle
inequality in $\ell_p$. The same pair without scaling shows that the error on
$\sph$ is one for $\eta\ge\rr a_L$. We use Euclidean loss throughout the rest of the paper.
\end{remark}

\subsection{The first antipodal threshold}\label{subsec:antipodal-jump}

At noise $r a_L$ two opposite shortest inputs on $\sph$ first admit
a common observation. Could almost opposite inputs already force an
error arbitrarily close to $r$ just below this level? For $p=2$
this is indeed the case. For $p\ne2$ moving away from a shortest
direction increases the input radius too quickly for this to happen.

\begin{proposition}\label{prop:antipodal-jump}
Let $d\ge2$, $0<p\le\infty$, $p\ne2$, and put $r=\rr$ and
$E_L(\eta)=\risk{\ph}{\sph}{\eta}$. For every $L\ge1$,
\begin{equation}\label{eq:antipodal-jump}
 E_L(r a_L-)<r=E_L(r a_L).
\end{equation}
This is the last jump of $E_L$, and its size is nondecreasing in $L$.
\end{proposition}
\begin{proof}
Theorem~\ref{thm:sphere} gives $E_L(r a_L)=r$ and continuity on
$[r a_L,\infty)$. Letting $s\uparrow r$ in \eqref{eq:monotone} shows
that $E_L(r a_L-)$ is nonincreasing in $L$. It therefore suffices to
prove strict inequality for one layer.

For a unit direction $u$ put $\rho(u)=1/\norm{u}_p$. If $\alpha$ is
its angular distance from the finite set $\cM_K$ for $K=\sph$, then
as $\alpha\downarrow0$,
\[
 \frac{\rho(u)}r=1+\frac{\lambda_p}2\alpha^2+o(\alpha^2),\qquad
 \lambda_p=\begin{cases}2-p,&p<2,\\1,&p>2.\end{cases}
\]
Indeed, for $p<2$, after changing signs write
$u=d^{-1/2}(1,\ldots,1)\cos\alpha+v\sin\alpha$ with
$\sum_i v_i=0$ and $\norm{v}_2=1$. Taylor expansion about the positive
vector gives
$\norm{u}_p^p/d^{1-p/2}=1+p(p-2)\alpha^2/2+O_{p,d}(\alpha^3)$
uniformly in $v$. For $2<p<\infty$, the largest coordinate in
absolute value is $\cos\alpha$ and the remaining coordinates
contribute at most $\sin^p\alpha$ to $\norm{u}_p^p$. For $p=\infty$
we have $\rho(u)=1/\cos\alpha$.

We claim that there is $U<1$ such that
\begin{equation}\label{eq:antipodal-exclusion}
 x,y\in K,\quad d_L(x,y)<2r a_L
 \quad\Longrightarrow\quad h(x,y)\le U\qquad(L\ge1).
\end{equation}
First consider $L=1$. Otherwise a sequence of such pairs with
$h\to1$ would, along a subsequence, tend to opposite shortest inputs
by compactness and \eqref{eq:chords}. Write $\pi-\delta$ for the
angle in a pair and $\alpha,\beta$ for the angular distances from
the two limiting directions. Then $\delta\le\alpha+\beta$, so the
product of the two radii is at least $r^2(1+c\delta^2)$ for some
$c>0$. On the other hand, \eqref{eq:psi-intro} gives
\[
 a_1^2-b_1(\cos(\delta/2))^2
   =\frac{\sin\delta-\delta\cos\delta}{2\pi}=O(\delta^3).
\]
Consequently $d_1(x,y)^2/4\ge r^2(1+c\delta^2)(a_1^2-C\delta^3)
\ge r^2a_1^2$ for small $\delta$, a contradiction. Since
$d_L/a_L\ge d_1/a_1$ by the proof of Proposition~\ref{prop:monotone},
\eqref{eq:antipodal-exclusion} follows for all $L\ge1$. Applying
the local inverse estimate in Lemma~\ref{lem:sandwich} below the
threshold yields
\[
 E_L(r a_L-)\le r a_L q_L(U)<r a_L q_L(1)=r.
\]
\end{proof}

\subsection{Optimization over the input angle}

The optimization in Proposition~\ref{prop:variance} can sometimes be reduced to a single angle.
Suppose $K=\{\rho(u)u:u\in S^{d-1}\}$ for a continuous positive function $\rho$ and $d\ge2$. Put $r=\min\rho$.
For an angle $\theta\in[0,\pi]$ define
\[
 M(\theta)=\min_{\ip uv=\cos\theta}\sqrt{\rho(u)\rho(v)},\qquad
 f_L(\theta)=b_L(\sin(\theta/2)),
\]
where $u,v$ range over unit vectors.

For a fixed angle, $M(\theta)$ accounts for the product of the
two radii in \eqref{eq:d-formula}. If this minimum can be attained
at equal radii, the other term in that formula vanishes. The following
lemma explains how this observation leads to an exact recovery formula.

\begin{lemma}\label{lem:scalar}
Assume that for every $\theta$ the minimum is attained with equal radii.
For $0\le\eta\le r a_L$ put
\[
 \theta_*=\max\{\theta\in[0,\pi]: M(\theta) f_L(\theta)\le\eta\}.
 \quad\text{Then}\quad
 \risk{\ph}{K}{\eta}=M(\theta_*)\sin(\theta_*/2).
\]
\end{lemma}
\begin{proof}
The least feature distance at angle $\theta$ is $2M(\theta) f_L(\theta)$ by
the distance identity and the equal-radii hypothesis. The function $M$ is continuous
by minimizing over rotations and reflections of a standard planar pair.
As $M(\pi)\ge r$, the constraint is tight at $\theta_*$. A minimizing pair gives
the stated lower bound. The upper bound is $\eta q_L(\sin(\theta_*/2))$
by the same extension argument, which gives equality also at zero.
\end{proof}
For $p=1$ and $3\le p\le\infty$ the minimum in Lemma~\ref{lem:scalar} can be computed explicitly.
It is important to choose the \emph{largest} feasible angle. The feasible angles
need not form an interval.

\begin{numberedtheorem}\label{thm:finite}
Let $d\ge2$ and $K=\sph$. Suppose that $p=1$ or $3\le p\le\infty$. Write
\[
 A_p=\begin{cases}
  \{2\arcsin\sqrt{k/d}:k=0,\dots,d\},&p=1,\\
  \{0,\pi/2,\pi\},&3\le p\le\infty,
 \end{cases}
 \quad
 z=\tfrac12\operatorname{dist}(\theta,A_p).
\]
Then the equal-radii hypothesis in Lemma~\ref{lem:scalar} holds with
\[
 M(\theta)=
 \begin{cases}
   \rr/\cos z,&p=1\ \text{or}\ p=\infty,\\
   (\cos^p z+\sin^p z)^{-1/p},&3\le p<\infty .
 \end{cases}
\]
Together with \eqref{eq:outer} this determines the error for every $L$ and $\eta$.
\end{numberedtheorem}

\begin{proof}
For directions $u,v$ making angle $\theta$, let $a,b$ be their angular distances
to $\cM_K$. The triangle inequality for angles gives $a+b\ge 2z$, since $A_p$
is the set of angles in $\cM_K$. Conversely, take two directions in $\cM_K$ with
angle closest to $\theta$. In their plane rotate each by $z$ in opposite senses
to attain $\theta$, using any plane through the common line if they are collinear.

For $p=1$ or $\infty$, maximizing the inner product with a normalized sign vector
or a signed coordinate vector gives $\rho(u)=\rr/\cos a$, and similarly for $v$.
Concavity of $\log\cos$ gives $\cos a\cos b\le\cos^2 z$. For the rotated pair
both distances are at most $z$ and hence equal to $z$. This proves the first case.

For $3\le p<\infty$ put $G(w)=\cos^p w+\sin^p w$. We have
$\norm{u}_p^p\le G(\min\{a,\pi/4\})$. Indeed, for $a\le\pi/4$ bound the
$\ell_p$ norm of the remaining coordinates by their Euclidean length. Otherwise
$\norm{u}_p^p\le\norm{u}_\infty^{p-2}\le 2^{1-p/2}$. The same holds for $v$.
Since $2z\le\pi/4$, we can reduce the two capped angles to $x,y$ with $x+y=2z$.
As $G$ is decreasing on $[0,\pi/4]$, it suffices to show
\[
 G(x)G(y)\le G((x+y)/2)^2\qquad (x,y\ge0,\ x+y\le\pi/4).
\]
The rotated pair in a coordinate plane through the chosen axes then realizes the bound with equal radii.

To prove this inequality set $s=x+y$ and $w=|y-x|$. The product
$2^pG(x)G(y)$ equals
\[
 \sum_{\pm}\big[(\cos w\pm\cos s)^p+(\sin s\pm\sin w)^p\big].
\]
For $U$ uniform on $[-1,1]$ set $B(c,h)=(p-1)\mathbb E|c+hU|^{p-2}$.
This function is nondecreasing in each nonnegative argument by evenness and convexity
in each variable. Integrating the derivative of $v|v|^{p-2}$ shows that the derivative
of the displayed sum with respect to $w$ is
\[
 2p\sin w\cos w\,[B(\sin s,\sin w)-B(\cos s,\cos w)]\le0,
\]
since $0\le w\le s\le\pi/4$. Thus the maximum is attained at $w=0$.
\end{proof}

In particular the entire error curve below $a_L$ is independent of $d$ for $3\le p\le\infty$. For $0<p<1$, $1<p<2$ and $2<p<3$ we have no corresponding scalar formula. The bounds of Theorem~\ref{thm:sphere} suffice to identify the limiting profile in all three ranges.

\subsection{Schatten spheres}

The extreme Frobenius radii agree with the Euclidean radii of the singular value vectors. At the smallest radius we can also vary the singular vectors. This freedom gives an exact formula at all noise levels.

\begin{corollary}\label{cor:schatten-sphere}
For $N\ge2$, $0<p\le\infty$ and $L\ge0$, let $r=r_{p,N}$ and $R=R_{p,N}$.
Then for every $\eta\ge0$,
\begin{equation}\label{eq:schatten}
 \risk{\ph}{\mathbb S_{\cS_p^N}}{\eta}=
 \begin{cases}
 r b_L^{-1}(\eta/r),&0\le\eta\le r a_L,\\[2pt]
 \min\{R,\eta/a_L\},&\eta\ge r a_L.
 \end{cases}
\end{equation}
\end{corollary}
\begin{proof}
Every radius between $r$ and $R$ occurs already among diagonal matrices.
The antipodal argument proves the second branch. For the first, it suffices
by Lemma~\ref{lem:sandwich} to realize every correlation in $[-1,1]$ between
two matrices of Frobenius norm $r$ on the Schatten sphere.

If $p\ge2$, then $r=1$. Fix a unit vector $v\in\R^N$. The matrices $uv^{\mathsf T}$
and $wv^{\mathsf T}$ with unit vectors $u,w$ have a single nonzero singular
value equal to one, and their Frobenius inner product is $\ip uw$.

If $p<2$, take $N^{-1/p}I$ and $N^{-1/p}Q$ with $Q\in O(N)$.
Their normalized inner product is $\operatorname{tr}(Q)/N$.
For even $N$, repeat the same planar rotation through angle $\theta$
in every diagonal block to obtain trace $N\cos\theta$.
For odd $N\ge3$, append a $1$ to the rotation blocks to obtain traces in
$[2-N,N]$. Taking negatives gives $[-N,N-2]$. These intervals cover $[-N,N]$.
\end{proof}

For the nuclear-norm sphere, the error is therefore exactly $\eta/a_L$ throughout
$[a_L/\sqrt N,a_L]$. Below this interval, it is the error for a Euclidean sphere
of radius $1/\sqrt N$.

\begin{remark}[Measurable decoders]\label{rem:borel}
For compact $K$ and continuous $\Phi$, the infimum in \eqref{eq:risk-intro} is unchanged if one restricts to Borel decoders. Let $E$ be the optimal error. For fixed $q\in\R^d$ the function $z\mapsto\sup_{x\in K_z}\norm{x-q}_2$, with value $-\infty$ on empty sets, is upper semicontinuous by compactness. Given $\delta>0$ and a countable dense sequence $(q_j)$ in $\R^d$, choose the first $q_j$ for which this supremum is at most $E+\delta$. The resulting decoder is Borel and has error at most $E+\delta$. For the more general sets in Theorem~\ref{main:cost}, the decoder in the proof is already continuous.
\end{remark}

\section{Depth asymptotics and the critical noise window}\label{sec:asymptotic}

For two unit inputs at angle $\theta$, the smallest noise level at which their observations can coincide is half the distance between their images, namely $\sin(g^{\circ L}(\theta)/2)$. For every fixed $\theta>0$ this quantity is asymptotic to $3\pi/(2L)$. To reconstruct the input near this threshold we need to know whether a given observation could have come from two nearby directions, from two orthogonal directions, or even from opposite directions. The leading term makes no distinction between these cases.

The angular recursion is parabolic at zero. Its derivative is one and its first nontrivial decrement is quadratic. The leading reciprocal-depth law and its logarithmic correction are established in \cite{HayouDoucetRousseau2019,HayouDoucetRousseau2022}. We retain the bounded term in the reciprocal angle that depends on $\theta$ and control the remaining error locally uniformly. This gives the critical recovery profile in Theorem~\ref{thm:critical-window}.

\subsection{The angular recursion}

The local expansion below is consistent with the infinite-width part of \cite[Corollary~2, equation~(8)]{JakubNica2024}. We include the calculation to fix the normalization and the differentiated remainder used in the phase argument.

\begin{lemma}\label{lem:angular-expansion}
As $\theta\downarrow0$,
\begin{equation}\label{eq:g-expansion}
 g(\theta)=\theta-\frac{\theta^2}{3\pi}
                 -\frac{\theta^3}{18\pi^2}+O(\theta^4).
\end{equation}
For $v\ge3$, put $T(v)=3\pi/g(3\pi/v)$. Then, as $v\to\infty$,
\begin{equation}\label{eq:T-expansion}
 T(v)=v+1+\frac{3}{2v}+O(v^{-2}),
 \qquad T'(v)=1-\frac{3}{2v^2}+O(v^{-3}).
\end{equation}
\end{lemma}
\begin{proof}
The definition of $g$ gives
\[
 \cos(g(\theta))
 =\cos\theta+\frac{\sin\theta-\theta\cos\theta}{\pi}
 =1-\frac{\theta^2}2+\frac{\theta^3}{3\pi}
     +\frac{\theta^4}{24}+O(\theta^5).
\]
Substituting $g(\theta)=\theta+A\theta^2+B\theta^3+O(\theta^4)$ and comparing coefficients gives $A=-1/(3\pi)$ and $B=-1/(18\pi^2)$. The right-hand analytic expansion is justified by writing $g=2\arcsin\sqrt{(1-\cos g)/2}$ and factoring $\theta^2$ inside the square root. Thus its remainder can also be differentiated. Inverting the series gives \eqref{eq:T-expansion}.
\end{proof}

To compare the logarithmic coefficient with \cite[Supplement, Appendix Lemma~1]{HayouDoucetRousseau2022}, write $\gamma_l=1-c_l$ for their correlation deficit and $s=2\sqrt2/(3\pi)$. Their proof gives
\[
 \gamma_{l+1}^{-1/2}
 =\gamma_l^{-1/2}+\frac s2
  +\frac{3s^2}{8}\gamma_l^{1/2}+O(\gamma_l).
\]
The change of variable $v_l=(2/s)\gamma_l^{-1/2}$ yields
$v_{l+1}=v_l+1+3/(2v_l)+O(v_l^{-2})$.
Thus the coefficient $3/2$ in \eqref{eq:T-expansion} agrees with the known logarithmic correction. The next proposition extracts the limiting phase and its dependence on the initial angle.

\begin{proposition}\label{prop:phase}
There is a continuous strictly decreasing bijection
\[
 C:(0,\pi]\longrightarrow[C(\pi),\infty)
\]
defined by
\begin{equation}\label{eq:phase}
 C(\theta)=\lim_{n\to\infty}
 \left(\frac{3\pi}{g^{\circ n}(\theta)}-n-\frac32\log n\right).
\end{equation}
For every $\theta_*>0$,
\begin{equation}\label{eq:phase-error}
 \frac{3\pi}{g^{\circ n}(\theta)}
 =n+\frac32\log n+C(\theta)
  +\frac94\frac{\log n}{n}+O_{\theta_*}(n^{-1})
\end{equation}
uniformly for $\theta_*\le\theta\le\pi$. Moreover,
\begin{equation}\label{eq:phase-abel}
 C(g(\theta))=C(\theta)+1.
\end{equation}
\end{proposition}
\begin{proof}
Let $v_n=T^{\circ n}(v_0)$ and put $b=3/2$. Suppose first that $v_0$ ranges over a fixed compact subset of $[3,\infty)$. Since $g^{\circ n}(\theta)\downarrow0$, the sequence $v_n$ tends to infinity, uniformly on this compact set of initial values. For all sufficiently large $v$, \eqref{eq:T-expansion} gives $1/2\le T(v)-v\le2$. Thus $v_n\asymp n$ uniformly after finitely many steps. Summing $v_{n+1}-v_n=1+O(1/v_n)$ then yields $v_n=n+O(\log n)$, again uniformly.

For $n\ge1$, set $H_n=v_n-n-b\log n$. The same expansion gives
\[
 \begin{split}
 H_{n+1}-H_n
 &=\frac{b}{v_n}+O(v_n^{-2})-b\log(1+1/n)\\
 &=O(\log n/n^2).
 \end{split}
\]
The tail is $O(\log n/n)$, so $H_n$ converges locally uniformly to a continuous function $\widetilde C(v_0)$. Substituting $v_n=n+b\log n+O(1)$ once more gives, uniformly on the same compact set,
\[
 H_{n+1}-H_n=-b^2\frac{\log n}{n^2}+O(n^{-2}).
\]
Since $\sum_{j\ge n}(\log j)/j^2=(\log n)/n+O(1/n)$, summation yields the positive correction in \eqref{eq:phase-error} with $C(\theta)=\widetilde C(3\pi/\theta)$.

To prove strict monotonicity, let $3\le v<w$, and write $v_n=T^{\circ n}(v)$, $w_n=T^{\circ n}(w)$. The map $T$ is strictly increasing on $[3,\infty)$ and has positive derivative on $(3,\infty)$. For all sufficiently large $s$, \eqref{eq:T-expansion} implies $T'(s)\ge1-M/s^2>0$. Thus, for all sufficiently large $n$,
\[
 w_{n+1}-v_{n+1}\ge(1-M/v_n^2)(w_n-v_n).
\]
The product of these positive factors is positive because $\sum_n v_n^{-2}<\infty$. It follows that
\[
 \widetilde C(w)-\widetilde C(v)
 =\lim_{n\to\infty}(w_n-v_n)>0.
\]
Consequently $C$ is strictly decreasing. Shifting the iteration index in \eqref{eq:phase} gives \eqref{eq:phase-abel}. Since $g^{\circ n}(\theta)\downarrow0$ and $C(g^{\circ n}(\theta))=C(\theta)+n$, the function $C$ tends to infinity at zero. Continuity and monotonicity give its asserted range.
\end{proof}

Equation~\eqref{eq:phase-abel} is an Abel equation, and $C$ is a real attracting Fatou coordinate for the angular recursion. The logarithmic form of such coordinates is familiar from parabolic iteration, see, for example, \cite{DudkoSauzin2014}. In the present problem, $C(\theta)$ records the part of the initial angular separation that remains after the universal depth and logarithmic terms have been removed. Its strict monotonicity allows this remaining information to be inverted in the recovery problem.

\begin{corollary}\label{cor:a-expansion}
With $C_\star=C(\pi)$, one has
\begin{equation}\label{eq:a-reciprocal}
 \frac{3\pi}{2a_L}
 =L+\frac32\log L+C_\star+\frac94\frac{\log L}{L}+O(L^{-1}).
\end{equation}
In particular,
\begin{equation}\label{eq:a-expanded}
 a_L=\frac{3\pi}{2L}
 -\frac{9\pi}{4}\frac{\log L}{L^2}
 -\frac{3\pi C_\star}{2L^2}
 +O\!\left(\frac{(\log L)^2}{L^3}\right).
\end{equation}
In particular, $a_L\sim3\pi/(2L)$ and $a_L<3\pi/(2L)$ for every sufficiently large $L$.
\end{corollary}
\begin{proof}
Since $a_L=\sin(g^{\circ L}(\pi)/2)$, apply Proposition~\ref{prop:phase} at $\pi$ and use
\[
 \frac{3\pi}{2\sin(u/2)}=\frac{3\pi}{u}+O(u)\qquad(u\downarrow0).
\]
Expanding the reciprocal gives \eqref{eq:a-expanded}. The positive logarithmic term in \eqref{eq:a-reciprocal} proves the last strict inequality independently of the sign of $C_\star$.
\end{proof}

\subsection{Small noise and simultaneous limits}

Near a shortest input we can vary the direction with only a
quadratic change in length. The following construction gives a
bound uniform in the dimension and in $p$, even as $p$ tends to zero.

\begin{lemma}\label{lem:cap}
Let $d\ge2$ and $0<p\le\infty$. Write $\rho(u)=1/\norm{u}_p$ for $u\in S^{d-1}$ and $r=\rr$.
\begin{enumerate}
\item For $p\ge2$ and $u=\sqrt{1-\norm{w}_2^2}\,e_1+w$ with $w\perp e_1$, $\norm{w}_2<1$, one has $1\le\rho(u)/r\le(1-\norm{w}_2^2)^{-1/2}$.
\item For $p<2$, let $k=\lfloor d/2\rfloor$, $u_0=d^{-1/2}(1,\ldots,1)$, and
\[
 w=(z_1,-z_1,\ldots,z_k,-z_k)/\sqrt d,\qquad
 u=\sqrt{1-\norm{w}_2^2}\,u_0+w ,
\]
appending a zero to $w$ in odd dimension. If $\norm{z}_\infty\le1/2$, then
\[
 1\le\rho(u)/r\le(1-\norm{w}_2^2-\norm{z}_\infty^2)^{-1/2}.
\]
\end{enumerate}
In particular, for all sufficiently small $h\ge0$ there are two directions at half-chord $h$ with a common radius in $[r,r(1+C h^2)]$ on $\sph$, with $C$ absolute.
\end{lemma}
\begin{proof}
For (i) retain the first coordinate in the $\ell_p$ norm. For (ii), $r\norm{u}_p$ is the power mean of order $p$ of the positive coordinates of $\sqrt d\,u$. It dominates their geometric mean. Each paired product is $1-\norm{w}_2^2-z_i^2$, and the unpaired coordinate, if present, is $\sqrt{1-\norm{w}_2^2}$. This proves the bounds. For the last assertion take $w=\pm h e_2$ in (i) and $z_i=h\sqrt{d/(2k)}$ in (ii), using $w$ and $-w$. The radii coincide by sign symmetry or permutation.
\end{proof}

How small must the noise be for the depth to have little effect
on recovery? We use the preceding pairs to compare the error at
fixed depth with the error when the noise decreases like $1/L$.

\begin{proposition}\label{prop:scaling}
Let $d\ge2$, $0<p\le\infty$, $r=\rr$, $R=\RR$ and put
$E_L(z)=\risk{\ph}{\sph}{rz}/r$. For fixed $L$, as $z\downarrow0$,
\begin{equation}\label{eq:fixed-noise-expansion}
 E_L(z)=z+\frac{2L}{3\pi}z^2+O_L(z^3).
\end{equation}
For $L\ge1$ and sufficiently small $Lz$ we have $E_L(z)=z(1+O(Lz))$.
For fixed $0<\alpha<3\pi/2$,
\begin{equation}\label{eq:sphere-scaling}
 L E_L(\alpha/L)\longrightarrow\frac{\alpha}{1-2\alpha/(3\pi)}
 \qquad\text{as }L\to\infty.
\end{equation}
For $\alpha\ge3\pi/2$, $E_L(\alpha/L)=\min\{R/r,\alpha/(L a_L)\}$
for all sufficiently large $L$. These statements are uniform in $p$ and $d$.
\end{proposition}
\begin{proof}
By Lemma~\ref{lem:cap} and \eqref{eq:inner}, for small $h$,
\[
 (1+C h^2)b_L(h)\le z\le a_L
 \quad\Longrightarrow\quad h\le E_L(z)\le b_L^{-1}(z).
\]
Indeed, the pair in the lemma has input distance at least $2rh$
and output distance at most $2r(1+Ch^2)b_L(h)$.
By \eqref{eq:g-expansion}, $1/b_1(h)=1/h+2/(3\pi)+O(h)$.
Summing along the iterates $b_j(h)\le h$ yields
\[
 \frac1{b_L(h)}=\frac1h+\frac{2L}{3\pi}+O(Lh).
\]
For fixed $L$ both $b_L(h)$ and $(1+Ch^2)b_L(h)$ thus equal
$h-2Lh^2/(3\pi)+O_L(h^3)$. Inverting gives \eqref{eq:fixed-noise-expansion}.
For $L\ge1$ and $0<Lz$ sufficiently small, both functions exceed $z$
at $h=2z$ and equal $h(1+O(Lz))$ throughout $0<h\le2z$.
This gives the uniform estimate.

At $h=t/L$, $t>0$ fixed, both functions multiplied by $L$ converge
to $t/(1+2t/(3\pi))$. This increases from zero to $3\pi/2$, so
the same bounds give \eqref{eq:sphere-scaling} by inversion.
For $\alpha\ge3\pi/2$ use $a_L<3\pi/(2L)$ for large $L$
and \eqref{eq:outer}.
\end{proof}

On a bounded symmetric star-shaped set $A$ of radius $R_A>0$,
Theorem~\ref{main:cost} gives
$\risk{\ph}{A}{\alpha/L}\to\min\{R_A,2\alpha/(3\pi)\}$ for $\alpha\ge0$.
Here the limits in depth and noise do not commute. At fixed depth the
error tends to zero with the noise, whereas at every fixed positive
noise level it tends to $R_A$ as $L\to\infty$.

\subsection{The critical profile and the geometry of the shortest inputs}

At noise $r b_L(t)$ any two inputs of length $r$ with directions at half-chord at most $t$ can produce the same observation. We shall see why this comparison determines the limit even when $K$ contains much longer inputs.

\begin{proof}[Proof of Theorem~\ref{main:profile}]
Monotonicity follows from Proposition~\ref{prop:monotone} and
the characterization of equality from Lemma~\ref{lem:sandwich}.
We show that $T_L(t)$ converges to
$D_K(t)=\max(\cD_K\cap[0,t])$ and then apply \eqref{eq:sandwich}.

Fix $t>0$. For fixed $h>0$ we have $b_L(h)/b_L(t)\to1$ by Proposition~\ref{prop:phase}.
For each $L$ choose a pair realizing $T_L(t)$ and denote the two lengths by $\rho_L$ and $\sigma_L$. By compactness, every subsequence of these pairs has a convergent subsequence.
If the limiting half-chord $h$ along such a subsequence is positive, monotonicity gives
$b_L(T_L(t))/b_L(t)\to1$ along this subsequence. The inequality
\[
 \sqrt{\rho_L\sigma_L}\,b_L(T_L(t))\le r b_L(t)
\]
then forces both limiting radii to be $r$. Hence $h\in\cD_K$ and $h\le t$.
Since $T_L(t)\ge D_K(t)$, every subsequential limit equals $D_K(t)$, including
the case $h=0$. If $D_K(t)>0$, the middle upper bound in \eqref{eq:sandwich}
tends to $D_K(t)$. Otherwise bound it by $b_L(t)q_L(\varepsilon)$ for any
fixed $0<\varepsilon\le1$ and large $L$, and let $\varepsilon\downarrow0$
after taking the limit superior. At $t=0$ the error is zero.
\end{proof}

For the spheres of $\ell_p^d$ we can make the limit in
Theorem~\ref{main:profile} explicit and locate the steps in
Figure~\ref{fig:profiles} on the scale $L^{-2}$.

\begin{numberedtheorem}\label{thm:critical-window}
Let $d\ge2$, $0<p\le\infty$, $K=\sph$ and $r=\rr$.
The limiting profile in Theorem~\ref{main:profile} is given by
\begin{equation}\label{eq:staircase}
 D_K(t)=
 \begin{cases}
  \sqrt{\lfloor d t^2\rfloor/d},&0<p<2,\\
  t,&p=2,\\
  0,&2<p\le\infty,\quad 0\le t<1/\sqrt2,\\
  1/\sqrt2,&2<p\le\infty,\quad 1/\sqrt2\le t<1,\\
  1,&2<p\le\infty,\quad t=1 .
 \end{cases}
\end{equation}
Let $C$ be the function in Proposition~\ref{prop:phase}. For fixed $s\in\R$ put
\begin{equation}\label{eq:critical-noise}
 \eta_L(s)=\frac{3\pi r}{2(L+\tfrac32\log L+s)}
\end{equation}
for sufficiently large $L$. Then
\begin{equation}\label{eq:critical-profile}
 \lim_{L\to\infty}\frac{\risk{\ph}{K}{\eta_L(s)}}r
 =\begin{cases}
 1,&s\le C(\pi),\\[2pt]
 D_K\big(\sin(C^{-1}(s)/2)\big),&s>C(\pi).
 \end{cases}
\end{equation}
\end{numberedtheorem}
\begin{proof}
Formula~\eqref{eq:staircase} follows by taking the largest element of \eqref{eq:contacts-lp} at most $t$. To pass to the explicit scale \eqref{eq:critical-noise}, use \eqref{eq:phase-error} and $3\pi/(2\sin(u/2))=3\pi/u+O(u)$ to obtain, locally uniformly for $0<t\le1$,
\begin{equation}\label{eq:phase-sine}
 \frac{3\pi}{2b_L(t)}
  =L+\tfrac32\log L+C(2\arcsin t)+\frac94\frac{\log L}{L}+O_t(L^{-1}).
\end{equation}
If $s\le C(\pi)$, the positive correction implies $\eta_L(s)\ge r a_L$ eventually. Use \eqref{eq:outer} and $\eta_L(s)/(r a_L)\to1$. If $s>C(\pi)$, set $t=\sin(C^{-1}(s)/2)$. For every fixed $t'\in(t,1]$, strict monotonicity of $C$ and the same positive correction give
\[
 r b_L(t)\le\eta_L(s)<r b_L(t')
\]
for all sufficiently large $L$. Apply Theorem~\ref{main:profile} at both endpoints and let $t'\downarrow t$. The function $D_K$ is right-continuous because $\cD_K$ is compact.
\end{proof}

For $p=2$ the error at $\eta_L(C(\pi))$ equals one for all sufficiently large $L$. For $p\ne2$ the first antipodal threshold and full saturation differ. For instance, for $p>2$ the three limits in \eqref{eq:critical-profile} as $s$ increases are $1$ for $s\le C(\pi)$, $1/\sqrt2$ for $C(\pi)<s\le C(\pi)+1$, and $0$ for $s>C(\pi)+1$, since $g(\pi)=\pi/2$ and \eqref{eq:phase-abel} holds. For $p<2$ the steps become smaller as $d$ increases, as quantified already at finite depth by \eqref{eq:dimension-profile}.

For $s=C(2\arcsin t)$, $t>0$, the positive correction in
\eqref{eq:phase-sine} gives more precisely
\[
 \eta_L(s)-r b_L(t)\sim\frac{27\pi r}{8}\frac{\log L}{L^3}.
\]
This difference is smaller than the scale $L^{-2}$ separating
distinct steps. Thus the precision in \eqref{eq:mr-jump} alone
cannot tell us on which side of a random jump the prescribed
noise level $\eta_L(s)$ lies.

We have seen in Proposition~\ref{prop:antipodal-jump} that the last
step corresponds to a jump at every positive depth. We next consider
all the gaps in $\cD_K$ and ask which jumps persist at finite width.

\section{Approximating the kernel and preserving the jumps}\label{sec:dimension}

The noise levels corresponding to distinct gaps differ by order
$L^{-2}$. To distinguish them, we first derive a deterministic
criterion for the persistence of jumps and then verify it for
Gaussian networks.

\subsection{Relative and additive estimates}

The next proposition shows how a distortion of the kernel distances
affects the optimal error of recovery. A relative error amounts to a
rescaling of the noise level, while an additive error leads to a shift
of the noise level. The latter estimate will be particularly useful for
random networks, where the error in approximating the distance between
two nearby points may well exceed the distance itself.

\begin{proposition}\label{prop:transfer}
Let $K\subset\R^d$ be nonempty and bounded and let $\Phi:K\to Y$
take values in a Hilbert space. If, for some $0<\eps<1$,
\begin{equation}\label{eq:relative}
 (1-\eps)d_L(x,y)^2\le\norm{\Phi(x)-\Phi(y)}_Y^2
 \le(1+\eps)d_L(x,y)^2\qquad (x,y\in K),
\end{equation}
then
\begin{equation}\label{eq:transfer-sphere}
 \risk{\ph}{K}{\eta/\sqrt{1+\eps}}
 \le\risk{\Phi}{K}{\eta}
 \le\risk{\ph}{K}{\eta/\sqrt{1-\eps}}.
\end{equation}
For $K$ compact and $\Phi$ continuous, put
\[
 \delta_L=\sup_{x,y\in K}\big|\norm{\Phi(x)-\Phi(y)}_Y-d_L(x,y)\big|.
\]
Then
\begin{equation}\label{eq:transfer-add}
 \risk{\ph}{K}{(\eta-\delta_L/\sqrt2)_+}
 \le\risk{\Phi}{K}{\eta}
 \le\risk{\ph}{K}{\eta+\delta_L/\sqrt2}.
\end{equation}
If $0\notin K$ and $h(x,y)\le U$ whenever $\norm{\Phi(x)-\Phi(y)}_Y\le2\eta$, then
\begin{equation}\label{eq:stability}
 \risk{\Phi}{K}{\eta}\le q_L(U)\big(\eta+\delta_L/\sqrt2\big).
\end{equation}
\end{proposition}
\begin{proof}
Under \eqref{eq:relative} the maps $\ph(x)\mapsto\Phi(x)$ and $\Phi(x)\mapsto\ph(x)$ are Lipschitz with constants $\sqrt{1+\eps}$ and $1/\sqrt{1-\eps}$, respectively. Extend each to the entire ambient Hilbert space and compose with decoders for the other representation. The noise increases by at most the corresponding Lipschitz factor, giving \eqref{eq:transfer-sphere}.

For a tuple $x=(x_0,\dots,x_d)$ write $\Phi[x]=(\Phi(x_i))_{i=0}^d$. Applying the triangle inequality to the weighted sum of squares in $V$ gives
\[
 \big|V(\Phi[x])^{1/2}-V(\ph[x])^{1/2}\big|\le\delta_L/\sqrt2.
\]
Proposition~\ref{prop:variance} gives \eqref{eq:transfer-add}, using injectivity of $\ph$ when the lower noise argument is zero. For any tuple feasible at noise $\eta$ under $\Phi$, the additional hypothesis and \eqref{eq:chords} yield $V(x)^{1/2}\le q_L(U)V(\ph[x])^{1/2}$. Apply \eqref{eq:variance} once more.
\end{proof}

\subsection{Gaps between angles force jumps at finite depth}

Fix a nonempty compact $K\subset\R^d$ of minimum radius $r>0$ and a sequence of continuous representations $\Phi_L:K\to Y_L$. Write $e_L(\eta)=\risk{\Phi_L}{K}{\eta}$ and $e_L(\eta-)$ for the left limit at $\eta>0$. We set $e_L(0-)=0$ to include exceptional realizations with a zero threshold. We call $(a,b)$ a gap of $\cD_K$ if $a,b\in\cD_K$, $a<b$ and $(a,b)\cap\cD_K=\varnothing$.

The convergence in Theorem~\ref{main:profile} alone would
allow for a continuous transition over an interval of noise levels
whose length tends to zero. The next theorem shows that a gap in
$\cD_K$ forces an actual jump and gives conditions under which it
persists for approximations of the kernel map.

\begin{numberedtheorem}\label{thm:jumps}
Suppose $\delta_L=o(L^{-1})$ in Proposition~\ref{prop:transfer} for $\Phi=\Phi_L$.
For $x,y\in K$ write $\rho=\norm{x}_2$, $\sigma=\norm{y}_2$ and assume that, uniformly,
\[
 W_L(x,y):=\tfrac14\norm{\Phi_L(x)-\Phi_L(y)}_{Y_L}^2
 \ge \rho\sigma\,b_L(h(x,y))^2-s_L,
 \qquad 0\le s_L=o(L^{-3}).
\]
Assume also $W_L(x,y)\le r^2 b_L(h(x,y))^2+s_L$ when $\rho=\sigma=r$.
For each gap $(a,b)$ choose $\gamma\in(a,b)$ and put
\begin{equation}\label{eq:jump-location}
 \zeta_L=\frac12\min_{\substack{x,y\in K\\ h(x,y)\ge\gamma}}
          \norm{\Phi_L(x)-\Phi_L(y)}_{Y_L}.
\end{equation}
Then $\zeta_L=r b_L(b)+o(L^{-2})$ and
\begin{equation}\label{eq:jump-values}
 \lim_{L\to\infty}\frac{e_L(\zeta_L-)}r=a,
 \qquad
 \lim_{L\to\infty}\frac{e_L(\zeta_L)}r=b.
\end{equation}
In addition, $e_L(r b_L(t))/r\to D_K(t)$ at every continuity point $t\in(0,1)$ of $D_K$.
\end{numberedtheorem}
\begin{proof}
For $0<u<v\le1$, \eqref{eq:phase-sine} gives
\[
 L^3\big(b_L(v)^2-b_L(u)^2\big)\longrightarrow
 \tfrac{9\pi^2}2\big[C(2\arcsin u)-C(2\arcsin v)\big]>0.
\]
For pairs with $W_L(x,y)\le r^2 b_L(v)^2+s_L$ every subsequential limit of $h(x,y)$ is at most $v$. A larger limit would contradict the lower bound on $W_L$ by the displayed separation applied to $v$ and a point strictly between $v$ and the limit. Every positive limit belongs to $\cD_K$. Indeed, $L b_L(h(x,y))\to3\pi/2$ along that subsequence by monotonicity and \eqref{eq:phase-sine}. The lower bound on $W_L$ forces both lengths to tend to $r$, and compactness gives the claim.

The minimum in \eqref{eq:jump-location} exists by compactness. Comparison with shortest inputs at half-chord $b$ gives
\begin{equation}\label{eq:jump-bracket}
 r^2 b_L(\gamma)^2-s_L\le\zeta_L^2\le r^2 b_L(b)^2+s_L.
\end{equation}
Hence $L\zeta_L/r\to3\pi/2$. By the preceding argument with $v=b$, minimizing pairs have half-chords tending to $b$, since $\cD_K\cap[\gamma,b]=\{b\}$. For their half-chords $h_L^*$, local uniformity in \eqref{eq:phase-sine} and continuity of $C$ yield $b_L(h_L^*)^2=b_L(b)^2+o(L^{-3})$. Using $\zeta_L^2\ge r^2 b_L(h_L^*)^2-s_L$ and \eqref{eq:jump-bracket}, then dividing the difference of squares by $\zeta_L+r b_L(b)\sim3\pi r/L$, proves the asserted location.

Pairs with $W_L<\zeta_L^2$ have half-chords below $\gamma$, so their limiting half-chords are at most $a$. Conversely, shortest inputs at half-chord $a$ are feasible strictly before $\zeta_L$ for large $L$, by the same separation if $a>0$, and trivially if $a=0$.

For any $\eta_L$ with $L\eta_L/r\to3\pi/2$, if the feasible half-chords have limit superior at most $u$, then $\limsup e_L(\eta_L)/r\le u$. Indeed, use \eqref{eq:stability} with $U=\min\{1,u+\eps\}$ for fixed $\eps>0$, then let $\eps\downarrow0$, using $\delta_L=o(L^{-1})$ and $L b_L(U)\to3\pi/2$. The same bound holds for the left limit using $W_L<\eta_L^2$, by applying \eqref{eq:stability} below $\eta_L$. This proves both upper bounds in \eqref{eq:jump-values}. The midpoint lower bounds for the two pairs give the reverse inequalities.

At $\eta_L=r b_L(t)$ the first argument with $v=t$ bounds all limiting feasible half-chords by $D_K(t)$, hence also the limit superior of the normalized error. For $0<t'<t$ shortest inputs realizing $D_K(t')$ are eventually feasible. Their midpoint gives the lower bound as $t'\uparrow t$ at points of continuity.
\end{proof}

The simpler condition $\delta_L=o(L^{-2})$ suffices for all the hypotheses. Indeed, by \eqref{eq:chords}, $\sqrt{W_L}\ge\sqrt{\rho\sigma}\,b_L(h)-\delta_L/2$, with the reverse bound using $+\delta_L/2$ at equal radii. Square the positive part of the lower bound and use $b_L(h)\le a_L=O(L^{-1})$ and boundedness of $K$ in both estimates.

For any finite list of distinct gaps the thresholds are eventually
distinct. Indeed, their right endpoints are distinct and the corresponding
values of $r b_L$ are separated on the scale $L^{-2}$ by
\eqref{eq:phase-sine}. The errors in the threshold locations in
Theorem~\ref{thm:jumps} are of smaller order.

For the kernel map itself, \eqref{eq:chords} gives the hypotheses of
Theorem~\ref{thm:jumps} with $s_L=\delta_L=0$. Consequently, for fixed
$d\ge2$ and all sufficiently large $L$, \eqref{eq:contacts-lp} yields
at least $d$ jumps on $\sph$ if $p<2$ and at least two if $p>2$.
For $p=2$ the exact curve \eqref{eq:euclid} is continuous at every depth.

For the last gap $(a,1)$ on $\sph$ with $p\ne2$, choose
$\max\{a,U\}<\gamma<1$ with $U$ from \eqref{eq:antipodal-exclusion}.
The minimum in \eqref{eq:jump-location} then gives $\zeta_L=r a_L$
for every $L\ge1$. In particular the jump sizes in
\eqref{eq:antipodal-jump} increase monotonically to $r(1-a)$, where
$a=\sqrt{(d-1)/d}$ for $p<2$ and $a=1/\sqrt2$ for $p>2$.

\begin{figure}[!htbp]
\centering
\begin{tikzpicture}[x=2.03cm,y=4.40cm,font=\footnotesize,line cap=round,line join=round]
\foreach \y in {.2,.4,.6,.8,1}{
 \draw[black!13] (0,\y)--(5.16,\y);
 \node[left=3pt] at (0,\y) {\footnotesize $\pgfmathprintnumber[fixed,precision=1]{\y}$};
}
\foreach \x/\lab in {0/0.95,1/0.96,2/0.97,3/0.98,4/0.99,5/1.00}{
 \draw[black!65] (\x,.2)--(\x,.178);
 \node[below=1.5pt] at (\x,.178) {\footnotesize $\lab$};
}
\draw[black!70,thin] (0,1.05)--(0,.2)--(5.16,.2);
\node[left=2.5pt] at (0,1.07) {$e$};
\node[right] at (5.16,.2) {$x$};
\draw[black!40,thin,densely dotted] (3.394334,.2)--(3.394334,.648676);
\draw[black!40,thin,densely dotted] (5,.2)--(5,1);
\draw[black!40,thin,densely dotted] (3.635078,.2)--(3.635078,0.707107);
\node[below=1.5pt,rust,font=\footnotesize] at (3.394334,.178) {$x_*$};
\node[below=1.5pt,black!85,font=\footnotesize] at (3.635078,.178) {$x_\perp$};
\draw[ink,line width=1.1pt] plot coordinates {
(-0.000000,0.454693) (0.166954,0.461981) (0.327877,0.469238) (0.483042,0.476463)
(0.632706,0.483656) (0.777114,0.490817) (0.916495,0.497944) (1.051064,0.505038)
(1.181027,0.512098) (1.306577,0.519124) (1.427897,0.526115) (1.545160,0.533070)
(1.658530,0.539990) (1.768163,0.546873) (1.874206,0.553720) (1.976801,0.560529)
(2.076079,0.567301) (2.172167,0.574034) (2.265187,0.580729) (2.355251,0.587385)
(2.442471,0.594001) (2.526948,0.600577) (2.608783,0.607113) (2.688071,0.613608)
(2.764900,0.620062) (2.839357,0.626475) (2.911525,0.632845) (2.981482,0.639172)
(3.049303,0.645457) (3.115060,0.651698) (3.178821,0.657895) (3.240654,0.664049)
(3.300619,0.670157) (3.358779,0.676220) (3.415191,0.682238) (3.469911,0.688211)
(3.522991,0.694136) (3.574484,0.700015) (3.624437,0.705848) (3.672899,0.711632)
(3.719915,0.717369) (3.765527,0.723058) (3.809779,0.728697) (3.852710,0.734288)
(3.894360,0.739830) (3.934765,0.745322) (3.973961,0.750763) (4.011983,0.756155)
(4.048866,0.761495) (4.084639,0.766784) (4.119336,0.772022) (4.152985,0.777208)
(4.185615,0.782341) (4.217255,0.787422) (4.247931,0.792450) (4.277669,0.797425)
(4.306495,0.802346) (4.334432,0.807213) (4.361504,0.812025) (4.387734,0.816784)
(4.413144,0.821487) (4.437755,0.826135) (4.461587,0.830728) (4.484661,0.835264)
(4.506995,0.839745) (4.528609,0.844169) (4.549521,0.848536) (4.569747,0.852846)
(4.589306,0.857099) (4.608214,0.861294) (4.626487,0.865432) (4.644140,0.869511)
(4.661189,0.873532) (4.677649,0.877494) (4.693534,0.881397) (4.708857,0.885240)
(4.723633,0.889024) (4.737875,0.892749) (4.751596,0.896413) (4.764808,0.900017)
(4.777524,0.903561) (4.789755,0.907044) (4.801514,0.910466) (4.812812,0.913826)
(4.823660,0.917126) (4.834070,0.920363) (4.844051,0.923539) (4.853615,0.926652)
(4.862772,0.929704) (4.871533,0.932692) (4.879906,0.935618) (4.887902,0.938482)
(4.895531,0.941282) (4.902803,0.944018) (4.909725,0.946692) (4.916309,0.949301)
(4.922563,0.951847) (4.928495,0.954329) (4.934116,0.956746) (4.939433,0.959100)
(4.944456,0.961389) (4.949193,0.963613) (4.953653,0.965772) (4.957844,0.967867)
(4.961775,0.969896) (4.965454,0.971860) (4.968890,0.973759) (4.972090,0.975592)
(4.975064,0.977360) (4.977820,0.979062) (4.980366,0.980698) (4.982709,0.982269)
(4.984859,0.983773) (4.986824,0.985211) (4.988612,0.986583) (4.990230,0.987888)
(4.991688,0.989128) (4.992994,0.990300) (4.994156,0.991406) (4.995182,0.992445)
(4.996081,0.993418) (4.996861,0.994324) (4.997530,0.995163) (4.998096,0.995935)
(4.998569,0.996640) (4.998957,0.997278) (4.999267,0.997849) (4.999509,0.998353)
(4.999691,0.998790) (4.999821,0.999160) (4.999908,0.999462) (4.999961,0.999697)
(4.999989,0.999866) (4.999999,0.999966) (5.000000,1.000000)
};
\draw[rust,line width=1.1pt] plot coordinates {
(-0.000000,0.329365) (0.099709,0.330763) (0.199212,0.332163) (0.298514,0.333563)
(0.397618,0.334964) (0.496529,0.336367) (0.595252,0.337771) (0.693791,0.339176)
(0.792150,0.340582) (0.890334,0.341989) (0.988346,0.343398) (1.086191,0.344808)
(1.183872,0.346219) (1.281395,0.347631) (1.378763,0.349045) (1.475979,0.350460)
(1.573048,0.351876) (1.669974,0.353293) (1.766761,0.354712) (1.863412,0.356132)
(1.959931,0.357553) (2.056322,0.358975) (2.152588,0.360399) (2.248734,0.361824)
(2.344762,0.363250) (2.440677,0.364678) (2.536481,0.366107) (2.632179,0.367537)
(2.727774,0.368968) (2.823269,0.370401) (2.918668,0.371836) (3.013974,0.373271)
(3.109190,0.374708) (3.204320,0.376146) (3.299367,0.377586) (3.394334,0.379027)
};
\draw[rust,line width=1.1pt] plot coordinates {
(3.394334,0.648676) (3.394712,0.651049) (3.395847,0.653421) (3.397744,0.655791)
(3.400407,0.658161) (3.403841,0.660529) (3.408050,0.662897) (3.413037,0.665263)
(3.418807,0.667628) (3.425365,0.669993) (3.432713,0.672357) (3.440856,0.674720)
(3.449798,0.677082) (3.459544,0.679443) (3.470096,0.681804) (3.481459,0.684165)
(3.493636,0.686525) (3.506632,0.688884) (3.520451,0.691243) (3.535095,0.693602)
(3.550570,0.695960) (3.566878,0.698318) (3.584024,0.700676) (3.602011,0.703034)
(3.620843,0.705391) (3.640524,0.707749) (3.661058,0.710107) (3.682447,0.712464)
(3.704697,0.714822) (3.727811,0.717180) (3.751792,0.719539) (3.776645,0.721897)
(3.802372,0.724256) (3.828979,0.726615) (3.856467,0.728975) (3.884842,0.731335)
(3.914107,0.733696) (3.944266,0.736057) (3.975322,0.738419) (4.007279,0.740781)
(4.040142,0.743145) (4.073913,0.745509) (4.108597,0.747874) (4.144198,0.750240)
(4.180719,0.752607) (4.218164,0.754975) (4.256538,0.757344) (4.295843,0.759714)
(4.336085,0.762085) (4.377266,0.764457) (4.419392,0.766831) (4.462465,0.769206)
(4.506490,0.771583) (4.551471,0.773961) (4.597413,0.776340) (4.644318,0.778721)
(4.692191,0.781104) (4.741037,0.783488) (4.790860,0.785874) (4.841663,0.788262)
(4.893451,0.790652) (4.946229,0.793043) (5.000000,0.795437)
};

\draw[ink,thin] (.68,.646)--(1,.50232);
\node[above,ink] at (.68,.646) {$\mathbb S_2^2$};
\draw[rust,thin] (1.66,.279)--(1.95,.352);
\node[left,rust] at (1.66,.279) {$\mathbb S_\infty^2$};
\node[fill=black,draw=white,inner sep=0pt,minimum size=3.9pt,line width=.35pt,rotate=45] at (3.635078,0.707107) {};
\foreach \pt in {(3.394334,0.379027),(5.000000,0.795437)}
 \draw[rust,fill=white,line width=.95pt] \pt circle[radius=2.05pt];
\foreach \pt in {(3.394334,0.648676),(5.000000,1.000000)}
 \fill[rust] \pt circle[radius=2.35pt];
\end{tikzpicture}
\caption{Optimal kernel recovery error $e$ against $x=\eta/a_{64}$, computed numerically from Theorems~\ref{thm:sphere} and~\ref{thm:finite}. For each $x$ we take the largest angle satisfying $M(\theta)f_{64}(\theta)\le x a_{64}$ on the cube boundary up to $x=1$. Open and filled circles mark left limits and attained values at jumps, respectively. The diamond marks $x_\perp$.}\label{fig:finite-jumps}
\end{figure}
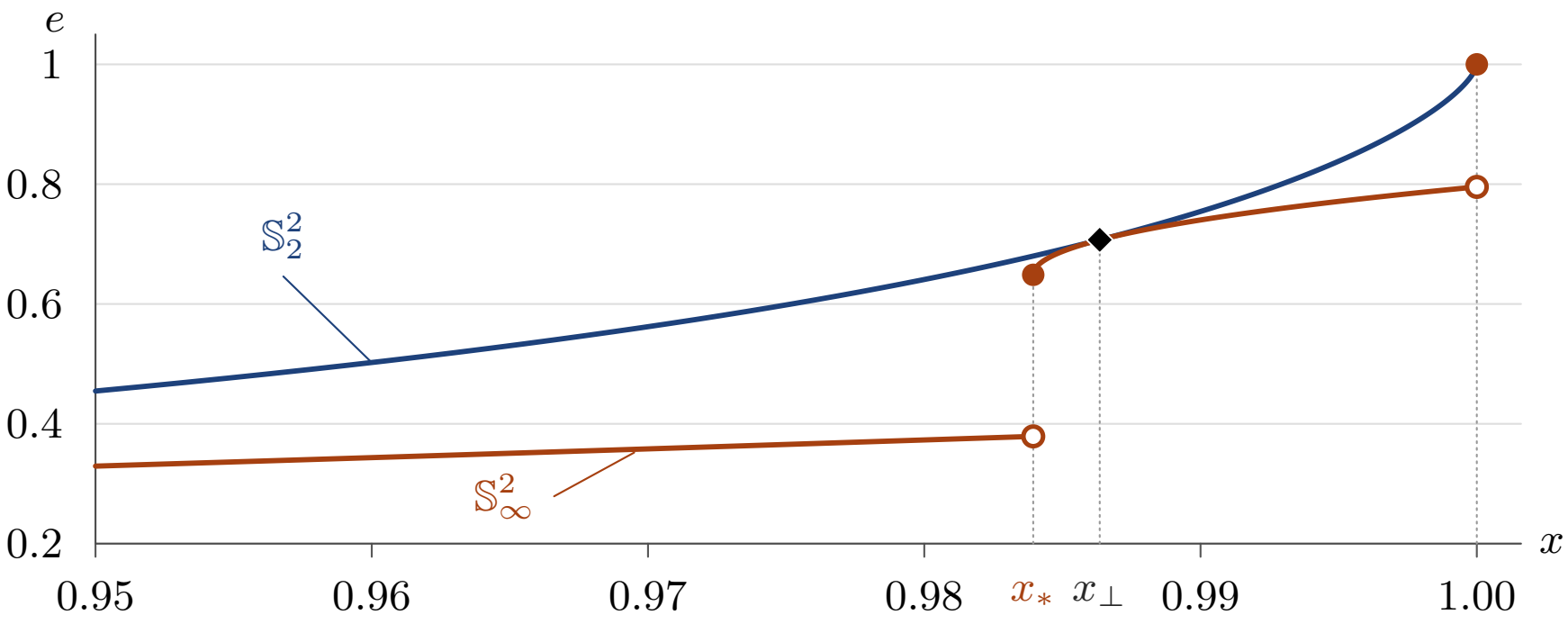

Figure~\ref{fig:finite-jumps} compares the sphere and the cube boundary for $d=3$ and $L=64$. The error on the cube boundary jumps at $x_*\simeq0.98394$ and at $x=1$. The first jump precedes $x_\perp=a_{65}/a_{64}\simeq0.98635$, where $e_1$ and $e_2$ first admit a common observation.

\subsection{Lengths and angles for a pair of inputs}\label{subsec:two-trajectories}

We now return to the random network \eqref{eq:network} and assume
that all layers have width $m$. We first consider a single pair of
unit vectors $u,v$. The estimates below will be used twice. To locate
the jumps we need them simultaneously for all pairs. To recover a
scalar it will suffice to apply them to $u$ and $-u$.

Write $R_j(u)=\norm{h_j(u)}_2$, and denote the unit directions after
$j$ layers by $u_j,v_j$, using a fixed unit vector in the appropriate
space whenever an output vanishes. Put $H_j=\norm{u_j-v_j}_2/2$.
For the $j$th layer $T_j$ write $a=T_j(u_{j-1})$, $b=T_j(v_{j-1})$ and set
\[
 A_j=\norm{a}_2^2,\quad B_j=\norm{b}_2^2,\quad \beta_j=b_1(H_{j-1}),\quad
 P_j=\frac{\norm{a-b}_2^2}{4\beta_j^2}-1,
\]
where $P_j=0$ if $\beta_j=0$. Consider the random vectors
\begin{equation}\label{eq:pair-increments}
 Y_j=\left(A_j-1,B_j-1,P_j,\frac{A_j-B_j}{H_{j-1}}\right),
 \qquad 0/0=0.
\end{equation}
Dividing the last difference by $H_{j-1}$ takes account of the fact
that the changes in the two lengths are strongly correlated when
the directions are close.

Let $\E_{j-1}$ denote conditional expectation given the first $j-1$
layers. Given these layers, each coordinate $X_j$ of $Y_j$ is an
average of $m$ independent centred variables with uniformly bounded
exponential moments of their absolute values at a small positive
argument. Indeed, centring follows from \eqref{eq:norm-mean} and
\eqref{eq:relu-covariance}. For $P_j$ use
$\beta_j\ge H_{j-1}/\sqrt2$ and the Lipschitz property of $\sigma$.
For the last coordinate use
$|\sigma(s)^2-\sigma(t)^2|\le|s-t|(|s|+|t|)$ and the fact that the
Gaussian row evaluated at $u_{j-1}-v_{j-1}$ has standard deviation
$2H_{j-1}$. In particular,
\begin{equation}\label{eq:pair-moments}
 \E_{j-1}Y_j=0,\qquad
 \E_{j-1}\norm{Y_j}_2^2\le C/m,\qquad
 \E_{j-1}e^{\lambda X_j}\le e^{C\lambda^2/m}\quad (|\lambda|\le cm).
\end{equation}
These estimates apply also on trajectories which have already
reached zero.

The next lemma shows why it suffices to control partial sums of
the centred quantities, even though the angle evolves nonlinearly.

\begin{lemma}\label{lem:pair}
Put
\[
 S_L=\max_{k\le L}\left\|\sum_{j=1}^kY_j\right\|_2
          +\sum_{j=1}^L\norm{Y_j}_2^2.
\]
There are absolute constants $c,C>0$ such that on $\{S_L\le c\}$
the lengths are positive and, for $u\ne v$,
\begin{equation}\label{eq:pair-log}
 \max_{k\le L}\left(
 |\log R_k(u)|+|\log R_k(v)|+
 \left|\log\frac{H_k}{b_k(H_0)}\right|\right)\le C S_L .
\end{equation}
For $u=v$ the same estimate holds with the last term omitted.
\end{lemma}
\begin{proof}
All increments are small on this event. The identities
$2\log R_k(u)=\sum_{j\le k}\log A_j$ and
$2\log R_k(v)=\sum_{j\le k}\log B_j$ give the length bounds by
Taylor expansion. This proves the claim if $u=v$. Suppose now that
$u\ne v$. The cosine rule for the outputs of the current layer gives
\[
 4\sqrt{A_j B_j}\,H_j^2
  =4\beta_j^2(1+P_j)-(\sqrt{A_j}-\sqrt{B_j})^2.
\]
The subtracted term is bounded by $C\norm{Y_j}_2^2\beta_j^2$ by
\eqref{eq:pair-increments}. Thus $H_0>0$ implies $H_j>0$
inductively, and
\[
 \xi_j:=\log(H_j/\beta_j)
 =\tfrac12P_j-\tfrac14(A_j+B_j-2)+O(\norm{Y_j}_2^2).
\]
In particular $\max_{k\le L}|\sum_{j\le k}\xi_j|\le C S_L$.
By Lemma~\ref{lem:quotient} the function $z\mapsto\log b_1(e^z)$
on $(-\infty,0]$ is nondecreasing and $1$-Lipschitz. Hence
$z_j=\log(H_j/b_j(H_0))$ satisfies
$z_j=c_j z_{j-1}+\xi_j$ for some $0\le c_j\le1$, with $z_0=0$.
For fixed $k$ the weights in
\[
 z_k=\sum_{j=1}^k\xi_j\prod_{i=j+1}^k c_i
\]
are nondecreasing in $j$ and end at one. Summation by parts gives
$|z_k|\le2\max_{l\le k}|\sum_{j\le l}\xi_j|$. This last argument
holds for each realization, so no independence or predictability
of the weights is required.
\end{proof}

\subsection{Jumps for networks of finite width}\label{subsec:wide-jumps}

We pass from a fixed pair to the entire sphere. We shall keep track
of the fluctuation of each length and of the smaller fluctuation of
the difference of two lengths separately. Only the latter has to be
controlled on the scale $o(L^{-3/2})$ to resolve all the jumps.

\begin{lemma}\label{lem:wide-approx}
Fix $d\ge2$ and let $m/(L\log L)\to\infty$ as $L\to\infty$.
Put $\tau=\sqrt{(\log L)/m}$ and $R_u=R_L(u)$. With probability
tending to one all unit inputs have nonzero outputs and, uniformly
in $u,v\in S^{d-1}$,
\begin{equation}\label{eq:wide-directions}
 \begin{aligned}
 |R_u-1|&\le C_d(\sqrt L\,\tau+L^{-4}),\\
 |R_u-R_v|&\le C_d(\tau+L^{-4}),\\
 |h(h_L(u),h_L(v))-b_L(h(u,v))|&\le C_d(\tau/\sqrt L+L^{-4}).
 \end{aligned}
\end{equation}
On the same event,
\begin{equation}\label{eq:wide-approx}
 \sup_{x,y\in\mathbb B_2^d}
 \left|\norm{h_L(x)-h_L(y)}_2-d_L(x,y)\right|
 \le C_d(\sqrt L\,\tau+L^{-4}).
\end{equation}
\end{lemma}
\begin{proof}
We first reduce the problem to polynomially many unit vectors. For one layer $T(v)=\sqrt{2/m}\,\sigma(Gv)$ and any fixed integer $q>2d$,
\begin{equation}\label{eq:increment-moment}
 \E\norm{T(u)-T(v)}_2^{2q}\le(1+C_q/m)\norm{u-v}_2^{2q}.
\end{equation}
Indeed, the squared distance is the average of $m$ independent variables $X_i=2(\sigma(\ip{g_i}{u})-\sigma(\ip{g_i}{v}))^2$, where $g_i$ are the rows of $G$. Their common mean is $d_1(u,v)^2\le\norm{u-v}_2^2$ by \eqref{eq:relu-covariance} and Theorem~\ref{thm:bilip}. Also $X_i\le2\ip{g_i}{u-v}^2$. Expanding the $q$th power, the terms with distinct indices contribute at most $\norm{u-v}_2^{2q}$. The $O_q(m^{q-1})$ terms with repeated indices are bounded using the Gaussian moment of order $2q$. This gives \eqref{eq:increment-moment}. Iterating conditionally and using $m\ge L$ yields
\[
 \E\norm{h_L(u)-h_L(v)}_2^{2q}\le C_q'\norm{u-v}_2^{2q}.
\]

Take $2^{-j}$-nets $\mathcal N_j$ of $S^{d-1}$ of cardinality at most $(3\cdot2^j)^d$ and put $J=\lceil8\log_2 L\rceil$. For $j\ge J$ consider all pairs from consecutive nets at distance at most $2^{1-j}$. By Markov's inequality and a union bound, the probability that any such pair has output distance greater than $2^{-j/2}$ at any of these scales is at most
\[
 C_{d,q}\sum_{j\ge J}2^{2dj-jq}=o(1).
\]
Choose a nearest net point at each scale for every direction. Telescoping the distances and using continuity of $h_L$ gives, simultaneously for all $u\in S^{d-1}$ and their chosen $u_J\in\mathcal N_J$,
\begin{equation}\label{eq:net-limit}
 \norm{h_L(u)-h_L(u_J)}_2\le C2^{-J/2}\le C L^{-4}.
\end{equation}

Fix $u,v\in\mathcal N_J$. We apply \eqref{eq:pair-moments} to
each coordinate $X_j$ of $Y_j$. Iterating the conditional
exponential bound and using the exponential Markov inequality gives
\[
 \max_{j\le L}|X_j|\le C_d\tau,\qquad
 \max_{k\le L}\left|\sum_{j\le k}X_j\right|\le C_d\sqrt L\,\tau
\]
except on an event of probability at most $4L\exp(-c C_d^2 m\tau^2)$
for large $L$. Here the exponential parameters are of order
$C_d m\tau$ and $C_d m\tau/\sqrt L$, respectively. Taking $C_d$
large, we may take a union bound over all $O_d(L^{16d})$ net pairs.
Since $\sqrt L\,\tau=o(1)$, we have
$S_L\le C_d(\sqrt L\,\tau+L\tau^2)\le C_d'\sqrt L\,\tau$.
Lemma~\ref{lem:pair} proves the first and third estimates in
\eqref{eq:wide-directions} on the net, using $b_L\le a_L=O(1/L)$.
It also gives, simultaneously for every net pair and $1\le j\le L$,
\[
 H_{j-1}\le 2a_{j-1}\le C_0/j
\]
with an absolute constant $C_0$.

To estimate the length difference apply \eqref{eq:pair-moments}
to the last coordinate of $Y_j$ multiplied by
$H_{j-1}\mathbf1_{\{H_{j-1}\le C_0/j\}}$. This multiplier depends
only on the preceding layers. Thus, for
$X_j'=(A_j-B_j)\mathbf1_{\{H_{j-1}\le C_0/j\}}$, we have
\[
 \E_{j-1}\exp(\lambda X_j')\le\exp(C\lambda^2/(mj^2))
 \qquad(|\lambda|\le cm).
\]
Since $\sum_j j^{-2}<\infty$, the same argument gives
$|\sum_{j\le L} X_j'|\le C_d\tau$ simultaneously on the net with
probability tending to one. Intersecting the two events, all the
indicators equal one. On this intersection,
\[
 |\log A_j-\log B_j-(A_j-B_j)|
 \le C_d\tau|A_j-B_j|\le C_d'\tau^2/j .
\]
The sum of these remainders is $O_d(\tau^2\log(eL))=o(\tau)$.
This proves the second estimate of \eqref{eq:wide-directions} on
the net.

By \eqref{eq:net-limit} every output length on the sphere is at
least $1/2$ for large $L$. Normalization is Lipschitz there. Hence
\eqref{eq:net-limit} and Theorem~\ref{thm:bilip} extend all three
estimates to the sphere at cost $O(L^{-4})$. Finally, for inputs
of lengths $\rho,\sigma\le1$, replacing the output lengths by
$\rho,\sigma$ costs at most $C_d(\sqrt L\,\tau+L^{-4})$ by homogeneity.
The distance $\sqrt{(\rho-\sigma)^2+4\rho\sigma H_L^2}$ is
$2$-Lipschitz in $H_L$, proving \eqref{eq:wide-approx}.
\end{proof}

We can now distinguish two questions about finite networks. To locate
each jump, the error in the squared angular term must be smaller than
the separation of the squared thresholds. To see a single jump on
$\sph$ we can instead vary the input directions slightly to compensate
for the difference in output lengths.

\begin{proof}[Proof of Theorem~\ref{main:jumps}]
The kernel assertions follow from Theorem~\ref{thm:jumps} and
Proposition~\ref{prop:antipodal-jump}. We first prove the limits
\eqref{eq:mr-jump} for the random network when
$m/(L^3\log L)\to\infty$. Work on the events of
Lemma~\ref{lem:wide-approx}. For $d=1$ we may add a zero coordinate
to each input and an independent Gaussian column to the first
matrix. By homogeneity, \eqref{eq:wide-approx} on a ball containing
$K$ gives $\delta_L=o(L^{-1})$. For $x=\rho u$, $y=\sigma v$ with
$u,v$ unit vectors,
\begin{equation}\label{eq:random-split}
 W_L(x,y)=\tfrac14(\rho R_u-\sigma R_v)^2
       +\rho\sigma R_uR_v\,h(h_L(u),h_L(v))^2.
\end{equation}
By \eqref{eq:wide-directions} and $b_L\le a_L=O(1/L)$ the second
term differs from $\rho\sigma b_L(h(x,y))^2$ by at most
$C_K(\tau L^{-3/2}+L^{-5})$. The first term is nonnegative and
for $\rho=\sigma$ it is at most $C_K(\tau^2+L^{-8})$. We may
therefore take in Theorem~\ref{thm:jumps}
\[
 s_L=C_K\big(\tau^2+\tau L^{-3/2}+L^{-5}\big)=o(L^{-3}),
 \qquad \tau=\sqrt{(\log L)/m}.
\]
Thus \eqref{eq:mr-jump} holds along every sequence of realizations
on these events and hence in probability. For a fixed finite list
of gaps the thresholds are eventually distinct, as observed after
Theorem~\ref{thm:jumps}. The counts for $\sph$ follow from
\eqref{eq:contacts-lp}.

Now suppose only that $m/(L\log L)\to\infty$, and take
$K=\sph$ with $d\ge2$ and $p\ne2$ fixed. Write
\[
 b=\min(\cD_K\setminus\{0\})
  =\begin{cases}1/\sqrt d,&0<p<2,\\
                 1/\sqrt2,&2<p\le\infty.\end{cases}
\]
Choose $\gamma=b/2$ in \eqref{eq:jump-location}. We prove that
\begin{equation}\label{eq:weak-jump}
 \frac{L\zeta_L}r\longrightarrow\frac{3\pi}2,\qquad
 \frac{e_L(\zeta_L-)}r\longrightarrow0,\qquad
 \liminf_{L\to\infty}\frac{e_L(\zeta_L)}r\ge b
\end{equation}
along every sequence of realizations on the events of
Lemma~\ref{lem:wide-approx}. Indeed, $R_u=1+o(1)$ uniformly, and
$Lh(h_L(u),h_L(v))\to3\pi/2$ uniformly on $h(u,v)\ge c$ for each
fixed $c>0$ by
\eqref{eq:wide-directions} and \eqref{eq:phase-sine}. The angular
term in \eqref{eq:random-split} gives the required lower bound on
$\zeta_L$.

For the upper bound choose $u,v\in\cM_K$ with $h(u,v)=b$.
Suppose $R_u\le R_v$, interchanging $u,v$ if necessary.
Put $\rho(w)=1/\norm{w}_p$ and take a short arc of unit directions
from $u$ to $w_0$ such that $h(w,v)>\gamma$ throughout the arc and
$\rho(w_0)>r$. This is possible since the minimum directions are
isolated and $d\ge2$. For large $L$,
\[
 r R_u\le r R_v<\rho(w_0)R_{w_0}.
\]
Continuity gives a point $w$ on the arc with $\rho(w)R_w=rR_v$.
For the inputs $\rho(w)w$ and $rv$ the radial term in
\eqref{eq:random-split} vanishes. Their output half-distance is
$rR_v h(h_L(w),h_L(v))\sim3\pi r/(2L)$, proving the first limit.

Consider pairs of inputs with output distance at most $2\zeta_L$.
If their half-chords have a positive subsequential limit, the
angular term in \eqref{eq:random-split} forces both input lengths
to tend to $r$ along that subsequence. Compactness then puts the
limit in $\cD_K$. For pairs with output distance strictly below
$2\zeta_L$ we have $h<\gamma$, so their half-chords tend uniformly
to zero. Their input lengths differ by $o(1)$ by the radial term
and uniform convergence of $R_u$ to one. Hence the supremum of
their input distances tends to zero, proving the left limit by
Lemma~\ref{lem:modulus}. A minimizing pair in \eqref{eq:jump-location}
has $h\ge\gamma$, so every limiting half-chord is at least $b$.
The midpoint bound proves the last assertion of \eqref{eq:weak-jump}.
In particular, for every $\eps>0$,
\[
 \Prob\{e_L(\zeta_L)-e_L(\zeta_L-)\ge r(b-\eps)\}\longrightarrow1.
\]

All thresholds are measurable minima over fixed compact sets. The
errors are measurable by \eqref{eq:variance}, since that maximum
is upper semicontinuous in the weights and noise bound by compactness.
Left limits at positive thresholds can be taken along a countable
sequence.
\end{proof}

The proof also gives convergence at prescribed noise levels away
from the jumps, by the last assertion of Theorem~\ref{thm:jumps}.

\begin{corollary}\label{cor:network-profile}
Let $K$ and $r$ be as in Theorem~\ref{main:profile}. If all layers have
the same width $m$ with $m/(L^3\log L)\to\infty$, then at every continuity point
$t\in(0,1)$ of $D_K$,
\[
 \frac{\risk{h_L}{K}{r b_L(t)}}{r}\longrightarrow D_K(t)
 \qquad\text{in probability}.
\]
\end{corollary}

The weaker width condition in \eqref{eq:weak-jump} gives a lower
bound on the size of one jump. It leaves open how many of the
other jumps can be distinguished. To understand why locating a
threshold is more demanding, we next consider just two inputs.

\section{Distances and recovery on a line at finite width}\label{sec:finite}

In this section every layer has width $m\ge2$, and we study a fixed antipodal
pair $x,-x$ with $\norm{x}_2=1$. At finite width, the output lengths remain
random even when the directions have become close. A radial fluctuation
created at the first layer is propagated through the whole network by
positive homogeneity. We show that this effect prevents the raw antipodal
distance from tracking the kernel scale $1/L$ when
$\sqrt m\ll L\ll m$. The proof separates one first-layer radius from all
subsequent randomness. We shall then see why the kernel nevertheless
predicts the optimal error on the entire segment when $L=o(m)$.

\subsection{Fluctuations of the output lengths}

\begin{lemma}\label{lem:norm-moments}
Let $U$ be the output after $q\ge0$ independent Gaussian layers of width $m$, starting from a deterministic unit vector. Then
\begin{equation}\label{eq:norm-moments}
 \E\norm{U}_2^2=1,
 \qquad \E\norm{U}_2^4=(1+5/m)^q.
\end{equation}
Consequently,
\begin{equation}\label{eq:norm-lower-tail}
 \Prob(\norm{U}_2<1/2)
 \le\frac{16}{9}\bigl((1+5/m)^q-1\bigr).
\end{equation}
\end{lemma}
\begin{proof}
Conditional on a nonzero input vector, the ratio of squared output norm to squared input norm has the distribution
\[
 T=\frac2m\sum_{j=1}^m\sigma(Z_j)^2,
 \qquad Z_j\ \text{independent }N(0,1).
\]
Since $\E\sigma(Z)^2=1/2$ and $\E\sigma(Z)^4=3/2$, we have $\E T=1$ and $\E T^2=1+5/m$. Conditional expectation proves \eqref{eq:norm-moments} by induction, including the zero-output event. Chebyshev's inequality applied to $\norm{U}_2^2$ gives \eqref{eq:norm-lower-tail}.
\end{proof}

Conditional on precisely $k\ge1$ neurons being active, the length of
the first-layer image of a unit vector has the distribution of
$\sqrt{2/m}\,\chi_k$. In order to estimate the probability that this
length belongs to a short interval, we need a density bound which is
uniform in $k$.

\begin{lemma}\label{lem:chi-density}
There is an absolute constant $C$ such that the density of $\sqrt{2/m}\,\chi_k$ is bounded by $C\sqrt m$ for every $m\ge1$ and every integer $k\ge1$.
\end{lemma}
\begin{proof}
The density of $\chi_k$ on $(0,\infty)$ is
\[
 f_k(t)=\frac{2^{1-k/2}}{\Gamma(k/2)}t^{k-1}e^{-t^2/2}.
\]
For $k=1$ its supremum is $\sqrt{2/\pi}$. For $k\ge2$ its maximum occurs at $t=\sqrt{k-1}$, and the usual lower Stirling bound for $\Gamma(k/2)$ gives a uniform bound on that maximum. Rescaling the density proves the assertion.
\end{proof}

The two preceding lemmas allow us to compare the fluctuations of
one of the first-layer lengths with the distance $2a_L$ predicted
by the kernel for a pair of antipodal unit vectors.

\begin{numberedtheorem}\label{thm:radial}
There is an absolute constant $C$ such that, for every $m\ge2$, every $L\ge1$, every unit vector $x\in\R^d$, and every $t\ge0$,
\begin{equation}\label{eq:radial-smallball}
 \Prob\bigl(\norm{h_L(x)-h_L(-x)}_2\le t\bigr)
 \le 2^{-m}
 +\frac{16}{9}\bigl((1+5/m)^{L-1}-1\bigr)
 +C\sqrt m\,t.
\end{equation}
In particular, if $m\to\infty$ and $\sqrt m\ll L=L_m\ll m$, then for every fixed $M>0$,
\begin{equation}\label{eq:radial-limit}
 \Prob\bigl(\norm{h_L(x)-h_L(-x)}_2\le M/L\bigr)\longrightarrow0.
\end{equation}
Consequently \eqref{eq:radial-intro} holds.
\end{numberedtheorem}
\begin{proof}
Write $a=\norm{h_1(x)}_2$ and $b=\norm{h_1(-x)}_2$. Their nonzero coordinates have disjoint supports. If $K$ is the number of positive coordinates of $G_1x$, then $K\sim\mathrm{Bin}(m,1/2)$, and, conditional on $K=k$,
\begin{equation}\label{eq:chi-pair}
 a\ \stackrel{d}=\sqrt{2/m}\,\chi_k,
 \qquad b\ \stackrel{d}=\sqrt{2/m}\,\chi_{m-k},
\end{equation}
independently, with $\chi_0=0$.

Whenever both first-layer outputs are nonzero, their normalized directions are orthogonal. Rotational invariance of $G_2$ implies that the joint law of their subsequent images is the same as the law obtained by starting the remaining $L-1$ layers from two fixed orthonormal vectors. If one first-layer output is zero, choose an arbitrary orthogonal auxiliary direction. Multiplication by its zero radius makes this choice immaterial. Positive homogeneity therefore gives the distributional representation
\begin{equation}\label{eq:radial-factor}
 \norm{h_L(x)-h_L(-x)}_2\ \stackrel{d}=\ \norm{aU-bV}_2,
\end{equation}
where $(U,V)$ is independent of $(a,b,K)$ and has the law of the remaining network applied to two fixed orthonormal unit vectors. For $L=1$, take $U,V$ to be those unit vectors. The equality of distances follows from the orthogonality of the actual first-layer outputs. No equality in distribution of the unrotated output vectors is needed in this case.

On $\{K\ge1,\ \norm{U}_2\ge1/2\}$, condition on $K,b,U,V$. By Lemma~\ref{lem:chi-density}, the probability that
\[
 \bigl|a\norm{U}_2-b\norm{V}_2\bigr|\le t
\]
is at most $C\sqrt m\,t$, because the permitted interval for $a$ has length at most $4t$. The reverse triangle inequality shows that $\norm{aU-bV}_2\le t$ implies this scalar inequality. Now $\Prob(K=0)=2^{-m}$, and Lemma~\ref{lem:norm-moments} with $q=L-1$ controls the remaining exceptional event. This proves \eqref{eq:radial-smallball}.

If $L/m\to0$, then $(1+5/m)^{L-1}-1=O(L/m)$. Substituting $t=M/L$ in \eqref{eq:radial-smallball} proves \eqref{eq:radial-limit}. Finally, $d_L(x,-x)=2a_L\sim3\pi/L$, which proves the asserted ratio limit.
\end{proof}

\begin{remark}\label{rem:radial-scope}
The obstruction concerns raw feature distances in the regime $L=o(m)$. It rules out a blanket relative-kernel approximation theorem covering all sequences with $m=o(L^2)$ in that regime. It does not establish a universal width requirement for every depth-width relation. A reconstruction lower bound does not follow from this discrepancy, since it can make equal-radius antipodal inputs easier to distinguish. Normalizing nonzero outputs to the sphere would remove this radial effect, but would also remove information about the input radius.
\end{remark}

\subsection{Exact local recovery on a line}

The preceding distinction can be made precise without probability. Positive homogeneity allows unequal input radii to compensate for unequal output norms.

\begin{proposition}\label{prop:line}
Let $\Phi:\R^d\to Y$ be positively homogeneous, let $u\in S^{d-1}$, and put
\[
 v=\Phi(u),\quad w=\Phi(-u),\quad
 p=\norm{v}_Y,\quad q=\norm{w}_Y,\quad c=\ip{v}{w}_Y.
\]
Assume $p,q>0$, $c\ge0$, and $c<pq$. Define
\begin{equation}\label{eq:beta}
 \lambda_*=\frac{q^2+c}{p^2+q^2+2c},
 \qquad
 \beta=\left(\frac{p^2q^2-c^2}{p^2+q^2+2c}\right)^{1/2}.
\end{equation}
Then $\beta$ is the exact lower Lipschitz constant of $\Phi$ on the line $\R u$. Moreover, for $R>0$ and
\begin{equation}\label{eq:line-noise}
 0\le\eta\le\frac{R\beta}{2\max\{\lambda_*,1-\lambda_*\}},
\end{equation}
one has
\begin{equation}\label{eq:line-risk}
 \risk{\Phi}{[-R,R]u}{\eta}=\eta/\beta.
\end{equation}
\end{proposition}
\begin{proof}
For two inputs on opposite rays, write them as $tu$ and $-su$, with $s,t\ge0$ and $s+t>0$. Their distance ratio is
\[
 \frac{\norm{tv-sw}_Y}{s+t}
 =\norm{\lambda v-(1-\lambda)w}_Y,
 \qquad\lambda=\frac{t}{s+t}.
\]
The squared norm on the right is a quadratic polynomial. Its minimum over $[0,1]$ occurs at $\lambda_*$ and equals $\beta^2$. The assumptions imply $0<\lambda_*<1$. Distances on a single ray have ratios $p$ or $q$, both at least $\beta$, so this is also the global lower constant on the line.

The Lipschitz extension theorem gives the upper bound in \eqref{eq:line-risk}. For the lower bound, choose
\[
 t=\frac{2\eta\lambda_*}{\beta},
 \qquad s=\frac{2\eta(1-\lambda_*)}{\beta}.
\]
Condition \eqref{eq:line-noise} ensures $s,t\le R$. Their feature distance is $2\eta$, whereas their input distance is $2\eta/\beta$. The midpoint argument completes the proof.
\end{proof}

If $\theta$ is the angle between $v$ and $w$, then
\begin{equation}\label{eq:beta-angle}
 \beta=\frac{pq\sin\theta}{\sqrt{p^2+q^2+2pq\cos\theta}}.
\end{equation}
If the images of the two unit vectors have different lengths, their
distance can be large in comparison with $\beta$. The freedom to
choose two different input lengths is therefore essential in passing
from a statement about one pair to a recovery result on a segment.

\subsection{The cost of recovering a scalar at equal widths}\label{subsec:equal-scalar}

To study a prescribed line we can dispense with the nets in
Lemma~\ref{lem:wide-approx}. The resulting estimate holds even if
the dimension varies, provided the direction is chosen before the
weights are drawn.

\begin{proposition}\label{prop:equal-line}
Let $u$ be a fixed unit vector, $R>0$ and $0<\eps<1$. For a Gaussian
network of depth $L\ge1$ and common width $m$, with probability at
least $1-CL/(m\eps^2)$ we have simultaneously for all $\eta\ge0$,
\begin{equation}\label{eq:equal-line}
 (1-\eps)\min\{R,\eta/a_L\}
 \le \risk{h_L}{[-R,R]u}{\eta}
 \le (1+\eps)\min\{R,\eta/a_L\}.
\end{equation}
The constant $C$ is absolute.
\end{proposition}
\begin{proof}
Apply Lemma~\ref{lem:pair} with $v=-u$, so $H_0=1$.
By \eqref{eq:pair-moments}, the partial sums of $Y_j$ form a martingale.
Orthogonality of its differences and Doob's inequality give
\[
 \E\max_{k\le L}\left\|\sum_{j=1}^kY_j\right\|_2^2
 \le 4\sum_{j=1}^L\E\norm{Y_j}_2^2\le CL/m .
\]
Thus $\Prob(S_L>t)\le CL/(mt^2)$ for $0<t<1$ by Markov's inequality.
On $\{S_L\le t\}$, for sufficiently small $t$, all outputs of the
pair are nonzero and \eqref{eq:pair-log} gives
\begin{equation}\label{eq:fixed-pair}
 |R_L(u)-1|+|R_L(-u)-1|+
 \max_{1\le k\le L}|H_k/a_k-1|\le C t .
\end{equation}

Write $p=R_L(u)$, $q=R_L(-u)$ and $H=H_L$. Since $0<H\le1/\sqrt2$,
Proposition~\ref{prop:line} applies with $c=pq(1-2H^2)$. In the
notation of \eqref{eq:beta} we have
\[
 \lambda_*-\tfrac12=\frac{q^2-p^2}{2(p^2+q^2+2c)},\qquad
 \frac{\beta}{H}=\frac{2pq\sqrt{1-H^2}}
 {\sqrt{(p-q)^2+4pq(1-H^2)}} .
\]
It follows uniformly in $L$ that
$|\lambda_*-1/2|+|\beta/a_L-1|\le C't$. Put
$B=2\max\{\lambda_*,1-\lambda_*\}$. By \eqref{eq:line-risk}
up to noise $R\beta/B$ and monotonicity thereafter,
\[
 \min\{R/B,\eta/\beta\}\le\risk{h_L}{[-R,R]u}{\eta}
 \le\min\{R,\eta/\beta\},
\]
where the upper bound follows from \eqref{eq:kir-risk} and the
zero decoder. Take $t$ a sufficiently small absolute multiple of
$\eps$.
\end{proof}

\begin{proof}[Proof of the finite-width assertion of Theorem~\ref{main:cost}]
For every fixed $0<\eps<1$ the exceptional probability in
Proposition~\ref{prop:equal-line} tends to zero if $L=o(m)$.
The supremum in \eqref{eq:finite-line-intro} is measurable as an
extended random variable since, by right continuity, it may be
taken over positive rational $\eta$.
\end{proof}

In particular, when $\sqrt m\ll L\ll m$, the distance between the
images of $u$ and $-u$ exceeds its kernel prediction by a factor
tending to infinity in probability, yet the relative error in the
kernel prediction for recovery on $[-1,1]u$ tends to zero uniformly
over all positive noise levels. In the first problem the two input
lengths are prescribed. In the second the two lengths may compensate
for fluctuations of the network.

\subsection{Locating the jump for two prescribed inputs}\label{subsec:two-point}

On the set $\{u,-u\}$ the only threshold is half the distance between
the two images, with error one at all noise levels if the images coincide. We can determine exactly how wide the layers must
be to locate this threshold to the precision in \eqref{eq:mr-jump}.

\begin{numberedtheorem}\label{thm:two-point}
Let $u$ be a fixed unit vector and let
$\zeta_L=\norm{h_L(u)-h_L(-u)}_2/2$ for a Gaussian network of
common width $m=m(L)\ge2$. As $L\to\infty$,
\begin{equation}\label{eq:two-point}
 L^2(\zeta_L-a_L)\longrightarrow0\ \text{in probability}
 \quad\Longleftrightarrow\quad m/L^3\longrightarrow\infty .
\end{equation}
\end{numberedtheorem}
\begin{proof}
Suppose first that $m/L^3\to\infty$. We use $O_{\Prob}$ for
boundedness in probability after division by the indicated scale.
By the bound on $S_L$ and \eqref{eq:fixed-pair},
\[
 |p-1|+|q-1|+\max_{k\le L}|H_k/a_k-1|
       =O_{\Prob}(\sqrt{L/m}),
 \qquad p=R_L(u),\quad q=R_L(-u).
\]
In particular $H_{j-1}\le C_0/j$ for all $j\le L$ with probability
tending to one. As in Lemma~\ref{lem:wide-approx}, use the martingale
differences $(A_j-B_j)\mathbf1_{\{H_{j-1}\le C_0/j\}}$. Their
conditional second moments are bounded by $C/(mj^2)$, so their sum
is $O_{\Prob}(m^{-1/2})$. The Taylor remainder in passing from
$\sum_j(A_j-B_j)$ to $2\log(p/q)$ is bounded on $\{S_L\le c\}$ by
$C\sum_j\norm{Y_j}_2^2=O_{\Prob}(L/m)=o_{\Prob}(m^{-1/2})$.
Consequently $p-q=O_{\Prob}(m^{-1/2})$. Now
\[
 \zeta_L^2=\tfrac14(p-q)^2+pqH_L^2
 =a_L^2+O_{\Prob}\big(m^{-1}+a_L^2\sqrt{L/m}\big)
 =a_L^2+o_{\Prob}(L^{-3})
\]
on events of probability tending to one. Since $a_L\asymp1/L$,
this proves sufficiency.

For necessity we show that, for $0<t\le1/2$,
\begin{equation}\label{eq:two-smallball}
 \sup_{a>0}\Prob\bigl(|\zeta_L/a-1|\le t\bigr)\le C t\sqrt{m/L}.
\end{equation}
The conditional law of the two images under a fresh Gaussian layer
depends only on the Gram matrix of the two incoming vectors. Indeed,
before applying the activation, each row gives a centred Gaussian
pair with covariance equal to $2/m$ times this Gram matrix, independently
of the other rows. We may thus generate the pair using $L$ independent
$m\times2$ standard Gaussian matrices with the usual scaling.
Before each layer represent the pair in $\R^2$ by the
columns of the positive semidefinite square root of its Gram matrix.
This prescription works also for degenerate pairs and commutes with
simultaneous multiplication of both vectors by any positive scalar.

As a function of the $n=2mL$ independent Gaussian entries in this
construction the final half-distance is positively homogeneous of
degree $L$. Separating their joint radius and direction gives
$\zeta_L\stackrel{d}=Z\chi_n^L$ with $Z\ge0$ independent of $\chi_n$.
For the densities in Lemma~\ref{lem:chi-density},
\[
 e^s f_n(e^s)=(\E\chi_n)f_{n+1}(e^s)\le C\sqrt n .
\]
For each $z>0$ the conditional density of $\log\zeta_L$ given $Z=z$ is
bounded by $C\sqrt n/L$. The interval in \eqref{eq:two-smallball}
has logarithmic length $\log((1+t)/(1-t))\le3t$, and $Z=0$
contributes nothing. This proves \eqref{eq:two-smallball}.
If $L^2(\zeta_L-a_L)\to0$ in probability, the probability in \eqref{eq:two-smallball}
with $a=a_L$ and $t=\eps/L$ tends to one for every fixed $\eps>0$.
On a subsequence with $m/L^3$ bounded the upper bound is strictly
less than one for sufficiently small $\eps$, a contradiction.
\end{proof}

For the two prescribed inputs the cubic power of $L$ is thus
necessary. On the whole sphere the minimizing pair in
\eqref{eq:jump-location} may depend on the weights. Indeed, it was
precisely this freedom that allowed us to match the output lengths
in the proof of \eqref{eq:weak-jump}. The necessity in
\eqref{eq:two-point} does not carry over by restriction to a pair.

\section{Compressive information and Gelfand numbers}\label{sec:compression}

Let us return to the central sections in the introduction. Suppose
that the first layer takes $m$ linear measurements of an input in
the unit ball $B_X$ of a finite-dimensional quasi-normed space $X$
before applying the activation. We measure the error in a Hilbert
space $H$ into which $X$ embeds. Recall that the Gelfand numbers
of the identity $I:X\to H$ are given by
\begin{equation}\label{eq:gelfand}
 c_n(I)=\inf_{\substack{M\subset X\ \mathrm{linear}\\ \operatorname{codim}M<n}}
       \sup_{x\in B_X\cap M}\norm{x}_H.
\end{equation}
For any linear $A:X\to\R^m$ and any $\Phi=\Psi\circ A$, the points
$x$ and $-x$ have the same image whenever $x\in B_X\cap\ker A$.
Since $\operatorname{codim}(\ker A)\le m$, it follows for all $\eta\ge0$ that
\begin{equation}\label{eq:gelfand-lower}
 \risk{\Phi}{B_X}{\eta}
 \ge\sup_{x\in B_X\cap\ker A}\norm{x}_H
 \ge c_{m+1}(I).
\end{equation}
For $A=W_1$ this bound holds for every realization of the network,
irrespective of the subsequent layers. For the relation between
random sections of ellipsoids and optimal recovery from random
linear information we refer to Hinrichs, Krieg, Novak, Prochno and
Ullrich~\cite{HinrichsKriegNovakProchnoUllrich2021}.

For $0<p\le1$ and $1\le m<N^2$ we shall use
\begin{equation}\label{eq:schatten-width}
 c_{m+1}(\Id:\cS_p^N\to\cS_2^N)
 \asymp_p
 \rho_{m,p,N}:=
 \min\left\{1,\left(\frac{N}{m+1}\right)^{1/p-1/2}\right\},
\end{equation}
see \cite[Theorem~5.1]{ChavezDominguezKutzarova2015} and
\cite[Proposition~3.3]{ProchnoStrzelecki2022}. The case $p=1$
is due to Carl and Defant~\cite{CarlDefant1997}.

What is needed for a matching upper bound? Let $K\subset H$ be
nonempty and contained in the ball of radius $R$ about the origin.
It suffices to control the inverse above a certain distance. Indeed,
suppose that for some $\rho\ge0$ and $\alpha>0$,
\begin{equation}\label{eq:coarse}
 \norm{\Phi(x)-\Phi(y)}_Y\ge\alpha\norm{x-y}_H
 \quad\text{whenever }x,y\in K\text{ and }\norm{x-y}_H>\rho.
\end{equation}
Any two inputs compatible with the same observation have images
at distance at most $2\eta$. Choosing one such input or returning
the origin, whichever gives the better bound, yields
\begin{equation}\label{eq:coarse-risk}
 \risk{\Phi}{K}{\eta}
 \le\min\{R,\max\{\rho,2\eta/\alpha\}\}.
\end{equation}
Likewise, $\norm{x-y}_H\le\rho+b\norm{\Phi(x)-\Phi(y)}_Y$ on $K$
with $b\ge0$ gives the upper bound $\min\{R,\rho+2b\eta\}$.
On $B_{\cS_p^N}$ we seek \eqref{eq:coarse} with
$\rho\asymp_p\rho_{m,p,N}$ and $\alpha\asymp1/L$. The point is
that only the observation error is then multiplied by $L$.

\begin{example}[Cancellation]\label{ex:cancellation}
Controlling the inverse on an approximating set alone can amplify
the approximation error by a factor of $1/\alpha$.
Take $0<\rho\le\alpha\le1$,
$K=[-1,1]\times[-\rho,\rho]$ and $\Phi(u,v)=\alpha u+v$.
Replacing $(u,v)$ by $(u,0)$ changes both input and output by at
most $\rho$, and the lower Lipschitz constant on the segment is
$\alpha$. Yet $\Phi$ maps both $\pm(\rho/\alpha,-\rho)$ to zero,
so $\risk{\Phi}{K}{0}\ge\rho/\alpha$.
\end{example}

\section{A Gaussian bottleneck followed by wider layers}\label{sec:expanded}

We now prove a two-sided finite-network recovery estimate. The first hidden layer has width $m$, while each later layer has a larger common width $M$. We choose the later block to be stably invertible on the whole first-layer code space $\R^m$. All matrices remain independent Gaussian matrices.

\subsection{A coarse inverse for the first Gaussian ReLU layer}

In view of \eqref{eq:coarse-risk}, it suffices to control the
contraction of distances between points which are sufficiently far
apart. The separation required in the first layer can be expressed
in terms of the Gaussian width of the input set.

For a nonempty compact subset $K$ of a finite-dimensional Hilbert space $H$, define its absolute Gaussian width by
\begin{equation}\label{eq:gaussian-width}
 w(K)=\E\sup_{x\in K}|\ip{g}{x}_H|,
 \qquad g\sim N(0,I_H).
\end{equation}
The following argument is a direct small-ball estimate using symmetrization, contraction, and bounded differences. We use the standard inequalities in \cite{LedouxTalagrand1991}.

\begin{lemma}\label{lem:first-layer}
There are absolute constants $C_0,c_0,c_1>0$ with the following property. Let $g_1,\ldots,g_m$ be independent standard Gaussian vectors in $H$, and set
\[
 T_m(x)=\sqrt{\frac2m}\bigl(\sigma(\ip{g_j}{x}_H)\bigr)_{j=1}^m.
\]
With probability at least $1-\exp(-c_0m)$,
\begin{equation}\label{eq:first-layer-coarse}
 \norm{T_m(x)-T_m(y)}_2\ge c_1\norm{x-y}_H
\end{equation}
simultaneously for all $x,y\in K$ satisfying
\[
 \norm{x-y}_H\ge\rho:=C_0w(K)/\sqrt m.
\]
If the threshold exceeds the diameter of $K$, the assertion is vacuous.
\end{lemma}
\begin{proof}
The case $K\subset\{0\}$ is immediate. Otherwise $w(K)>0$. We may assume that at least one pair meets the stated distance threshold. For distinct $x,y\in K$, define
\[
 f_{x,y}(g)=\frac{\sigma(\ip{g}{x})-\sigma(\ip{g}{y})}{\norm{x-y}_H}.
\]
The identity $\sigma(t)-\sigma(-t)=t$ gives
\[
 f_{x,y}(g)-f_{x,y}(-g)=\frac{\ip{g}{x-y}}{\norm{x-y}_H}.
\]
The right-hand side is standard Gaussian. By symmetry and the triangle inequality,
\begin{equation}\label{eq:first-smallball}
 \Prob(|f_{x,y}(g)|\ge1/2)
 \ge q:=\tfrac12\Prob(|Z|\ge1)>0,
 \qquad Z\sim N(0,1).
\end{equation}

Let $\mathcal F_\rho$ be the class of these functions with $\norm{x-y}_H\ge\rho$. For independent Rademacher variables $\varepsilon_j$, its absolute Rademacher average satisfies
\begin{equation}\label{eq:rad-complexity}
 \begin{split}
 \mathcal R_m(\mathcal F_\rho)
 &:=\E\sup_{f\in\mathcal F_\rho}
       \left|\frac1m\sum_{j=1}^m\varepsilon_j f(g_j)\right|\\
 &\le\frac2\rho\E\sup_{x\in K}
       \left|\frac1m\sum_{j=1}^m\varepsilon_j\sigma(\ip{g_j}{x})\right|\\
 &\le\frac4\rho\E\sup_{x\in K}
       \left|\frac1m\sum_{j=1}^m\varepsilon_j\ip{g_j}{x}\right|
 =\frac{4w(K)}{\rho\sqrt m}.
 \end{split}
\end{equation}
The second inequality is scalar contraction, with a factor two allowed for the absolute supremum. The final equality follows from the Gaussian law of $\sum_j\varepsilon_jg_j$.

Let $\chi$ be zero on $[-1/4,1/4]$, equal to $4|t|-1$ when $1/4<|t|<1/2$, and equal to one when $|t|\ge1/2$. This function takes values in $[0,1]$, is $4$-Lipschitz, and vanishes at zero. Put
\[
 Z_m=\sup_{f\in\mathcal F_\rho}
 \left|\frac1m\sum_{j=1}^m\chi(f(g_j))-\E\chi(f(g))\right|.
\]
Symmetrization and contraction give $\E Z_m\le16\mathcal R_m(\mathcal F_\rho)$. Replacing one sample changes $Z_m$ by at most $1/m$, so the bounded-differences inequality yields
\[
 \Prob(Z_m>\E Z_m+t)\le e^{-2mt^2}.
\]
Choose $C_0$ so that $64/C_0\le q/4$, and take $t=q/4$. Outside an event of probability $e^{-q^2m/8}$, one has $Z_m\le q/2$. Since \eqref{eq:first-smallball} implies $\E\chi(f(g))\ge q$, it follows that
\[
 \inf_{f\in\mathcal F_\rho}\frac1m\sum_{j=1}^m
  \mathbf1_{\{|f(g_j)|\ge1/4\}}\ge q/2.
\]
Therefore every relevant pair satisfies
\[
 \norm{T_m(x)-T_m(y)}_2^2
 =\frac2m\norm{x-y}_H^2\sum_{j=1}^m f_{x,y}(g_j)^2
 \ge\frac q{16}\norm{x-y}_H^2.
\]
This proves the lemma with $c_1=\sqrt q/4$. Compactness and the positive lower bound on $\norm{x-y}_H$ make the classes separable, so the suprema used above are measurable.
\end{proof}

For the nuclear-norm unit ball, Gaussian duality gives
\begin{equation}\label{eq:width-nuclear}
 w(B_{\cS_1^N})=\E\norm{\Gamma}_{\mathrm{op}}\le2\sqrt N,
\end{equation}
where $\Gamma$ has independent standard Gaussian entries. One way to see the last estimate is to compare the process $\ip{\Gamma u}{v}$ on $S^{N-1}\times S^{N-1}$ with $\ip{g}{u}+\ip{g'}{v}$ for independent standard Gaussian vectors. If $a=\ip{u}{u'}$ and $b=\ip{v}{v'}$, the difference between the squared increment distances of the second and first processes is $2(1-a)(1-b)\ge0$. Gaussian comparison and $\E\norm{g}_2\le\sqrt N$ prove \eqref{eq:width-nuclear}.

\subsection{Inverse stability of the later layers}

We recall the range-restricted weight distribution condition of Cocola \cite[Definition~4.3]{Cocola2022}. Let $J$ denote the depth of the later block. To use its normalization, write
\[
 \mathcal G_0(x)=x,\qquad
 \mathcal G_j(x)=\sigma(V_j\mathcal G_{j-1}(x)),\qquad
 H_j(x)=2^{j/2}\mathcal G_j(x),\quad H=H_J.
\]
For a matrix $V$ and a vector $r$, let $V_{+,r}=\operatorname{diag}(\mathbf1_{\{Vr>0\}})V$. If $z$ is standard Gaussian in the domain of $V$, put
\[
 Q_{r,s}=\E\bigl[zz^{\mathsf T}
  \mathbf1_{\{\ip{z}{r}>0,\ \ip{z}{s}>0\}}\bigr].
\]
The network satisfies R2WDC with tolerance $\eps$ if, at every layer $j$,
\begin{equation}\label{eq:r2wdc}
 \left|\ip{\bigl((V_j)_{+,r}^{\mathsf T}(V_j)_{+,s}-Q_{r,s}\bigr)u}{v}\right|
 \le\eps\norm{u}_2\norm{v}_2
\end{equation}
for all $r,s$ in the range of $\mathcal G_{j-1}$ and all $u,v$ in the difference set of that range. The zero vector is in every range, so range vectors are also admissible differences. For nonzero $r,s$,
\begin{equation}\label{eq:Q-facts}
 Q_{r,r}=\tfrac12 I,
 \qquad
 \ip{Q_{r,s}r}{s}
 =\tfrac12\norm{r}_2\norm{s}_2
    \psi\!\left(\frac{\ip{r}{s}}{\norm{r}_2\norm{s}_2}\right).
\end{equation}

Under the local hypotheses of \cite[Proposition~C.4]{Cocola2022},
equation~(26) there controls the image difference after application
of the transposed Jacobian. Combining this with the bound on the
Jacobian in \cite[Proposition~C.2, equation~(22)]{Cocola2022}
gives a local inverse estimate. We obtain a global bound by looking at the last layer at which the two directions still make an angle of order at least $1/J$. From then on the neurons active on both inputs preserve a fixed fraction of the distance.

\begin{proposition}\label{prop:block-inverse}
There are absolute constants $a,c_*>0$ such that if $\mathcal G_J$ satisfies R2WDC with
\begin{equation}\label{eq:tolerance}
 0<\eps\le c_*/(J+1),\qquad J\ge1,
\end{equation}
then
\begin{equation}\label{eq:block-inverse}
 \frac{a}{J+1}\norm{x-y}_2
 \le\norm{H(x)-H(y)}_2
 \le2\norm{x-y}_2
 \qquad(x,y\in\R^k).
\end{equation}
For $x,y\ne0$, the normalized output correlation $r_J(x,y)$ satisfies
\begin{equation}\label{eq:correlation-block}
 \left|r_J(x,y)-F_J\!\left(\frac{\ip{x}{y}}{\norm{x}_2\norm{y}_2}\right)\right|
 \le6J\eps.
\end{equation}
\end{proposition}
\begin{proof}
Take $c_*\le1/32$. Applying \eqref{eq:r2wdc} with the same gate and test vector gives
\begin{equation}\label{eq:block-norms}
 (1-2\eps)^j\norm{x}_2^2
 \le\norm{H_j(x)}_2^2
 \le(1+2\eps)^j\norm{x}_2^2,\qquad 0\le j\le J.
\end{equation}
This proves \eqref{eq:block-inverse} if one input is zero. Otherwise the correlations are well defined. By \eqref{eq:Q-facts} each update has the form
\[
 r_j=\frac{\psi(r_{j-1})+2\delta_{xy}}
 {\sqrt{(1+2\delta_x)(1+2\delta_y)}},
 \qquad |\delta_{xy}|,|\delta_x|,|\delta_y|\le\eps.
\]
Thus $|r_j-\psi(r_{j-1})|\le6\eps$. Since $\psi$ is $1$-Lipschitz this proves \eqref{eq:correlation-block}.

For the forward bound, consider the interior of a full-dimensional cell of a common polyhedral partition on which all prefixes are linear. At $x\ne0$ in this interior every vector $D H_{j-1}(x)z$ is a scalar multiple of a range difference. The next derivative acts on it by $\sqrt2(V_j)_{+,H_{j-1}(x)}$, including when a preactivation vanishes identically on the cell. By \eqref{eq:r2wdc} the squared length grows by a factor at most $1+2\eps$. Thus $\norm{DH(x)}_{\mathrm{op}}\le(1+2\eps)^{J/2}\le2$. Continuity and the finite piecewise linear structure give the global bound.

Write $D_j=\norm{H_j(x)-H_j(y)}_2$ and let $\theta_j$ be the angle between the two nonzero vectors. In the first layer all gates in $\R^k$ are available. For $x+y\ne0$, the inequality $|\sigma(s)-\sigma(t)|\ge\frac12|s-t|\mathbf1_{\{s+t>0\}}$ yields
\begin{equation}\label{eq:first-block-floor}
 D_1^2\ge\tfrac12\norm{(V_1)_{+,x+y}(x-y)}_2^2
 \ge(\tfrac14-\tfrac\eps2)D_0^2.
\end{equation}
The last bound also holds for $y=-x$, since $D_1^2=2\norm{V_1x}_2^2$ and we may add the two gate estimates at $x$ and $-x$.

For $1\le j<J$ put $r=H_j(x)$, $s=H_j(y)$ and $u=r-s$. Keep only coordinates active for both $r$ and $s$ in layer $j+1$. Positive homogeneity makes the normalized ranges admissible in \eqref{eq:r2wdc}, whence
\begin{equation}\label{eq:common-gates}
 D_{j+1}^2\ge 2\ip{(V_{j+1})_{+,r}u}{(V_{j+1})_{+,s}u}
 \ge\left(1-\frac{\theta_j+\sin\theta_j}{\pi}-2\eps\right)D_j^2.
\end{equation}
Indeed, in the plane of $r,s$ the common positive sector has opening $\pi-\theta_j$. Integrating $\cos^2$ and $\sin^2$ about its bisector gives the two eigenvalues $(\pi-\theta_j\pm\sin\theta_j)/\pi$ of $2Q_{r,s}$. On the orthogonal complement the eigenvalue is $1-\theta_j/\pi$. For $\theta_j=0$ use \eqref{eq:Q-facts}.

Since $\theta_j\le\pi/2$ for $j\ge1$, the factor in \eqref{eq:common-gates} is at least $1/8$. For $\theta_j\le\alpha:=1/(4(J+1))$ it is at least $1-1/(4(J+1))$. If there is a last $i\in\{1,\ldots,J\}$ with $\theta_i>\alpha$, then
\begin{equation}\label{eq:last-angle}
 D_i\ge\sin(\theta_i/2)(\norm{H_i(x)}_2+\norm{H_i(y)}_2)
 \ge cD_0/(J+1)
\end{equation}
by the cosine rule and \eqref{eq:block-norms}. Only the step from $i$ to $i+1$, if present, can require the coarse factor $1/8$. All subsequent factors together are at least
\begin{equation}\label{eq:small-angle-product}
 (1-1/(4(J+1)))^J\ge 3/4.
\end{equation}
If every angle from layer one onwards is at most $\alpha$, start from \eqref{eq:first-block-floor} and apply \eqref{eq:small-angle-product}. This also covers $J=1$.
\end{proof}

\subsection{Sufficient Gaussian layer widths}

For the noise lower bound we also need an upper estimate on the angle between two outputs. We use the Gaussian weight distribution condition on low-dimensional subspaces, as in \cite{HandVoroninski2018,Daskalakis2020,Cocola2022}. We include the concentration argument to keep the dependence on the depth explicit.

\begin{lemma}\label{lem:gaussian-block}
Let the $J$ layers of $\mathcal G_J$ on $\R^k$ have width $M$ and independent $N(0,1/M)$ entries. Suppose \eqref{eq:tolerance} holds and $0<\delta<1$. If
\begin{equation}\label{eq:width-block}
 M\ge C\eps^{-2}\big[kJ\log(eJ/\eps)+\log(2/\delta)\big],
\end{equation}
then with probability at least $1-\delta$ the block satisfies R2WDC with tolerance $\eps$ and, for all nonzero $x,y$,
\begin{equation}\label{eq:angular-block}
 e^{-CJ\eps} b_J(h(x,y))\le h(H(x),H(y))
 \le e^{CJ\eps} b_J(h(x,y)).
\end{equation}
Here $h$ denotes half the distance between the unit directions.
\end{lemma}
\begin{proof}
First restrict one layer to a fixed $q$-dimensional subspace. We claim that \eqref{eq:r2wdc} holds for all four vectors in that subspace except with probability at most
\[
 2\exp\{Cq\log(C/\eps)-cM\eps^2\}.
\]
In orthonormal coordinates write $P_M$ for the empirical average over the $M$ standard Gaussian rows $g$ before scaling, $P$ for expectation, $g_v=\ip{g}{v}$ and $I_v=\mathbf1_{\{g_v>0\}}$. By symmetry of the matrix it suffices to bound $|(P_M-P)g_u^2 I_r I_s|$ by $\eps/2$ on a $1/4$-net of unit test vectors $u$, uniformly over unit $r,s$. Zero gates give zero.

Set $t=c_0\eps$ with $c_0$ small and take a $t^2$-net of unit gate vectors. For net points $u,r_0,s_0$ apply Bernstein's inequality with deviation $t$ to
\[
 g_u^2 I_{r_0}I_{s_0},\qquad
 g_u^2\mathbf1_{\{|g_{r_0}|\le t\}},\qquad
 g_u^2\mathbf1_{\{g_u^2>1/t\}},\qquad g_u^2 .
\]
All have uniformly bounded exponential moments at a fixed positive argument. The middle two expectations are $O(t)$ by Gaussian conditioning and the fourth moment, respectively. A union bound over at most $(C/t)^{Cq}$ choices gives the stated failure estimate. The last bound and the $1/4$-net give $P_Mg_v^2\le2\norm{v}_2^2$ for all $v$ by applying the net estimate to the centred covariance.

If $\norm{r-r_0}_2\le t^2$, a change of gate outside the slab $|g_{r_0}|\le t$ requires $|g_{r-r_0}|\ge t$. The fraction of such rows is at most $2t^2$ by the covariance bound. Their contribution with $g_u^2\le1/t$ is at most $2t$. The slab and the tail contribute $O(t)$ as well. The same argument applies to $P$ and to the second gate. Taking $c_0$ small proves the claim.

Conditional on the earlier layers, the range before layer $j$ lies in a union of at most $(eM/k)^{k(j-1)}$ linear subspaces of dimension at most $k$. Indeed, on each such subspace $M$ hyperplanes cut out at most $\sum_{i=0}^k\binom Mi\le(eM/k)^k$ full-dimensional regions, and continuity includes their boundaries. Let $\mathcal E$ denote the event that at every layer the estimate
in the claim holds on every sum of at most six of the corresponding
subspaces, for all four vectors in that sum. This implies R2WDC,
since two gates and two range differences involve at most six
subspaces. The total failure probability is at most
\[
 2J\exp\{CkJ\log(eM/k)+Ck\log(C/\eps)-cM\eps^2\}\le\delta .
\]
For the last inequality use $\log(eM/k)\le\log(eAJ/\eps^2)+M\eps^2/(AkJ)$ with $A$ sufficiently large and then \eqref{eq:width-block}.

For the angular estimate take unit incoming directions $u,v$ and $T=\sqrt2\,\sigma(V\,\cdot)$ at this layer. The segment $w_t=u+t(v-u)$ need not lie in the range of the preceding
layers. It does lie in a sum of two of the covering subspaces, so
on $\mathcal E$ the estimate applies to all gates along this segment. Integrate $\sqrt2 V_{+,w_t}(v-u)$ along it to obtain $T(v)-T(u)$. Squaring this integral and applying the claim to the gates at $w_t,w_s$ gives
\[
 \left|\norm{T(u)-T(v)}_2^2-d_1(u,v)^2\right|\le 2\eps\norm{u-v}_2^2.
\]
Indeed the integral with $Q_{w_t,w_s}$ gives the Gaussian expectation by the same identity for one row. Integrating the derivative of $\norm{T(w_t)}_2^2-\norm{w_t}_2^2$ gives
$|\norm{T(u)}_2^2-\norm{T(v)}_2^2|\le4\eps\norm{u-v}_2$.
These identities hold also for segments in a gate hyperplane since the corresponding coordinate is identically zero. Both output norms are $1+O(\eps)$. Subtracting their squared difference from the squared distance as in \eqref{eq:chords} and using $b_1(h)\ge h/\sqrt2$ gives $h(T(u),T(v))=(1+O(\eps))b_1(h(u,v))$, after reducing $c_*$ if necessary. Since $b_1$ is increasing and $b_1(h)/h$ is nonincreasing, the relative factors multiply at worst. Iteration gives \eqref{eq:angular-block}, also when $h(u,v)=0$.
\end{proof}

For the remaining results we take $k=m$, $J=L-1$, $0<\delta<1$ and
\begin{equation}\label{eq:suffix-width-condition}
 0<\eps\le c_*/L,\qquad
 M\ge C\eps^{-2}\big[mL\log(eL/\eps)+\log(2/\delta)\big].
\end{equation}
With $\eps=c_*/L$, an explicit sufficient width is
\begin{equation}\label{eq:explicit-suffix-width}
 M\ge C\big[m L^3\log(eL)+L^2\log(2/\delta)\big].
\end{equation}
The constants are absolute. We do not claim that this dependence on depth is optimal.

\subsection{Recovery after a compressive first layer}

For a first-layer width $m$, a total depth $L\ge2$, and a later width $M$, define
\begin{equation}\label{eq:expanded-network}
 \begin{split}
 h_1(x)&=\sqrt{2/m}\,\sigma(A_1x),\\
 h_j(x)&=\sqrt{2/M}\,\sigma(A_jh_{j-1}(x)),\qquad2\le j\le L.
 \end{split}
\end{equation}
Here $A_1$ has size $m\times\dim(H)$, $A_2$ has size $M\times m$, and every later $A_j$ has size $M\times M$. All entries of all matrices are independent standard Gaussian variables. The block formed by layers $2,\ldots,L$ has latent dimension $m$ and depth $J=L-1$.

Suppose that two inputs are compatible with the same observation of the last layer. Their final activation vectors are at most $2\eta$ apart. By Proposition~\ref{prop:block-inverse}, their first-layer vectors must then be within $2L\eta/a$ of one another. Lemma~\ref{lem:first-layer} now gives two possibilities. Either the inputs were already closer than the resolution $C_0w(K)/\sqrt m$ of the first layer, or their distance is at most a constant times $L\eta$. This is why the factor $L$ multiplies only the noise level in the following estimate.

\begin{numberedtheorem}\label{thm:expanded-general}
Let $K\subset H$ be nonempty and compact, and contained in the ball of radius $R$ centred at the origin. In \eqref{eq:expanded-network}, set $J=L-1$, $\eps=c_*/L$, and suppose that $M$ satisfies \eqref{eq:suffix-width-condition}. Then, with probability at least $1-e^{-cm}-\delta$, simultaneously for every $\eta\ge0$,
\begin{equation}\label{eq:expanded-upper}
 \risk{h_L}{K}{\eta}
 \le\min\left\{R,\max\left\{C\frac{w(K)}{\sqrt m},CL\eta\right\}\right\}.
\end{equation}
On the same event, $\risk{h_L}{K}{0}=\risk{h_1}{K}{0}$.
\end{numberedtheorem}
\begin{proof}
Intersect the event of Lemma~\ref{lem:first-layer} with the R2WDC event of Lemma~\ref{lem:gaussian-block}. Proposition~\ref{prop:block-inverse} gives
\[
 \norm{h_L(x)-h_L(y)}_2
 \ge\frac aL\norm{h_1(x)-h_1(y)}_2
 \ge\frac{ac_1}L\norm{x-y}_H
\]
whenever $\norm{x-y}_H\ge C_0w(K)/\sqrt m$. Applying \eqref{eq:coarse-risk} gives \eqref{eq:expanded-upper}. The probabilities combine by a union bound. Finally, the later block is injective on the whole code space $\R^m$, so the noiseless equality follows from Proposition~\ref{prop:postprocess}.
\end{proof}

The factor $L$ in the noise term is unavoidable on every fixed compact symmetric star-shaped class of positive radius. As in Proposition~\ref{prop:line}, choosing different lengths on two opposite rays can compensate for unequal random output norms, leaving only the small angle between the two representations. This mechanism requires no matrix structure.

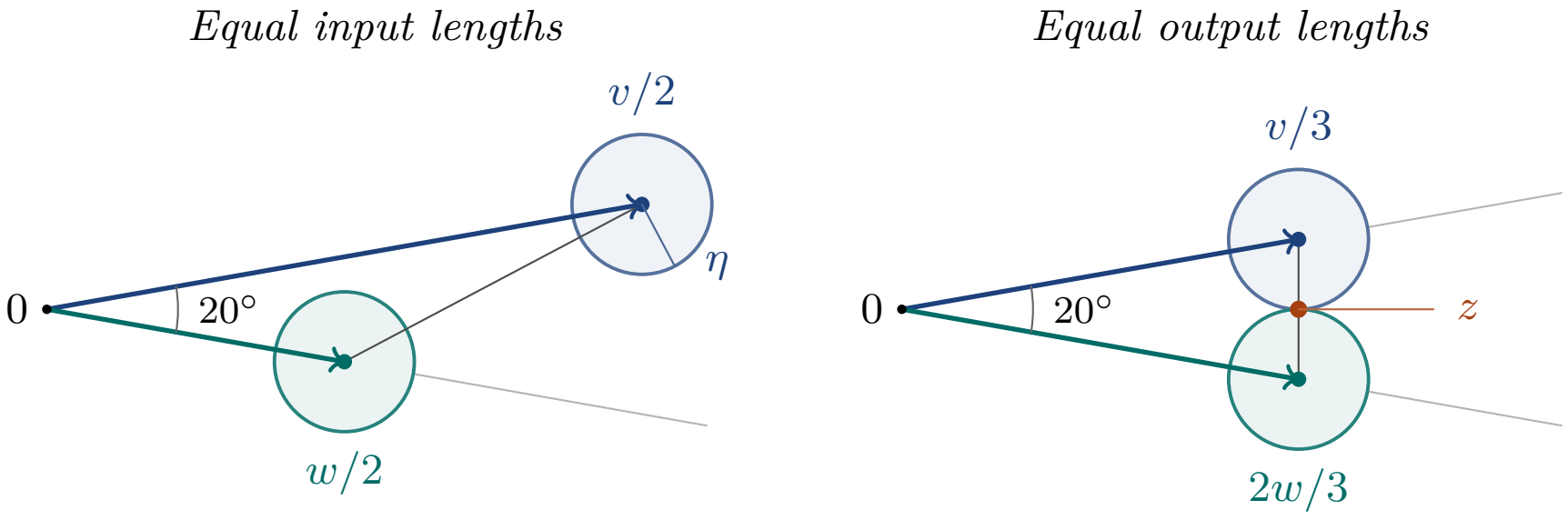
\begin{figure}[!htbp]
\centering
\begin{tikzpicture}[x=1cm,y=1cm,font=\footnotesize,line cap=round,scale=.935]
\pgfmathsetmacro{\nr}{4.7*(2/3)*sin(10)}
\foreach \shift/\a/\b/\head/\up/\down in {
0/4.7/2.35/{Equal input lengths}/{v/2}/{w/2},
6.65/3.13333333/3.13333333/{Equal output lengths}/{v/3}/{2w/3}}{
\begin{scope}[shift={(\shift,0)}]
\node at (2.55,2.18) {\itshape \head};
\coordinate (P) at (10:\a);
\coordinate (Q) at (-10:\b);
\draw[black!29] (0,0)--(10:5.21) (0,0)--(-10:5.21);
\filldraw[fill=ink!7,draw=ink!75,line width=.72pt] (P) circle[radius=\nr cm];
\filldraw[fill=sea!8,draw=sea!85,line width=.72pt] (Q) circle[radius=\nr cm];
\draw[ink,line width=1pt,->] (0,0)--(P);
\draw[sea,line width=1pt,->] (0,0)--(Q);
\draw[black!70,thin] (P)--(Q);
\fill[ink] (P) circle[radius=1.7pt];
\fill[sea] (Q) circle[radius=1.7pt];
\fill (0,0) circle[radius=1.05pt];
\node[left] at (0,0) {$0$};
\draw[black!60,thin] (1.02,0) ++(-.015,-.177) arc[start angle=-10,end angle=10,radius=1.02cm];
\node[font=\scriptsize] at (1.42,0) {$20^\circ$};
\node[above,ink,yshift=.515cm] at (P) {$\up$};
\node[below,sea,yshift=-.515cm] at (Q) {$\down$};
\ifdim\shift pt>1pt
\fill[rust] ({\a*cos(10)},0) circle[radius=1.9pt];
\draw[rust!80,thin] ({\a*cos(10)},0)--++(1.05,0) node[right=1pt,rust] {$z$};
\else
\draw[ink!80,thin] (P)--++(-62:\nr) node[right=2.5pt,ink] {$\eta$};
\fi
\end{scope}}
\end{tikzpicture}
\caption{Balancing the outputs as in \eqref{eq:balanced-pair}. Here $v=h_L(u)$ and $w=h_L(-u)$ have lengths $2$ and $1$, respectively. Both input pairs $(u/2,-u/2)$ and $(u/3,-2u/3)$ have distance one. At noise radius $\eta=\tfrac23\sin 10^\circ$, only the second pair admits a common observation $z$.}\label{fig:balance}
\end{figure}

\begin{proposition}\label{prop:expanded-noise-lower}
Let $K\subset H$ be a fixed nonempty compact set that is symmetric about the origin and star-shaped with respect to the origin, and set
\[
 R=\max_{x\in K}\norm{x}_H.
\]
Consider \eqref{eq:expanded-network} with $L\ge2$, $J=L-1$, $\eps=c_*/L$, and $M$ satisfying \eqref{eq:suffix-width-condition}. There are absolute constants $c,C>0$ such that, with probability at least $1-Ce^{-cm}-\delta$, simultaneously for every $\eta\ge0$,
\begin{equation}\label{eq:expanded-noise-lower}
 \risk{h_L}{K}{\eta}\ge c\min\{R,L\eta\}.
\end{equation}
\end{proposition}
\begin{proof}
The case $R=0$ is immediate. Suppose that $R>0$, and choose a deterministic unit vector $u\in H$ such that $Ru\in K$. Compactness ensures that such a vector exists, and symmetry and star-shapedness give $[-R,R]u\subset K$.

The first-layer vectors $h_1(u)$ and $h_1(-u)$ have disjoint coordinate supports and are therefore orthogonal. Moreover, except on an event of probability $Ce^{-cm}$,
\begin{equation}\label{eq:first-pair-norms}
 \tfrac12\le\norm{h_1(u)}_2,\norm{h_1(-u)}_2\le2.
\end{equation}
Indeed, each squared norm is the average of $m$ copies of $2\sigma(Z)^2$, a random variable of mean one whose moment generating function is
\[
 \E e^{2t\sigma(Z)^2}=\tfrac12+\tfrac12(1-4t)^{-1/2},\qquad t<1/4.
\]
Chernoff bounds and a union bound prove \eqref{eq:first-pair-norms}. Independence between the two norms is not required.

Intersect this pair-norm event with the event of Lemma~\ref{lem:gaussian-block} for the later block. The latter is uniform on the code space $\R^m$ and has failure probability at most $\delta$ by Lemma~\ref{lem:gaussian-block} and \eqref{eq:suffix-width-condition}. Put
\[
 v=h_L(u),\quad w=h_L(-u),\quad \rho=\norm{v}_2,\quad \sigma=\norm{w}_2,
 \qquad \widehat v=v/\rho,\quad\widehat w=w/\sigma.
\]
The norm bounds \eqref{eq:block-norms} ensure that $\rho,\sigma>0$ and $\rho,\sigma\le4$. Since the first-layer directions are orthogonal and $b_{L-1}(1/\sqrt2)=a_L$, the angular bound \eqref{eq:angular-block} gives
\begin{equation}\label{eq:normalized-antipodes}
 \norm{\widehat v-\widehat w}_2\le2e^{C(L-1)\eps}a_L\le C_1/L .
\end{equation}

To balance the output norms as in Figure~\ref{fig:balance}, choose
\[
 \lambda=\frac{\sigma}{\rho+\sigma},\qquad \mu=\frac{\rho}{\rho+\sigma}.
\]
For $0\le t\le R$, the points $x_t=t\lambda u$ and $y_t=-t\mu u$ lie in $K$ and satisfy $\norm{x_t-y_t}_H=t$. Positive homogeneity and \eqref{eq:normalized-antipodes} imply
\begin{equation}\label{eq:balanced-pair}
 \norm{h_L(x_t)-h_L(y_t)}_2
 =t\frac{\rho\sigma}{\rho+\sigma}\norm{\widehat v-\widehat w}_2
 \le C_2t/L.
\end{equation}
Take $t=\min\{R,2L\eta/C_2\}$. The midpoint observation is compatible with both inputs, and hence
\[
 \risk{h_L}{K}{\eta}
 \ge\tfrac12\min\{R,2L\eta/C_2\}
 \ge c\min\{R,L\eta\}.
\]
Both events used in the proof are independent of $\eta$, so the estimate holds simultaneously at every noise level. Their failure probabilities add to at most $Ce^{-cm}+\delta$.
\end{proof}

The input class in Proposition~\ref{prop:expanded-noise-lower} is fixed before the weights are sampled. The event used in the proof depends on one chosen direction in $K$ and on the common event for the later block.

\subsection{Recovering a single scalar}\label{subsec:scalar}

For a common width, Proposition~\ref{prop:equal-line} gives the
asymptotically exact error on a fixed segment when $L=o(m)$.
We return to this example for the architecture of
Theorem~\ref{main:compression}, where the first layer may be much
narrower than all subsequent ones. Fix a unit vector $u$ before
sampling the weights and let $K=[-1,1]u$. Estimating $t$ from the final activations of $tu$ is equivalent to recovering the input on $K$, since orthogonal projection of any estimate onto $\R u$ can only reduce the error. Under the assumptions of Proposition~\ref{prop:expanded-noise-lower}, with probability at least $1-Ce^{-cm}-\delta$, we have simultaneously for all $\eta\ge0$
\[
 \risk{h_1}{K}{\eta}\asymp\min\{1,\eta\},
 \qquad
 \risk{h_L}{K}{\eta}\asymp\min\{1,L\eta\}.
\]

Indeed, on the event used in that proof, $h_1(u)$ and $h_1(-u)$ are orthogonal with norms in $[1/2,2]$. Thus for $s,t\ge0$,
\[
 \norm{h_1(tu)-h_1(-su)}_2
 \ge \tfrac12\sqrt{t^2+s^2}\ge\frac{t+s}{2\sqrt2}.
\]
On each ray the first layer preserves at least half the distance. Thus $h_1$ has lower Lipschitz constant at least $1/(2\sqrt2)$ on $K$, and \eqref{eq:block-inverse} gives the lower bound $a/(2\sqrt2 L)$ for $h_L$. The two upper estimates follow from \eqref{eq:kir-risk} and the zero decoder. For the first lower estimate compare $0$ and $\min\{1,\eta\}u$, whose first-layer vectors are at most $2\eta$ apart. The second lower estimate is Proposition~\ref{prop:expanded-noise-lower}.

The first layer separates the two signs into orthogonal directions. By \eqref{eq:normalized-antipodes} the corresponding unit directions in the last layer are at most $C/L$ apart. By choosing different magnitudes for the two signs, we can make the final vectors equally long, as in \eqref{eq:balanced-pair}. Their small angle then makes the sign difficult to recover. At fixed depth the ambiguous inputs in this construction approach zero as $\eta\downarrow0$.

The role of the sign is easy to isolate. If we know in advance that $0\le t\le1$, then $h_L(tu)=t h_L(u)$. Projecting the noisy observation onto the direction of $h_L(u)$ and dividing by $\norm{h_L(u)}_2$ recovers $t$ with error at most $\eta/\norm{h_L(u)}_2$. By \eqref{eq:first-pair-norms} and \eqref{eq:block-norms}, this is at most $C\eta$ on the same event, uniformly in depth. In this example it is the uncertainty about the sign that gives rise to the factor $L$.

\begin{remark}[Separation of the two signs]\label{rem:margin}
Suppose we wish to predict the sign of $t\ne0$ from the direction
of $h_L(tu)$. If $h_L(u)$ and $h_L(-u)$ are nonzero, the largest
margin of an affine classifier with normal of norm at most one is
\[
 \gamma_L(u,-u)=\frac12\left\|
 \frac{h_L(u)}{\norm{h_L(u)}_2}-
 \frac{h_L(-u)}{\norm{h_L(-u)}_2}\right\|_2.
\]
Indeed, the perpendicular bisector attains this margin for distinct
directions, and at this noise level their midpoint is compatible
with either sign. For a fixed unit vector $u$ and common width $m$
with $L=o(m)$, \eqref{eq:fixed-pair} gives
$\gamma_L(u,-u)/a_L\to1$ in probability as $m\to\infty$,
with the margin set to zero if either image vanishes.

For the network in \eqref{eq:expanded-network} under
\eqref{eq:suffix-width-condition}, the first-layer images are
nonzero and orthogonal with probability $1-2^{1-m}$. Independently,
\eqref{eq:angular-block} holds with probability at least $1-\delta$.
On their intersection, since $b_{L-1}(1/\sqrt2)=a_L$,
\[
 e^{-C(L-1)\eps}a_L\le\gamma_L(u,-u)\le e^{C(L-1)\eps}a_L.
\]
Thus $|\gamma_L(u,-u)-a_L|=O(\eps)$ since $L\eps\le c_*$ and
$a_L=O(1/L)$. On the event in \eqref{eq:angular-block} the upper
bound holds for any two nonempty classes of normalized outputs.
Indeed, the margin is at most half the distance between any two
oppositely labelled points, and the angle between their first-layer
vectors is at most $\pi/2$.
\end{remark}

\subsection{Matrix inputs and the width of the first layer}

For the nuclear-norm ball the Gaussian-width upper estimate matches
the Gelfand lower estimate for the information retained by the first
layer. To account for the noise we use a single rank-one direction.

\begin{proof}[Proof of Theorem~\ref{main:compression}]
Consider \eqref{eq:expanded-network} on the Frobenius space
$\R^{N\times N}$ and set $J=L-1$, $\eps=c_*/L$. The bound on $M$
in Theorem~\ref{main:compression} is precisely the sufficient
condition \eqref{eq:explicit-suffix-width} for \eqref{eq:suffix-width-condition}.
Use the common event of Lemma~\ref{lem:gaussian-block} for the later block in Theorem~\ref{thm:expanded-general} and Proposition~\ref{prop:expanded-noise-lower}. Intersect it with the first-layer small-ball event from Lemma~\ref{lem:first-layer} and the first-layer pair-norm event in \eqref{eq:first-pair-norms}, choosing $u$ to be one fixed rank-one matrix of Frobenius norm one. The total failure probability is at most $Ce^{-cm}+\delta$. The later-block event is counted only once.

On this event, Theorem~\ref{thm:expanded-general} gives both the
equality of the noiseless errors and, in view of \eqref{eq:width-nuclear},
the upper bound in \eqref{eq:finite-intro}. The zero decoder always
gives the bound one. For the converse, Proposition~\ref{prop:expanded-noise-lower},
with $R=1$, gives
\[
 \risk{h_L}{B_{\cS_1^N}}{\eta}\ge c\min\{1,L\eta\}.
\]
For every realization, \eqref{eq:gelfand-lower} and \eqref{eq:schatten-width} give
\begin{equation}\label{eq:expanded-floor}
 \risk{h_L}{B_{\cS_1^N}}{\eta}
 \ge c\min\{1,\sqrt{N/(m+1)}\}.
\end{equation}
Combining the two lower bounds, using $m+1\le2m$ and
\[
 \max\{\min(1,s),\min(1,t)\}\ge\tfrac12\min(1,s+t),
\]
proves the lower bound in \eqref{eq:finite-intro}. All events are independent of $\eta$, which gives the asserted simultaneity.
\end{proof}

For $N\ll m<N^2$ the two terms in \eqref{eq:finite-intro} are comparable when $\eta$ is of order $\sqrt{N/m}/L$. Below this scale the reconstruction error has the same order as for exact observations. Above it, the error is of order $L\eta$ until it reaches order one. In particular, increasing the width of the first layer can improve the order of recovery only while the first term matters. The constants in the comparison are absolute, and the theorem gives no exact saturation threshold.

\section{Further questions}\label{sec:further}

On Schatten spheres, two suitably chosen matrices suffice to
determine the optimal error at every noise level. For $\ell_p$ spheres
the same is true in the cases covered by Theorem~\ref{thm:finite} and
for $p=2$. In the remaining cases the general formula
\eqref{eq:variance} involves up to $d+1$ points.

\begin{problem}\label{prob:angles}
For $0<p<1$, $1<p<2$ and $2<p<3$, determine the exact error on $\sph$ below $\rr a_L$ by an optimization in a number of variables independent of $d$. In particular, when is the maximum in \eqref{eq:variance} attained by a pair?
\end{problem}

On $\sph$ with $d\ge2$ and $p\ne2$ fixed, the condition
$m\gg L\log L$ suffices for one jump
of size bounded away from zero, while $m\gg L^3\log L$ suffices for
the locations and sizes in \eqref{eq:mr-jump}. Theorem~\ref{thm:two-point}
identifies the exact scale for locating the threshold of a fixed
antipodal pair.
If $d$ is allowed to grow, the distinction between the ranges $p<2$
and $p>2$ becomes particularly relevant. In the former, the largest
step in the normalized limiting profile has size $1/\sqrt d$, whereas
in the latter both steps have sizes independent of $d$
(see also \eqref{eq:dimension-profile}).

\begin{problem}\label{prob:jump-width}
For $K=\sph$ with $d\ge2$ and $p\ne2$ fixed, determine the width
required for one jump of size bounded away from zero, and for all
the limits in \eqref{eq:mr-jump}. Is the cubic power necessary for
the latter? When $d$ grows with depth, how wide must the layers be
to detect a jump comparable in size to the largest step of the
limiting profile multiplied by $r$?
\end{problem}

Theorem~\ref{main:compression} establishes the target recovery order for a compressive Gaussian first layer followed by sufficiently wide Gaussian layers. It does not settle the same estimate for a network whose every hidden layer has width $m$. In that architecture, later layers must be analysed on the actual structured code set rather than on all of $\R^m$.

\begin{problem}\label{prob:equal}
For $0<p\le1$ and $1\le m<N^2$, determine a joint range of $m,N,L$ in which an equal-width Gaussian ReLU network on $B_{\cS_p^N}$ satisfies, with high probability,
\[
 \norm{X-Y}_F
 \le C_p\rho_{m,p,N}+C_pL\norm{h_L(X)-h_L(Y)}_2
 \qquad(X,Y\in B_{\cS_p^N}).
\]
How far beyond the regime $L=o(m)$ does the matching lower
bound of order $\min\{1,L\eta\}$ extend?
\end{problem}

For $L=o(m)$ we already have both lower bounds. Indeed, fix a
rank-one matrix $A$ of Frobenius norm one. The segment $[-1,1]A$
belongs to $B_{\cS_p^N}$ for every $0<p\le1$, and the constants in
Proposition~\ref{prop:equal-line} are independent of $N$. Combining
that proposition with \eqref{eq:gelfand-lower} and
\eqref{eq:schatten-width} gives, with probability tending to one,
simultaneously for all $\eta\ge0$,
\[
 \risk{h_L}{B_{\cS_p^N}}{\eta}
 \gtrsim_p\min\{1,\rho_{m,p,N}+L\eta\}.
\]
The remaining difficulty in this regime is the uniform upper bound.
It requires control of cancellation on the structured random code
above the Gelfand scale while allowing radial fluctuations.

For $0<p<1$, Theorem~\ref{thm:expanded-general} yields the scale $\sqrt{N/m}$ supplied by the global Gaussian width of $B_{\cS_p^N}$. Reaching the smaller Gelfand scale $\rho_{m,p,N}$ in \eqref{eq:schatten-width} requires localized first-layer estimates, even for the architecture with sufficiently wide later layers.

\subsection*{Acknowledgement}
J.~Prochno was funded by the Deutsche Forschungsgemeinschaft (DFG, German Research Foundation) --
Project number~516672205.

\subsection*{AI declaration}
The general question underlying this paper had previously been considered by the second author in the context of possible applications of methods from asymptotic geometric analysis to deep neural networks. ChatGPT 6 (OpenAI) was used to explore suitable classes of neural networks in which to investigate this question. These discussions led the authors to focus on random ReLU networks with Gaussian weights and vanishing biases. ChatGPT assisted in developing and refining mathematical arguments, while several details of the proofs presented in this paper were developed by the authors. ChatGPT was subsequently used to assist with language editing, checking the presentation of the arguments, and preparing the illustrations. The authors take full responsibility for the mathematical content of the paper.

\bibliographystyle{abbrv}
\bibliography{ReLU_v37}

\par\medskip
\noindent
\begin{minipage}[t]{0.49\textwidth}
  \small\raggedright
  \textsc{Simon Matzberger}\\[2pt]
  University of Passau\\
  Faculty of Computer Science and Mathematics\\
  Dr.-Hans-Kapfinger-Stra\ss e 30\\
  94032 Passau, Germany\\[2pt]
  \href{mailto:matzbe01@ads.uni-passau.de}{\texttt{matzbe01@ads.uni-passau.de}}
\end{minipage}\hfill
\begin{minipage}[t]{0.49\textwidth}
  \small\raggedright
  \textsc{Joscha Prochno}\\[2pt]
  University of Passau\\
  Faculty of Computer Science and Mathematics\\
  Dr.-Hans-Kapfinger-Stra\ss e 30\\
  94032 Passau, Germany\\[2pt]
  \href{mailto:joscha.prochno@uni-passau.de}{\texttt{joscha.prochno@uni-passau.de}}
\end{minipage}\par
\end{document}